%% file: main.tex
\documentclass[journal]{IEEEtran}
\usepackage{cite}

\usepackage{amssymb}
\usepackage{amsmath}
\usepackage{graphicx}
\usepackage{subfigure}
\usepackage{amsfonts}
\usepackage{colortbl}
\usepackage{multirow}
\usepackage{booktabs}
\usepackage{longtable}
\usepackage{array}
\usepackage{bm}
\usepackage{multicol}
\usepackage{algorithmic}
\usepackage{amsthm}
\usepackage[linesnumbered,ruled,vlined]{algorithm2e}

\SetAlgoSkip{PortalAlgoSkip}
\usepackage{mathtools}
\usepackage[dvipsnames,table]{xcolor}
\definecolor{RevisionGreen}{RGB}{0,100,0}
\usepackage{paralist}
\usepackage{color}

\usepackage{tabu}
\usepackage{rotating}
\usepackage{pifont}
\usepackage{threeparttable}
\usepackage{moresize}
\usepackage{cancel}
\usepackage{pgf-pie}
\usepackage{adjustbox}
\usepackage{url}
\usepackage{makecell}
\usepackage{float}
\usepackage{placeins}
\usepackage{setspace}
\usepackage{enumitem}
\usepackage{comment}
\usepackage{booktabs,multirow}
\usepackage{pdflscape}
\usepackage[hidelinks]{hyperref}
\AddToHook{env/table/end}{\par\vspace{-5pt}}
\AddToHook{env/table*/end}{\par\vspace{-5pt}}

\renewcommand*{\thesection}{\Roman{section}}
\renewcommand*{\thesubsection}{\thesection.\Alph{subsection}}
\renewcommand*{\thesubsubsection}{\thesubsection.\arabic{subsubsection}}
\renewcommand*{\thetable}{\Roman{table}}
\renewcommand*{\thefigure}{\arabic{figure}}

\renewcommand*{\theHalgocf}{P-II-\arabic{algocf}}
\makeatletter
\long\def\algocf@caption@algo#1[#2]#3{%
  \ifthenelse{\equal{\algocf@algocfref}{\relax}}{}{\algocf@captionref}%
  \@ifundefined{hyper@refstepcounter}{\relax}{%
    \renewcommand{\theHalgocf}{P-II-\arabic{algocf}}%
    \hyper@refstepcounter{algocf}%
  }%
  \algocf@latexcaption{#1}[{#2}]{{#3}}%
}%
\makeatother

\newcolumntype{L}{>{\raggedleft}p{0.14\textwidth}}
\newcolumntype{R}{p{0.8\textwidth}}

\newtheorem*{example*}{Example}

\title{PORTAL---Part II: Systematic Benchmark Suite Construction and Experimental Use}
\input{authors}

\usepackage[graphicx]{realboxes}
\usepackage{listings}
\makeatletter
\long\def\algocf@caption@algo#1[#2]#3{%
  \ifthenelse{\equal{\algocf@algocfref}{\relax}}{}{\algocf@captionref}%
  \@ifundefined{hyper@refstepcounter}{\relax}{%
    \renewcommand{\theHalgocf}{S-II-\arabic{algocf}}%
    \hyper@refstepcounter{algocf}%
  }%
  \algocf@latexcaption{#1}[{#2}]{{#3}}%
}%
\def\LTcaptype{table}
\long\def\LT@makecaption#1#2#3{%
  \LT@mcol\LT@cols c{%
    \hbox to\z@{\hss
      \parbox[t]\LTcapwidth{%
        \reset@font
        \ifx#1\@gobble
          \centering #3\par
        \else
          \edef\@captype{\LTcaptype}%
          \@makecaption{#2}{#3}%
        \fi
      }%
    \hss}%
  }%
}%
\makeatother
\newcommand{\PtwoProjectionPanel}[4]{%
  \begin{minipage}[t]{0.235\textwidth}
    \centering
    \includegraphics[width=\linewidth]{Figures/realization_#1_#2_family#3.pdf}\\[-0.5ex]
    {\footnotesize(#4)~Family #3%
      : \ifthenelse{\equal{#1}{ela}}{ELA}{Performance}}
  \end{minipage}%
}
\newcommand{\PtwoDistancePanel}[3]{%
  \begin{minipage}[t]{0.32\textwidth}
    \centering
    \includegraphics[width=\linewidth]{Figures/realization_distance_#1.pdf}\\[-0.5ex]
    {\footnotesize(#3)~#2}
  \end{minipage}%
}

\newcommand{\PtwoRecipeSubfigure}[2]{%
  \begin{minipage}[t]{0.31\textwidth}
    \centering
    \includegraphics[width=\linewidth]{Figures/convergence_#2.pdf}\\[-0.5ex]
    {\footnotesize (#1)~\texttt{\detokenize{#2}}}
  \end{minipage}%
}
\newcommand{\PtwoRecipeSubfigurePair}[4]{%
  \makebox[\textwidth][c]{%
    \PtwoRecipeSubfigure{#1}{#2}%
    \hspace{0.08\textwidth}%
    \PtwoRecipeSubfigure{#3}{#4}%
  }%
}
\newcommand{\PtwoErrorCell}[2]{%
  \parbox[c]{1.28cm}{\centering #1\\[-0.15ex](#2)}%
}
\newcommand{\PtwoStressAlgorithmSubfigure}[4]{%
  \begin{minipage}[t]{0.485\textwidth}
    \centering
    \includegraphics[width=\linewidth]{%
      Figures/stress_conditioning_convergence_#2_#3.pdf}\\[-0.5ex]
    {\footnotesize (#1)~#4}
  \end{minipage}%
}

\hypersetup{hypertexnames=false,pdfauthor={Delaram Yazdani, Shima F. Yazdi, Mai Peng, Danial Yazdani, Mohammad Nabi Omidvar, Yuan Sun, Trung Thanh Nguyen, Changhe Li, Carlos A. Coello Coello, Xiaodong Li},pdftitle={PORTAL---Part II: Systematic Benchmark Suite Construction and Experimental Use}}
\input{appendix_toc}

\begin{document}
\maketitle
\input{body}

\clearpage
\twocolumn
\begingroup
\raggedbottom
\bibliographystyle{IEEEtran}
\bibliography{bib}
\clearpage
\endgroup
\PortalAppendixContents
\appendices
\renewcommand{\thesection}{\Alph{section}}
\renewcommand{\thesubsection}{\thesection.\arabic{subsection}}
\renewcommand{\thesubsubsection}{\thesubsection.\arabic{subsubsection}}
\numberwithin{equation}{section}
\makeatletter
\@addtoreset{figure}{section}
\@addtoreset{table}{section}
\makeatother
\renewcommand{\thefigure}{\thesection.\arabic{figure}}
\renewcommand{\thetable}{\thesection.\arabic{table}}
\renewcommand{\theHsection}{appendix.\Alph{section}}
\renewcommand{\theHsubsection}{\theHsection.\arabic{subsection}}
\renewcommand{\theHsubsubsection}{\theHsubsection.\arabic{subsubsection}}
\renewcommand{\theHfigure}{appendix.\thesection.\arabic{figure}}
\renewcommand{\theHtable}{appendix.\thesection.\arabic{table}}
\renewcommand{\theHequation}{appendix.\thesection.\arabic{equation}}
\PortalAppendixRecordingtrue
\input{appendix}
\end{document}

%% file: authors.tex
\author{Delaram~Yazdani$^{1,*}$, Shima~F.~Yazdi$^{2,*}$,
Mai~Peng$^{3,*}$, Danial~Yazdani$^{2,*,\dagger}$,
Mohammad~Nabi~Omidvar$^{4,*}$, Yuan~Sun$^{5}$,
Trung~Thanh~Nguyen$^{1,\dagger}$, Changhe~Li$^{6,\dagger}$,
Carlos~A.~Coello~Coello$^{7}$, and Xiaodong~Li$^{2,\dagger}$
\thanks{This work was supported in part by the National Natural Science
Foundation of China under Grant 62476006, the Hubei Provincial Natural Science
Foundation of China under Grant 2023AFA049, the Fundamental Research Funds of
the AUST under Grant 2024JBZD0007, and a Liverpool John Moores University
Vice-Chancellor PhD Scholarship.}
\thanks{$^{1}$Delaram Yazdani and Trung Thanh Nguyen are with the Liverpool
Logistics, Offshore and Marine (LOOM) Research Institute, Faculty of Health,
Innovation, Technology and Science, Liverpool John Moores University,
Liverpool, United Kingdom (e-mails: delaram.yazdani@yahoo.com,
T.T.Nguyen@ljmu.ac.uk).}
\thanks{$^{2}$Shima F. Yazdi, Danial Yazdani, and Xiaodong Li are with the School
of Computing Technologies, RMIT University, Melbourne, Australia (e-mails:
mahya.farshchian@gmail.com, danial.yazdani@gmail.com, xiaodong.li@rmit.edu.au).}
\thanks{$^{3}$Mai Peng is with the School of Automation, China University of
Geosciences, Wuhan, China, and also with the Hubei Key Laboratory of Advanced
Control and Intelligent Automation for Complex Systems, Wuhan, China, and also
with the Engineering Research Center of Intelligent Technology for
Geo-Exploration, Ministry of Education, Wuhan, China (e-mail:
pengmai1998@gmail.com).}
\thanks{$^{4}$Mohammad Nabi Omidvar is with the School of Computing,
University of Leeds, and Leeds University Business School, Leeds,
United Kingdom (e-mail: m.n.omidvar@leeds.ac.uk).}
\thanks{$^{5}$Yuan Sun is with the Research Center for Data Analytics and
Cognition, La Trobe University, Melbourne, Australia (e-mail:
Yuan.Sun@latrobe.edu.au).}
\thanks{$^{6}$Changhe Li is with the State Key Laboratory of Digital
Intelligent Technology for Unmanned Coal Mining, Anhui University of Science
\& Technology, Huainan, China, and also with the School of Artificial
Intelligence, Anhui University of Science \& Technology, Hefei, China
(e-mail: changhe.lw@gmail.com).}
\thanks{$^{7}$Carlos A. Coello Coello is with the Department of Computer
Science, CINVESTAV-IPN, Mexico City, Mexico (e-mail: ccoello@cs.cinvestav.mx).}
\thanks{$^{*}$Equal contribution.}
\thanks{$^{\dagger}$Corresponding authors.}
}

%% file: body.tex
\begin{abstract}
Controllable benchmark generators can produce many optimization problems, but
constructing a collection suited to a research question requires explicit
decisions about structural scope, composition, and instance variation.
Manually designing, testing, and refining individual problems to assemble such
a suite can be time-consuming.
This paper presents a systematic methodology for constructing and using
benchmark suites with the Platform for Optimization Research, Testing, Analysis,
and Learning (PORTAL), a controllable landscape generator for
continuous optimization introduced in Part~I.
Users define a structural taxonomy and oversample a catalog of recipes, each
specifying a complete landscape configuration.
Candidates are characterized through landscape properties and optimizer
responses; these measurements support redundancy resolution and selection of
representatives from the retained candidate pool under user-defined suite sizes
and category-composition constraints.
Separate realization mechanisms control how concrete evaluation instances vary
around selected recipes.
The workflow also supports disjoint training and test suites and suite-guided
augmentation for larger meta-algorithmic datasets.
A demonstrative construction and empirical studies illustrate suite curation,
controlled instance variation, comparative optimizer evaluation, and
recipe-level sensitivity analysis.
The accompanying software provides end-to-end execution, while released
recipes and suites support reproduction and reuse.
Together, these capabilities connect configurable landscape generation to
purpose-built benchmark collections and their experimental use.
\end{abstract}

\IEEEpeerreviewmaketitle

\section{Introduction}
\label{p2:sec:p2:intro}

\IEEEPARstart{A}{} benchmark suite determines what an experimental study can conclude. Optimizers are compared and tuned on a few dozen problems, and increasingly trained on them, and the conclusions drawn from those problems are expected to hold for problems with similar characteristics. For continuous optimization, controllable generators have greatly enlarged the supply of such problems, providing known optima and declared structural characteristics on demand~\cite{michalewicz2000test,yazdani2020benchmarking}. {This generative flexibility makes suite composition an experimental-design decision in its own right.} A generator specifies which landscapes can be constructed, but additional evidence is needed to decide which of them should represent a study.

Suite construction requires decisions about which structures and parameter
combinations to include, how to distribute candidates across the declared
structural categories, and how large the final suite should be.
Explicit problem specifications guide these choices by making construction
settings and intended structural differences transparent.
Landscape measurements and optimizer responses then provide complementary
evidence about how the resulting candidates differ in the context of the
intended study.
Some candidates may present similar measured challenges, while others with
similar landscape features may still elicit different optimizer responses.
Joint characterization helps identify complementary suite members while
preserving the structural priorities declared by the
user~\cite{munoz2014exploratory,munoz2017performance}.

These relationships can be difficult to anticipate even when benchmark problems
are selected manually with the explicit aim of achieving structural variety.
In the manually designed catalog studied here, 41.8\% of all problem pairs are
close in landscape features under the chosen measurement protocol and proximity
thresholds, while fewer than 2\% of these pairs are also close in optimizer
response.
Identifying such relationships through manual inspection becomes impractical
as the collection grows.
{A manually constructed suite can therefore give disproportionate
weight to some configurations, making its redundancy and structural composition
difficult to assess systematically.}

Redundancy and structural composition can affect the conclusions drawn from a
benchmark suite.
Redundant members give similar measured challenges greater weight in aggregate
rankings, while category proportions determine which declared structures are
emphasized.
Differently composed suites can therefore produce different assessments of the
same algorithms.
Comparative studies typically rely on a few dozen problems, as in the
BBOB (Black Box Optimization Benchmarking) suite and the IEEE Congress on
Evolutionary Computation (CEC) competition
suites~\cite{hansen2009real,suganthan2005problem,yue2019problem}, making the
choice of individual members consequential.
Expert judgment therefore remains essential for defining the intended
structural scope, while systematic characterization and explicit allocation
controls help assess redundancy and align the final collection with that
scope~\cite{kononova2026benchmarking}.

These considerations are particularly relevant to meta-algorithmic research, where automated algorithm selection, automated algorithm design, and learned optimizers use benchmark collections as training and test data~\cite{prager2022automated,stutzle2018automated,van2024llamea,liu2026systematic,yazdani2026atlas}. Such methods require disjoint training and test suites and, increasingly, collections far larger than those used for algorithm evaluation~\cite{vermetten2025mabbob,dietrich2024impact,ma2025metaboxv2,klein2026bbopile}. Redundancy or structural imbalance in the training collection can bias what is learned~\cite{dietrich2024impact}, while near-duplicate problems across the training and test sets can give an overly favorable impression of generalization. These applications can also require multiple related instances of a problem and controlled differences in the structures represented in training and testing. {Benchmark construction for meta-algorithmic research therefore involves not only selecting representative problems, but also controlling how problem structure varies within and across the resulting collections.}

This paper develops the curation and realization methods of the Platform for Optimization Research, Testing, Analysis, and Learning (PORTAL). Part~I~\cite{PORTALPartI} establishes the mathematical construction through which basin geometry, variable interactions, transformations, and block composition are specified in a complete, reusable \emph{recipe}. Its explicit controls allow researchers to vary construction choices deliberately and study how those choices interact to shape the resulting landscape. Part~II carries the same principle of \emph{separation of concerns} into collection design and evaluation. Changing the emphasis placed on multi-basin problems, for example, should be a decision about collection composition; testing robustness to different assignments of curvature and conditioning should be a decision about instance variation. Keeping these decisions explicit allows a collection to be selected for a scientific purpose and reused under different evaluation protocols without redesigning its source problems.

Rather than attempting to define the final suite directly, the proposed
methodology first defines its structural scope and deliberately generates more
recipes than the suite requires.
These candidates are then measured to identify redundancy and guide the choice
of representatives from the retained pool.
The scope, suite size, and emphasis placed on each structural category remain
user-defined, while the measured characteristics of the generated problems
inform which specific recipes are retained.

Two complementary measurements are used to characterize the candidate pool. Each candidate is represented by numerical landscape features computed from samples of its objective function and by the responses of a portfolio of optimizers recorded along their convergence trajectories. {The two views capture different aspects of similarity. Landscape features can identify problems as similar even when the optimizer portfolio responds differently, while problems separated in feature space may elicit similar optimizer responses.} Two candidates are therefore considered redundant only when they are close under both views at declared proximity thresholds. Redundancy is assessed relative to the chosen features, optimizer portfolio, and evaluation budgets. These pairwise relationships are represented as a graph over the complete candidate pool, allowing redundancy to be resolved globally rather than through order-dependent pairwise deletion. We retain the largest subset containing no pair classified as redundant by this criterion, corresponding to a {maximum independent set (MIS)} of the redundancy graph.
A suite of the requested size is then selected from this retained pool using a
constrained facility-location formulation.
Selection seeks to reduce the mean distance from a retained recipe to its
nearest selected representative in the measured spaces, while user-declared
lower and upper bounds control the representation of each structural category.

The same framework supports the construction of training and test collections. Splitting the retained recipe pool before selection prevents pairs identified as redundant during curation from appearing on opposite sides, while independently specified sizes and structural bounds control the composition of each collection. A shared set of structural categories supports evaluation on unseen recipes within a familiar design scope; holding out categories instead tests transfer to different landscape structures.

Selected recipes also serve as sources for \emph{realizations}, the concrete evaluation instances produced by a specified variation protocol. Suite membership identifies the source recipes, while the protocol determines which aspects are retained and which are varied through relocation or reassignment of existing parameter values. Repeated optimizer seeds on a fixed instance examine search variability; realizations examine responses to prescribed changes in the problem. For larger augmented datasets, component centers and basin depths are additionally resampled within declared ranges. These datasets therefore remain linked to their curated sources and the structural scope of the study.

{
Controlled sensitivity analysis provides a complementary, recipe-level use of
PORTAL.
A purpose-designed recipe is varied along one declared parameter group while
all remaining design settings are held fixed, allowing optimizer responses to
that intervention to be examined across different structural contexts.
}

The main contributions of this paper are as follows.

\begin{itemize}[leftmargin=*]
\item A measurement-based suite-construction methodology that turns a
deliberately oversampled PORTAL catalog into suites of user-defined size and
structural emphasis. It combines landscape-feature and optimizer-response
evidence, resolves redundancy globally on a graph, and selects representatives
of the retained pool under structural category bounds.

\item Realization mechanisms that specify which recipe parameters are retained, reassigned, or resampled when producing evaluation instances, supporting robustness studies and augmentation with documented relationships to the source problems.

\item Protocols for selecting disjoint sets of source recipes for training and testing, with independently specified structural composition, and for expanding curated source banks into augmented collections for meta-algorithmic research.

\item A released pool of 241 non-redundant recipes, the selected suites, and open-source software covering generation, optimizer evaluation, feature collection, curation, and suite materialization, allowing the workflow to be reused with new catalogs.
\end{itemize}

Section~\ref{p2:sec:p2:background} reviews the landscape and performance characterization methods on which the measurements rest and positions the workflow among feature-based curation approaches. Section~\ref{p2:sec:p2:workflow} develops the workflow, from scope declaration through redundancy resolution and selection to realization and the meta-algorithmic protocols. Section~\ref{p2:sec:p2:application} applies it to a declared catalog and examines the decisions made at each stage. {Section~\ref{p2:sec:p2:empirical} examines realization variation, optimizer discrimination on a selected suite, and controlled recipe-level conditioning sensitivity, with complete protocols and results in Appendix~\ref{a2:sec:p2s:empirical}.} Section~\ref{p2:sec:p2:conclusion} concludes and outlines future suites.

\section{Background}
\label{p2:sec:p2:background}

The methodology developed in this paper draws on two complementary forms of problem characterization. Exploratory landscape analysis (ELA)~\cite{mersmann2011exploratory} describes continuous optimization problems through numerical features of their landscapes, while Instance Space Analysis (ISA)~\cite{smith2023instance} relates instance features to algorithm performance, problem difficulty, and benchmark coverage. The relationship between instance characteristics and algorithm performance also underpins algorithm selection~\cite{Rice1976,kerschke2019automated}. {These perspectives provide the basis for measuring similarity among candidate problems.}

\subsection{Landscape-Property Characterization}
\label{p2:ssec:p2:bg-ela}

ELA characterizes continuous optimization landscapes using features computed from sampled function evaluations, allowing different black-box problems to be compared through numerical descriptions of their landscape properties~\cite{mersmann2010benchmarking,mersmann2011exploratory,munoz2014exploratory}. The initial feature sets have subsequently been extended to capture a broad range of properties, including objective-value distributions, level sets, meta-models, convexity, curvature, cell mappings, and information content~\cite{mersmann2011exploratory,munoz2014exploratory,kerschke2014cell,kerschke2016low,derbel2019new,kerschke2019comprehensive}. Many of these features are available through the \texttt{flacco} framework~\cite{kerschke2019comprehensive} and have been used in applications such as automated algorithm selection and feature selection~\cite{kerschke2019automated,renau2021explainable}.
ELA features are estimates obtained from finite samples rather than intrinsic properties observed directly. Their values can depend on the sampling strategy, sample size, and randomness of the design~\cite{renau2020exploratory,munoz2022analyzing}.
\subsection{Instance Space Analysis and Algorithm Performance} \label{p2:ssec:p2:bg-isa}

Landscape features describe properties of a problem independently of a particular optimizer, but benchmark analysis can also account for how optimizers respond to those properties. ISA combines instance features with algorithm-performance data to examine the distribution of problems and the regions in which algorithms perform well or poorly~\cite{munoz2017performance,smith2023instance}. In continuous optimization, ELA features can provide the instance description, with feature selection used to retain those most informative about algorithm performance~\cite{smith2023instance}. This combination has been used to study benchmark construction in multiobjective optimization~\cite{yap2022informing} and car sequencing, where feature--performance relationships informed the generation of additional benchmark instances~\cite{sun2024instance}.
ISA examines feature--performance relationships across collections in which multiple problem properties may vary simultaneously. A complementary approach is to vary a specific property while holding others fixed. Parameterized CEC~2017 experiments have, for example, examined the effects of bias, shift, and rotation on optimizer behavior~\cite{sroka2026sensitivity}. PORTAL's explicit recipe parameters permit analogous controlled comparisons. Section~\ref{p2:sec:p2:empirical} uses this capability to examine conditioning with and without rotation.

\subsection{Feature-Based Benchmark-Suite Curation} \label{p2:ssec:p2:bg-curation}

Measured problem characteristics can also be used directly to assess benchmark coverage and redundancy. Lang and Engelbrecht~\cite{lang2021exploratory} examined the sampling requirements for robust ELA measures and used those measures with a self-organizing feature map to cluster benchmark functions and construct a suite with improved measured coverage. Instance-space methods have similarly been used to examine repository bias, benchmark adequacy, and complementary algorithm behavior~\cite{munoz2017performance,smith2023instance}. {{Landscape features have also been used directly to guide benchmark subset selection.}}
SELECTOR~\cite{cenikj2022selector} studies clustering and graph-based strategies
for constructing representative benchmark subsets from ELA features.
Algorithm-performance evidence provides another basis for curation: Weise
et al.~\cite{weise2020selecting} selected a compact subset of the tunable
W-Model's discrete problems by analyzing optimizer runtime behavior.
Landscape characteristics have also been used to guide the generation of new problems. Mu{\~n}oz and Smith-Miles evolved mathematical expressions toward selected ELA target vectors~\cite{munoz2020generating}, while \v{S}kvorc et al. combined large-language-model-generated problem code with ELA-based property predictors and adaptive fitness sharing to target qualitative landscape properties while discouraging concentration in already populated regions of feature space~\cite{skvorc2026llm}.

{
Building on these curation approaches, this paper develops a PORTAL-specific workflow connecting user-declared recipe catalogs to joint landscape and performance characterization and configurable suite selection. Suite size, category bounds, and structural–behavioral weights can be adjusted to the research question, while separate protocols support realization, train–test construction, and augmentation.
}

\section{Suite-Construction Workflow}
\label{p2:sec:p2:workflow}

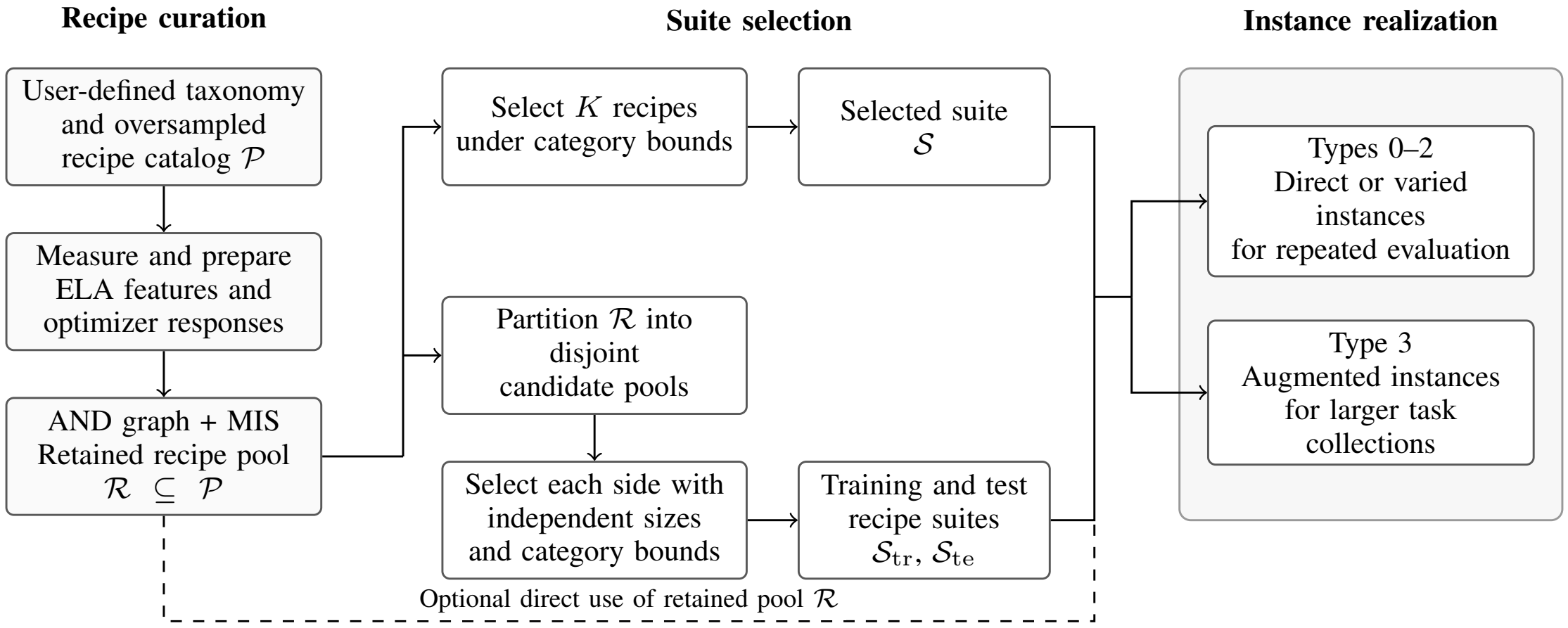
\begin{figure*}[!t]
  \vspace{-5pt}
\centering
\begin{tikzpicture}[
  box/.style={draw=black!65, rounded corners=2pt, fill=black!2,
    text=black, align=center, text width=2.75cm, minimum height=1.1cm,
    inner sep=3pt, font=\footnotesize},
  choice/.style={box, fill=white, text width=2.65cm},
  output/.style={box, fill=white, text width=2.15cm},
  protocol/.style={box, fill=white, text width=2.85cm,
    minimum height=1.3cm},
  heading/.style={text=black, font=\footnotesize\bfseries,
    align=center},
  every path/.style={line width=0.55pt}]
\node[heading] at (0,1.0) {Recipe curation};
\node[heading] at (5.6,1.0) {Suite selection};
\node[heading] at (11.35,1.0) {Instance realization};
\node[box] (catalog) at (0,0)
  {User-defined taxonomy\\and oversampled\\recipe catalog $\mathcal{P}$};
\node[box] (measure) at (0,-1.55)
  {Measure and prepare\\ELA features and\\optimizer responses};
\node[box] (dedup) at (0,-3.1)
  {AND graph + MIS\\Retained recipe pool\\$\mathcal{R}\subseteq\mathcal{P}$};
\draw[->] (catalog) -- (measure);
\draw[->] (measure) -- (dedup);

\node[choice] (select) at (4.05,0)
  {Select $K$ recipes\\under category bounds};
\node[output] (suite) at (7.15,0)
  {Selected suite\\$\mathcal{S}$};
\node[choice] (split) at (4.05,-2.15)
  {Partition $\mathcal{R}$ into\\disjoint candidate pools};
\node[choice] (selectboth) at (4.05,-3.7)
  {Select each side with\\independent sizes\\and category bounds};
\node[output] (train) at (7.15,-3.7)
  {Training and test\\recipe suites\\$\mathcal{S}_{\mathrm{tr}}$, $\mathcal{S}_{\mathrm{te}}$};
\coordinate (selectionfork) at (2.25,-3.1);
\draw (dedup.east) -- (selectionfork);
\draw[->] (selectionfork) |- (select.west);
\draw[->] (2.25,-2.15) -- (split.west);
\draw[->] (select) -- (suite);
\draw[->] (split) -- (selectboth);
\draw[->] (selectboth) -- (train);

\draw[draw=black!40, rounded corners=3pt, fill=black!3]
  (9.55,0.55) rectangle (13.15,-3.7);
\node[protocol] (repeat) at (11.35,-0.7)
  {Types~0--2\\Direct or varied instances\\for repeated evaluation};
\node[protocol] (augment) at (11.35,-2.5)
  {Type~3\\Augmented instances\\for larger task collections};
\draw (suite.east) -- (8.75,0) -- (8.75,-3.7) -- (train.east);
\draw (8.75,-1.6) -- (9.1,-1.6);
\draw[->] (9.1,-1.6) |- (repeat.west);
\draw[->] (9.1,-1.6) |- (augment.west);
\draw[dashed] (dedup.south) -- (0,-4.65)
  -- node[above, text=black, font=\scriptsize, fill=white,
    inner sep=2pt] {Optional direct use of retained pool $\mathcal{R}$}
  (8.75,-4.65) -- (8.75,-3.7);
\end{tikzpicture}
\caption{{PORTAL recipe curation, suite selection, and
instance generation. {The retained pool $\mathcal{R}$ is an MIS
of the AND-rule redundancy graph.} A single suite is selected from $\mathcal{R}$, whereas
train--test construction partitions $\mathcal{R}$ before selecting each side.
Both outputs, or $\mathcal{R}$ directly (dashed path), supply source recipes
for Types~0--2 evaluation instances or Type~3 augmented task collections.}}
\label{p2:fig:p2:workflow-overview}
\vspace{-5pt}
\end{figure*}

{
Figure~\ref{p2:fig:p2:workflow-overview} outlines the workflow, and
Algorithm~\ref{p2:alg:p2:workflow} summarizes its core measure-then-curate procedure.
Rather than specifying the final suite directly, the user declares a structural
scope and oversamples a candidate recipe catalog, $\mathcal{P}$
(\S~\ref{p2:ssec:p2:wf-declare}).
Candidates are characterized through complementary landscape-feature and
algorithm-performance representations
(\S~\ref{p2:ssec:p2:wf-measure}--\S~\ref{p2:ssec:p2:wf-features}).
Curation then involves two distinct decisions: redundancy resolution retains a
pool $\mathcal{R}\subseteq\mathcal{P}$ without confirmed near-duplicate pairs
(\S~\ref{p2:ssec:p2:wf-dedup}), and selection chooses a suite
$\mathcal{S}\subseteq\mathcal{R}$ of $K$ representatives under user-defined
structural-category bounds (\S~\ref{p2:ssec:p2:wf-select}).
Disjoint train--test construction partitions $\mathcal{R}$ before independently
selecting each side.
The retained pool and selected suites can then supply source recipes for
repeated evaluation or Type~3 augmentation through the protocols in
\S~\ref{p2:ssec:p2:wf-protocols}.
}

\begin{algorithm}[!t]
\fontsize{8.5}{10}\selectfont
\caption{{Core suite-construction workflow}}
\label{p2:alg:p2:workflow}
\KwIn{generator; taxonomy categories $\mathcal{T}$; per-category design plans; optimizer portfolio $\mathcal{A}$; runs per optimizer $n_r$; evaluation checkpoints $\mathcal{B}$; duplicate threshold $\tau$; distance weights $\mathbf{w}=(w_{\mathrm{ELA}},w_{{\mathrm{perf}}})$; trim fraction $\theta$; target size $K$; category bounds $\Omega=\{(L_c,U_c)\}_{c\in\mathcal{T}}$; spacing weights $\lambda_1,\lambda_2$; max swap passes $P_{\mathrm{swap}}$}
\KwOut{benchmark suite $\mathcal{S}$}
\textbf{Declare and oversample:} for each category $c\in\mathcal{T}$, specify and store recipes according to the category plan; $\mathcal{P}\leftarrow$ union of all stored recipes\;
\textbf{Measure structure:} for each $i\in\mathcal{P}$, generate one space-filling design of the prescribed sample size under a shared seed and compute ELA features $\mathbf{u}_i^{\mathrm{raw}}$\;
\textbf{Measure behavior:} for each $i\in\mathcal{P}$, $a\in\mathcal{A}$, and seeded run $r\le n_r$, record error to the known optimum at each checkpoint in $\mathcal{B}$\;
\textbf{Prepare features:} clean and robustly standardize $\mathbf{u}_i^{\mathrm{raw}}\!\to\mathbf{u}_i$; aggregate runs into standardized behavior vectors $\mathbf{v}_i$ (Sec.~\ref{p2:ssec:p2:wf-features})\;
\textbf{De-duplicate:} $\mathcal{R}\leftarrow\textsc{AndRuleDedup}(\{\mathbf{u}_i\},\{\mathbf{v}_i\},\tau)$ \hfill (Alg.~\ref{p2:alg:p2:dedup})\;
\textbf{Select:} compute $\mathcal{S}$ with \textsc{ConstrainedSelect} using $\mathcal{R}$, the feature vectors, $K$, $\Omega$, $\mathbf{w}$, $\theta$, $\lambda_1,\lambda_2$, and $P_{\mathrm{swap}}$ \hfill (Alg.~\ref{p2:alg:p2:select})\;
\Return $\mathcal{S}$
\end{algorithm}

\subsection{Candidate-Space Declaration and Oversampling}
\label{p2:ssec:p2:wf-declare}

The user defines the intended structural scope and generates more candidate
recipes than the final suite requires.
The catalog may include related recipes that share most design settings but
differ in one or more parameter groups.
Subsequent characterization measures their landscape properties and optimizer
responses, allowing curation to resolve redundancy and select a suite of the
requested size under user-defined category bounds.
{
Expressing the intended structural scope is aided by a taxonomy that groups related recipes into interpretable categories. Following the broad organization used in established benchmark suites, including BBOB categories and CEC unimodal, multimodal, hybrid, and composition functions~\cite{hansen2009real,suganthan2005problem,yue2019problem}, this paper adopts a taxonomy that mirrors the layered construction of PORTAL. { The categories therefore correspond directly to progressively richer forms of landscape construction.} We use four high-level families:
}
\begin{inparaenum}[(i)]
\item { \emph{untransformed single-component landscapes}, constructed at Layer~1 without ruggedness-inducing transformations (\S~\ref*{ext-p1:sec:layer1} in Part~I), which provide controlled unimodal baselines;}
\item { \emph{transformed single-component landscapes}, still using one Layer~1 component but adding PORTAL transformations (\S~\ref*{ext-p1:sec:transforms} in Part~I) to create rugged and typically multimodal landscapes while preserving the component center and local leading-order basin structure;}
\item { \emph{multi-component landscapes}, moving to Layer~2 (\S~\ref*{ext-p1:sec:layer2} in Part~I), where multiple independently parameterized components share the same dimension and usually induce multimodality; and}
\item { \emph{block-wise compositions}, moving to Layer~3 (\S~\ref*{ext-p1:sec:layer3} in Part~I), where weighted compositions combine sub-landscapes over variable blocks and allow partial separability and heterogeneous block contributions.}
\end{inparaenum}

{
Within each family, recipes can be diversified through the applicable PORTAL
controls, including conditioning, curvature, symmetry, rotation, variable
interactions, transformations, component placement, basin depths, and block
composition.
These characteristics can also define alternative groupings, such as separable
versus interacting or well- versus ill-conditioned landscapes.
The four-family taxonomy adopted here is one practical choice; users may refine
or replace it with categories tailored to their research question.
}

{
Existing structures can also be reused as components or block sub-landscapes
when constructing new recipes.
This optional reuse can simplify catalog generation, while the subsequent
global de-duplication stage assesses all recipe pairs under the same structural
and behavioral criterion, irrespective of category membership.
}

PORTAL Studio simplifies recipe generation by allowing users to configure new recipes or create variants of existing ones by modifying selected settings. The resulting recipes can be exported as human-readable, editable JSON specifications.

\subsection{Landscape Features and Algorithm Performance}
\label{p2:ssec:p2:wf-measure}

Each recipe is characterized through complementary landscape features and
optimizer responses.
ELA features are computed using a common space-filling design over each
recipe's search domain, with a dimension-scaled sample budget and a fixed
feature implementation and random
seed~\cite{renau2020exploratory,munoz2022analyzing}.

Behavioral characterization uses a fixed portfolio $\mathcal{A}$ spanning
complementary search paradigms, with $n_r$ reproducibly seeded runs per
algorithm on each recipe.
Raw absolute error relative to the generator-supplied global optimum is
recorded at evaluation checkpoints $\mathcal{B}$.
Including intermediate checkpoints captures convergence progress and helps
distinguish recipes that produce similar final errors but different convergence
behavior.

\subsection{Feature Preparation}
\label{p2:ssec:p2:wf-features}

Distance-based comparison requires usable coordinates and consistent scales
within each representation. Landscape descriptors and performance
measurements are therefore prepared separately, with cleaning and scaling
fitted on the full catalog. {Subsequent distance normalization balances their
contributions to joint selection.}
The structural-feature pruning threshold is denoted by $\xi$.

\subsubsection{Structural features}
ELA feature preparation proceeds in order:
\begin{inparaenum}[(i)]
\item remove near-constant descriptors whose {interquartile
range (IQR) across the catalog} falls below a small floor and any
zero-median-absolute-deviation (zero-MAD) descriptor that cannot be robustly scaled;
\item median-impute sporadic missing values;
\item winsorize each remaining descriptor at fixed percentiles to bound the influence of extreme recipes;
\item greedily prune highly correlated descriptors whose absolute Pearson
correlation reaches a threshold $\xi$, retaining in each correlated pair the
descriptor with larger {IQR} under a deterministic tie-break; and
\item robustly standardize every retained descriptor by its median and MAD.
\end{inparaenum}
The cleaned vector is $\mathbf{u}_i$.

\subsubsection{Behavioral features}
For recipe $i$, optimization algorithm $a$, run $r$, and checkpoint $t$, let $e_{iart}$ denote the recorded error.
The recipe-level coordinate aggregates runs robustly on a logarithmic scale,
\begin{align}
 v_{iat}=\mathop{\mathrm{median}}_{r}\,\log\!\left(e_{iart}+\varepsilon\right),
 \label{p2:eq:p2:behavior-coordinate}
\end{align}
with a small $\varepsilon>0$ guarding exact hits.
Stacking all algorithm--checkpoint pairs yields the $|\mathcal{A}|\cdot|\mathcal{B}|$-dimensional behavior vector $\mathbf{v}_i$ per recipe, and each coordinate is standardized across recipes by median/MAD with a numerical MAD floor.

\begin{algorithm}[!t]
\fontsize{8.5}{10}\selectfont
\caption{\textsc{AndRuleDedup}: conservative near-duplicate removal}
\label{p2:alg:p2:dedup}
\KwIn{feature vectors $\{\mathbf{u}_i\},\{\mathbf{v}_i\}$ for $i\in\mathcal{P}$; threshold $\tau$}
\KwOut{de-duplicated pool $\mathcal{R}\subseteq\mathcal{P}$}
compute pairwise distances $d_{\mathrm{ELA}}$, $d_{{\mathrm{perf}}}$ and their 95th percentiles\;
$\delta_{\mathrm{ELA}}\leftarrow d_{\mathrm{ELA}}/P_{95}(d_{\mathrm{ELA}})$;\quad
$\delta_{{\mathrm{perf}}}\leftarrow d_{{\mathrm{perf}}}/P_{95}(d_{{\mathrm{perf}}})$\;
$\delta_{\mathrm{joint}}\leftarrow\tfrac12\!\left(\delta_{\mathrm{ELA}}+\delta_{{\mathrm{perf}}}\right)$ \tcp*{spacing scale for tie-breaks}
$\mathrm{nnd}^{\mathrm{ELA}}_i,\mathrm{nnd}^{{\mathrm{perf}}}_i,\mathrm{nnd}^{\mathrm{joint}}_i\leftarrow\min_{j\ne i}\delta_{\bullet}(i,j)$ for each $i$\;
{$E\leftarrow\{(i,j)\,:\,i<j,\ \delta_{\mathrm{ELA}}(i,j)\le\tau\ \wedge\ \delta_{\mathrm{perf}}(i,j)\le\tau\}$\;}
compute deterministic recipe-identifier ranks $\mathrm{rank}(i)\in[0,1]$\;
$\mathcal{R}\leftarrow\textsc{ResolveGraph}\big((\mathcal{P},E),\{\mathrm{nnd}^{\bullet}_i\},\{\mathrm{rank}(i)\}\big)$ \hfill (Alg.~\ref{p2:alg:p2:mis})\;
\Return $\mathcal{R}$
\end{algorithm}

\subsection{Redundancy Resolution by {MIS}}
\label{p2:ssec:p2:wf-dedup}

{
For PORTAL, graph edges require proximity in both ELA-feature space and
algorithm-performance space.
{MIS} resolution retains the largest pool containing no
confirmed near-duplicate pair before the separate suite-selection stage
(Algorithm~\ref{p2:alg:p2:dedup}).
}
To establish the edges, Euclidean distances are computed separately in the
cleaned spaces, each normalized by the 95th
percentile of its own pairwise distances,
\begin{align}
 \delta_{\mathrm{ELA}}(i,j)=\frac{\lVert\mathbf{u}_i-\mathbf{u}_j\rVert_2}{P_{95}(d_{\mathrm{ELA}})},\quad
 \delta_{{\mathrm{perf}}}(i,j)=\frac{\lVert\mathbf{v}_i-\mathbf{v}_j\rVert_2}{P_{95}(d_{{\mathrm{perf}}})},
 \label{p2:eq:p2:dedup-distances}
\end{align}
where $d_{\mathrm{ELA}}$ and $d_{{\mathrm{perf}}}$ denote the full sets of pairwise Euclidean distances in the structural and behavioral spaces, respectively, and $P_{95}(\cdot)$ denotes the 95th percentile.
A single threshold $\tau$ then has the same interpretation in both normalized spaces: a pair is within $\tau$ of the empirical distance scale of its space.
A pair is a confirmed near-duplicate only if $\delta_{\mathrm{ELA}}(i,j)\le\tau$ \emph{and} $\delta_{{\mathrm{perf}}}(i,j)\le\tau$.
The AND rule is deliberately conservative about removal.
If two recipes are close behaviorally but distinct structurally, the observed optimizer portfolio may simply be insensitive to landscape differences that could matter for other algorithms or analyses.
Conversely, if two recipes are structurally close but behaviorally different, they are practically different optimization cases under the portfolio.
All pairs are tested jointly, within and across categories.

Let $G=(\mathcal{P},E)$ be the undirected graph of confirmed pairs.
{Its MIS is computed globally through a two-stage integer
linear program (ILP)}\footnote{
In our implementation, {both stages are solved} using the COIN-OR Branch-and-Cut (CBC)
solver~\cite{linderoth2005noncommercial} through the PuLP Python modeling
interface~\cite{mitchell2011pulp}.}.
{
First, the maximum retained cardinality $m^\star$ is obtained by solving:
\begin{align}
 m^\star &= \max_{\mathbf{x}\in\{0,1\}^{|\mathcal{P}|}}\ \sum_i x_i
 \notag\\
 \text{s.t.}\quad &x_i+x_j\le 1\quad\forall(i,j)\in E.
 \label{p2:eq:p2:mis-ilp}
\end{align}
Here $x_i$ is a binary decision variable equal to one when recipe $i$ is
retained and zero otherwise; the edge constraints prevent both endpoints of
any confirmed near-duplicate pair from being retained together.
With $m^\star$ fixed, the second stage selects among MIS solutions using a
weighted secondary score:
\begin{align}
 \mathbf{x}^\star &\in
 \arg\max_{\mathbf{x}\in\{0,1\}^{|\mathcal{P}|}}\ \sum_i g_i x_i
 \notag\\
 \text{s.t.}\quad &x_i+x_j\le 1\quad\forall(i,j)\in E,
 \notag\\
 &\sum_i x_i=m^\star.
 \label{p2:eq:p2:mis-secondary}
\end{align}
The coefficients $g_i$ (Algorithm~\ref{p2:alg:p2:mis}) reward nearest-neighbor
isolation in the joint, performance, and ELA representations with positive
weights $\epsilon_1$, $\epsilon_2$, and $\epsilon_3$, respectively, and apply
an identifier-rank penalty weighted by $\epsilon_4>0$.
Here $\mathrm{nnd}^{\bullet}_i$ denotes the nearest-neighbor distance of recipe
$i$ in the full catalog under the corresponding P95-normalized distance,
where $\bullet\in\{\mathrm{joint},\mathrm{perf},\mathrm{ELA}\}$ and the joint
distance is the mean of the normalized ELA and performance distances.
The rank $\mathrm{rank}(i)\in[0,1]$ follows a fixed lexicographic order of
recipe identifiers.
The reported experiments use
$(\epsilon_1,\epsilon_2,\epsilon_3,\epsilon_4)=(10^{-3},10^{-4},10^{-5},10^{-6})$.
Fixing $m^\star$ ensures that these secondary preferences cannot reduce the
retained cardinality.
}
The threshold $\tau$ is a methodological operating point to be reported with a
sensitivity sweep, not a universal definition of redundancy.

\begin{algorithm}[!t]
\fontsize{8.5}{10}\selectfont
\caption{\textsc{ResolveGraph}: {MIS} resolution of the redundancy graph}
\label{p2:alg:p2:mis}
\KwIn{redundancy graph $G=(\mathcal{P},E)$; per-node nearest-neighbor distances $\mathrm{nnd}^{\mathrm{joint}}_i,\mathrm{nnd}^{{\mathrm{perf}}}_i,\mathrm{nnd}^{\mathrm{ELA}}_i$; recipe-identifier ranks $\mathrm{rank}(i)$; {positive secondary weights $\epsilon_1,\ldots,\epsilon_4$}}
\KwOut{retained pool $\mathcal{R}\subseteq\mathcal{P}$, an {MIS} of $G$}
\lIf{$E=\emptyset$}{\Return $\mathcal{P}$ \tcp*[f]{no confirmed duplicates}}
{solve Eq.~\eqref{p2:eq:p2:mis-ilp} to obtain the maximum cardinality $m^\star$\;}
\ForEach{$i\in\mathcal{P}$}{
  {$g_i\leftarrow\epsilon_1\mathrm{nnd}^{\mathrm{joint}}_i+\epsilon_2\mathrm{nnd}^{\mathrm{perf}}_i+\epsilon_3\mathrm{nnd}^{\mathrm{ELA}}_i-\epsilon_4\,\mathrm{rank}(i)$\;}
}
{solve Eq.~\eqref{p2:eq:p2:mis-secondary} with cardinality fixed at $m^\star$ to obtain $\mathbf{x}^\star$\;}
$\mathcal{R}\leftarrow\{i\in\mathcal{P}:x_i^{\star}=1\}$ \tcp*{maximum cardinality; $g_i$ breaks ties}
\Return $\mathcal{R}$
\end{algorithm}

\subsection{Taxonomy-Constrained Facility-Location Selection}
\label{p2:ssec:p2:wf-select}

{
Once redundancy has been resolved, the remaining task is to select a suite of size $K$ from the retained pool $\mathcal{R}$. { The selected recipes should provide good coverage of that pool while respecting user-declared structural priorities.} We formulate this as a taxonomy-constrained facility-location problem and solve it using constrained greedy selection followed by swap refinement (Algorithm~\ref{p2:alg:p2:select}), although alternative representation objectives could be incorporated within the same framework.
}

{
Coverage is measured using a joint distance derived from the landscape-feature and algorithm-performance representations. Because the scales of the two spaces need not be comparable, selection uses a separate normalization. In each space, a scale is fitted as the symmetrically $\theta$-trimmed mean of raw pairwise distances across the characterized catalog $\mathcal{P}$, where $\theta\in[0,0.5)$ is the trim fraction. Distances within the retained pool $\mathcal{R}$ are divided by these fixed catalog-level scales.
The resulting normalized distances are denoted by $\widehat{\delta}_{\mathrm{ELA}}$ and $\widehat{\delta}_{{\mathrm{perf}}}$, and the joint distance {is} formulated as the following weighted combination:
}
\begin{align}
 d_{\mathrm{joint}}(i,j)=w_{\mathrm{ELA}}\,\widehat{\delta}_{\mathrm{ELA}}(i,j)+w_{{\mathrm{perf}}}\,\widehat{\delta}_{{\mathrm{perf}}}(i,j),
 \label{p2:eq:p2:selection-joint-distance}
\end{align}
where $w_{\mathrm{ELA}}$ and $w_{{\mathrm{perf}}}$ are the nonnegative structural- and behavioral-space weights, respectively.
{They express the relative importance assigned to the two
normalized perspectives according to the research objective.}
Coverage of the pool by a candidate suite $\mathcal{S}$ is measured by the facility-location loss
\begin{align}
 C(\mathcal{S})=\sum_{i\in\mathcal{R}}\ \min_{j\in\mathcal{S}} d_{\mathrm{joint}}(i,j).
 \label{p2:eq:p2:coverage-loss}
\end{align}
{
Here $C(\mathcal{S})/|\mathcal{R}|$ is the mean distance from a pool recipe
to its nearest selected representative. Giving each retained recipe equal
weight makes this objective suitable for representing the user-declared
pool as a whole; densely populated regions contribute more terms.
{De-duplication has already removed near-redundancy under the joint criterion.}
Category upper bounds then limit the representation of heavily populated
categories, while lower bounds preserve declared structural priorities.
These allocation controls act at the category level; finer priorities can
be expressed by defining more specific categories.
}

Structural priorities are expressed as per-category bounds: the user-declared lower and upper percentages for each category $c\in\mathcal{T}$ are converted to integer count bounds $L_c$ and $U_c$ by flooring and ceiling, respectively.
Setting all lower bounds to zero and all upper bounds to $100\%$ recovers unconstrained selection;
{equal integer count bounds enforce exact quotas.}
Selection remains global within the bounds: every candidate competes jointly, and a representative from one category may cover nearby candidates from another.

Selection proceeds in two stages.
\emph{Stage~A} is a deterministic constrained greedy facility-location heuristic: starting from the {feasible} candidate with the largest total distance to the pool, it repeatedly adds the feasible candidate that most reduces $C(\mathcal{S})$, where feasibility uses a forward-looking check ensuring the remaining slots can still satisfy every unmet lower bound without exceeding any upper bound.
\emph{Stage~B} refines the greedy suite by constraint-preserving one-for-one swaps that maximize the composite objective
\begin{align}
 J(\mathcal{S})=-C(\mathcal{S})+\lambda_1\,\overline{d}_{\mathrm{NN}}(\mathcal{S})+\lambda_2\, d_{\min}(\mathcal{S}),
 \label{p2:eq:p2:selection-objective}
\end{align}
where $\overline{d}_{\mathrm{NN}}(\mathcal{S})$ is the mean nearest-neighbor distance within $\mathcal{S}$, $d_{\min}(\mathcal{S})$ the minimum pairwise distance within $\mathcal{S}$, and $\lambda_1,\lambda_2\ge 0$ trade coverage against spacing.
{{The spacing rewards encourage dispersion among selected
recipes, complementing overall pool representation and category allocation.}}
Each pass accepts the best improving swap that keeps all bounds satisfied and terminates after $P_{\mathrm{swap}}$ passes or when no improving swap exists.
Stage~B applies the broad swap-improvement principle of
partitioning around medoids~\cite{kaufman1990finding} to the
category-constrained coverage--spacing objective.

\begin{algorithm}[!t]
\fontsize{8.5}{10}\selectfont
\caption{\textsc{ConstrainedSelect}: coverage-aware fixed-cardinality selection}
\label{p2:alg:p2:select}
\KwIn{pool $\mathcal{R}$; feature vectors $\{\mathbf{u}_i\},\{\mathbf{v}_i\}$ for $i\in{\mathcal{P}}$; target size $K$; category bounds $\Omega=\{(L_c,U_c)\}$; distance weights $\mathbf{w}=(w_{\mathrm{ELA}},w_{{\mathrm{perf}}})$; trim fraction $\theta$; spacing weights $\lambda_1,\lambda_2$; max swap passes $P_{\mathrm{swap}}$}
\KwOut{suite $\mathcal{S}\subseteq\mathcal{R}$, $|\mathcal{S}|=K$}
{fit each space's $\theta$-trimmed mean scale on $\mathcal{P}$; form normalized $d_{\mathrm{joint}}$ on $\mathcal{R}$\;}
\tcp{Stage A: constrained greedy facility location}
{among recipes whose inclusion leaves $\Omega$ satisfiable with $K-1$ slots, choose $i^\star$ maximizing $\sum_{j\in\mathcal{R}}d_{\mathrm{joint}}(i,j)$; $\mathcal{S}\leftarrow\{i^\star\}$\;}
\While{$|\mathcal{S}|<K$}{
  among candidates keeping $\Omega$ satisfiable with $K-|\mathcal{S}|-1$ slots left, add the one maximizing the reduction of $C(\mathcal{S})$ (deterministic tie-break)\;
}
\tcp{Stage B: constraint-preserving local swap refinement}
\For{$p\leftarrow 1$ \KwTo $P_{\mathrm{swap}}$}{
  find the swap $(i\in\mathcal{S},\ j\in\mathcal{R}\setminus\mathcal{S})$ that maximizes $J\!\left((\mathcal{S}\setminus\{i\})\cup\{j\}\right)$ subject to all bounds\;
  \lIf{no improving swap exists}{\textbf{break}}
  apply the best improving swap\;
}
\Return $\mathcal{S}$
\end{algorithm}

For practical end-to-end use, the released software provides the
configuration-driven entry point \path{run_suite_pipeline.py}~\cite{PORTALRepository}. Given a
directory of canonical PORTAL recipe files and a configuration file, the
runner performs recipe validation, parallel ELA and {algorithm-performance measurement}, feature
preparation, global de-duplication, fixed-cardinality selection, and suite
materialization.

\subsection{Realization and Application Protocols}
\label{p2:ssec:p2:wf-protocols}

{
Suite selection determines which source recipes belong to a collection,
whereas realization specifies how concrete instances are obtained from them.
We define four realization types: Types~0--2 support direct use or controlled
variation for evaluation, while Type~3 supports broader augmentation to
generate larger task collections.
}

\subsubsection{{Realized Evaluation Instances}}
\label{p2:ssec:p2:wf-realizations}

{
For characterization and repeated evaluation, Types~0--2 are defined as follows:
}
\begin{inparaenum}[(i)]
  \item { \emph{Type~0} uses the stored recipe directly, with no modification, and is therefore the mode used for characterization and curation;}
  \item { \emph{Type~1} (\texttt{center\_beta}) applies a rigid, bounded shift of the component centers together with a common vertical offset while leaving the parameters that define basin shapes and variable interactions unchanged; and}
  \item { \emph{Type~2} (\texttt{diverse}) diversifies instances through an orthogonal transformation of the component-center configuration, reassignment of dimension- and direction-specific parameter values, and, for multi-block recipes, permutation of existing block weights.} \end{inparaenum}

{
{ Type~1 follows the established benchmark practice of relocating instances, as in BBOB-style evaluation protocols~\cite{hansen2009real}. Relocating optima can also mitigate biases introduced when benchmark collections are concentrated near the center of the feasible domain, where center-biased search operators may receive an unintended advantage~\cite{kudela2022critical}. {Within PORTAL, Type~1 provides positional and objective-offset variation while keeping the internal component parameterization fixed.} }
}
{
Within each block, Type~1 adds the same shift vector to every component
center, preserving pairwise distances. Rotation matrices $\mathbf{R}_k$,
anisotropy factors $\kappa_{k,i}^{\pm}$, curvature exponents
$\mathfrak{p}_{k,i}^{\pm}$ or $\mathfrak{p}_k$, and transformation parameters
remain unchanged.
Translations must keep all centers within the domain. A common additive
offset to the block's $\beta_k$ values preserves their pairwise differences.
}
Type~1 can nevertheless change measured landscape descriptors and optimization difficulty.
PORTAL instances are evaluated on a fixed bounded domain, so translating an asymmetric, conditioned, rugged, or multi-basin landscape changes which parts of its surface are exposed within the bounds and how those structures lie relative to the boundary.
Some feature definitions can also respond to objective offsets or to the portion of the landscape sampled inside that domain.

{
Type~2 supports robustness studies by reassigning existing parameter values
to vary their relationships.
It retains the source's component forms and counts, block counts and sizes,
and transformation choices.
Within this \emph{configuration envelope}, parameter and block-weight
shuffling reassigns existing values rather than drawing new ones.
Within each block, Type~2 diversifies the center configuration through an
orthogonal transformation and, when needed, a common translation that keeps
all centers admissible, preserving pairwise center distances.
The map acts on center positions, not on component rotation
matrices $\mathbf{R}_k$.
As in Type~1, a common additive offset preserves the differences among the
stored $\beta_k$ values.
}

{
After the spatial step, Type~2 shuffles applicable dimension- and
direction-specific parameter values.
Within each component, positive/negative parameter pairs are permuted across
active dimensions and may exchange their plus/minus assignments.
For each reassigned parameter, the existing values and their multiplicities
are preserved across the two directions while their assignments change.
This applies to anisotropy factors $\kappa_{k,i}^{\pm}$, Form~1 exponents
$\mathfrak{p}_{k,i}^{\pm}$, and signed transformation parameters.
Form~2's shared exponent $\mathfrak{p}_k$ remains fixed.
}
{
For multi-block recipes, Type~2 also permutes existing block weights,
changing their assignment without sampling new weights. This affects only
Family~4 in the demonstrative catalog. These controlled reassignments can
change both landscape descriptors and optimizer behavior.
}
After the parameter reassignments, the dependent calibration factors $\rho_k$ or $\rho_{k,i}^{\pm}$ are recomputed for the realized configuration.

\subsubsection{Meta-Algorithmic Applications}
\label{p2:ssec:p2:wf-meta}

{
The retained pool can support different meta-algorithmic objectives.
Automated algorithm selection and design {can use}
compact, disjoint training and test suites, while learning across large
numbers of optimization tasks can require substantially larger
corpora~\cite{stutzle2018automated,van2024llamea,liu2026systematic,yazdani2026atlas,liu2026hierarchical,dietrich2024impact,ma2025metaboxv2,klein2026bbopile}.
{The workflow therefore supports both separate train--test
selection from the retained pool and large-scale augmentation from curated
source recipes.}
}

\paragraph{Disjoint train/test suites}
\label{p2:ssec:p2:wf-traintest}

{
Disjoint training and test suites are constructed by partitioning the
de-duplicated pool before subset selection and then applying
Algorithm~\ref{p2:alg:p2:select} independently to each candidate pool.
The train and test target sizes, $K_{\mathrm{tr}}$ and $K_{\mathrm{te}}$,
and their lower and upper category-percentage bounds are specified
independently.
Under the default shared-taxonomy protocol, every category is eligible on
both sides.
Recipes are randomly partitioned within each category and divided as evenly
as possible{, with category allocations adjusted
only when needed to accommodate the specified sizes and bounds}.
The two candidate pools contain different recipes and are
{formed without spatial matching}.
This provides an in-taxonomy assessment on unseen recipes.
Algorithm~\ref{p2:alg:p2:select} then constructs each final suite to cover its
own candidate pool.
}

Independent category bounds permit controlled distribution shifts.
Different positive train and test bounds {permit}
different category mixtures while retaining shared categories.
If a category has a zero upper bound on one side and a positive upper bound on the other, all of its recipes are assigned to the eligible candidate pool and excluded from the other side's coverage objective.
This supports structural holdouts, for example training on the single-component Families~1--2 and testing on the multi-component and block-wise Families~3--4.
More targeted extrapolation studies can first declare candidate partitions through other PORTAL design axes, such as lower versus higher conditioning, seen versus held-out transformations, or lower versus higher component counts, and then apply the same independent selection procedure within those declared pools.

{
Split-then-select is preferred over selecting from the union and partitioning it afterward because the objective is to construct two separately representative sets, each with coverage of its own declared candidate pool.
}
{
{Feature}
preparation, distance normalization, and de-duplication
{are performed on} the full catalog
{before the retained pool is partitioned for
independent training- and test-suite selection}.
}

{
When a meta-algorithmic objective aggregates error magnitudes across recipes,
differences in objective-value scale can assign unintended weights to the
individual training tasks. PORTAL's explicit recipe parameters support
deterministic recipe-level error normalization; one such normalization is
defined in Appendix~\ref{a2:sec:p2s:performance-normalization}
.
}

\paragraph{Suite-guided large-scale augmentation}
\label{p2:ssec:p2:wf-augmentation}

{
Some meta-algorithmic applications require collections that are substantially
larger than a practical evaluation
suite~\cite{dietrich2024impact,ma2025metaboxv2,klein2026bbopile}.
Direct random generation is possible, but its sampling distributions
determine which parts of PORTAL's large, conditionally structured parameter
space are represented.
Suite-guided augmentation instead uses a curated source bank to make both
the starting configurations and their relative representation explicit.
}

{
\emph{Type~3} augmentation (\texttt{augment}) expands a selected suite or
de-duplicated pool into a larger corpus. It retains each source's form,
transformation stack, component count, and block layout.
}
{It} applies the controlled parameter and
block-weight reassignments of Type~2 and resamples component centers
($\mathbf{c}_k$) and {component-center values}
($\beta_k$) within declared ranges.
The {resampled $\beta_k$ values have} a bounded
within-block span and a {declared} minimum
separation between the {lowest value} and
{the remaining values}.
Because center placement and relative {$\beta_k$
values} govern multimodality and deception, each augmentation is a new
problem generated under the structural template supplied by its source
recipe; its relationship to the source configuration remains explicit and
controlled, but detailed geometry and difficulty are allowed to vary.

{
{To avoid unintended component dominance, the default
safeguard requires each component to remain exposed at its own center within
its block.}
{A} block proposal is
{therefore} rejected if evaluating its lower envelope at
any component center yields a value below that component's $\beta_k$ by more
than {a} numerical tolerance.
Only the affected
block's centers and {$\beta_k$ values} are redrawn.
Accepted augmentations therefore follow the declared sampling policy
conditioned on this block-local exposure requirement.
}

A bank of $n$ source recipes with $m$ {accepted} augmentations per recipe therefore
produces an $n\times m$ corpus whose broad structural composition follows that
of the source bank while introducing controlled within-template diversity.
{
The source bank and declared parameter ranges determine the scope of the
augmented corpus: broad inputs support broad structural variation, while
restricted inputs target a specific research question.
}

The released runner, \path{run_augmentation_dataset.py}, automates Type~3
augmentation from source recipes, with a configurable number of instances
per recipe~\cite{PORTALRepository}.

\section{Demonstrative Suite Generation}
\label{p2:sec:p2:application}

This section applies the workflow of Section~\ref{p2:sec:p2:workflow} to a manually designed PORTAL catalog and reports the outcomes of each stage, from characterization and redundancy resolution to suite selection. The resulting retained pool supports a broad 50-recipe suite $\mathcal{S}_{50}$, a smaller balanced suite $\mathcal{S}_{20}$ for the {comparative optimizer} study, and an optional 30+30 train/test construction.

\subsection{Candidate-Catalog Construction}
\label{p2:ssec:p2:application-catalog}

The {demonstration uses} 348 manually designed
30-dimensional recipes {organized into the four
structural families}. Following
Section~\ref{p2:ssec:p2:wf-declare}, this catalog is deliberately larger than
the requested suites so that curation can select among alternative
configurations.
Table~\ref{p2:tab:p2:app-catalog} summarizes its family-level composition, while
Table~\ref{a2:tab:p2s:recipe-catalog} {} reports the
high-level structural characteristics of every recipe.
{
Each recipe is stored as a JSON specification containing its parameter
values, seeds, and provenance metadata.
}

\begin{table}[!t]
\centering
\scriptsize
\caption{Composition of the candidate catalog.}
\label{p2:tab:p2:app-catalog}
\begin{tabular}{@{}ll>{\raggedright\arraybackslash}p{0.65\columnwidth}@{}}
\toprule
Family & {Count} & {Recipe characteristics} \\
\midrule
Family1 & 35  & {Unimodal, untransformed single-component landscapes} \\
Family2 & 103 & {Multimodal, transformed single-component landscapes} \\
Family3 & 112 & {Multimodal, multi-component single-block landscapes} \\
Family4 & 98  & {Multimodal, partially separable multi-block compositions} \\
\midrule
Total & 348 & \\
\bottomrule
\end{tabular}
\end{table}

The four families form a cumulative structural hierarchy. Families~1--3 are single-block constructions, and each successive family retains the controllable configuration axes available at lower levels while adding a new structural mechanism.

\emph{Family~1} (35 recipes; 17 {Form~1}, 18 {Form~2}) uses one untransformed Layer-1 component (\S~\ref*{ext-p1:sec:Form1} and~\ref*{ext-p1:sec:Form2} {in Part~I}). Its configurations vary the component formulation, conditioning, exponent policies, direction-specific parameters, and rotation (\S~\ref*{ext-p1:sec:rotation} {in Part~I}).

\emph{Family~2} (103 recipes; 77 {Form~1}, 26 {Form~2}) remains at Layer~1 with one component and retains the Family~1 configuration axes, while additionally introducing the five PORTAL transformation mechanisms: additive periodic, log sinusoidal, wavelet modulation, tensor interference, and radial polytrigonometric (\S~\ref*{ext-p1:sec:transforms} {in Part~I}). Its configurations vary the transformation mechanism, parameter values and assignment policies, and the use and ordering of single or stacked transformations.

In these two single-component families, variable-interaction structure is configuration-dependent. It is governed jointly by the component formulation and parameters, rotation, and, in Family~2, whether the selected transformations preserve or induce variable coupling; rotation alone therefore does not determine separability.

\emph{Family~3} (112 recipes; 51 two-component, 55 five-component, 6 ten-component) moves to Layer~2 by combining multiple independently configured components within one block (\S~\ref*{ext-p1:sec:layer2} {in Part~I}). It retains the configuration axes in Families~1 and~2 while varying the number and configuration of components in the landscape.
{With independently configured and positioned components,
competition under the minimum operator generally produces nonseparable
landscapes, even when the individual components are separable.}

\emph{Family~4} ({98 recipes}) moves to Layer~3 by composing multiple blocks (\S~\ref*{ext-p1:sec:layer3} {in Part~I}). It draws on the structures and configuration axes of Families~1--3 while additionally varying block partitions, block-local source structures, and block contributions. The 30 coordinates are partitioned into two to six blocks {using fourteen block-size configurations}, and the block weights are sampled in $[0.2,10]$; the calibration factors are recomputed in each projected block-local space. Because the blocks use disjoint coordinate subsets, all Family~4 recipes are partially separable at the top level, although interactions may remain within individual blocks.

{
We checked for the central-optimum concentration that can distort algorithm
comparisons~\cite{kudela2022critical}.
For each recipe, we measured the {Euclidean}
distance between its known global optimum and the domain center, expressed
as a percentage of the distance from the center to a corner.
Across the 348 recipes, the minimum and median distances were 33.4\% and
47.1\%, respectively.
No optimum lies within 25\% of this reference distance, indicating that the
catalog avoids concentrating optima near the domain center.
}

The manually designed catalog provides the candidates for the following
measurement and curation stages, which assess redundancy and select suites
under the requested size and family bounds. Users can expand the released
catalog or construct new pools for different research questions.

\subsection{Workflow Stage Results}
\label{p2:ssec:p2:application-stage-results}

\subsubsection{Measurement}
ELA features~\cite{mersmann2011exploratory} were computed with \texttt{pflacco}~\cite{prager2024pflacco}, the Python implementation of \texttt{flacco}~\cite{kerschke2019comprehensive}. Each recipe was evaluated on a common improved Latin-hypercube sample of $1000d=30{,}000$ points over $[-100,100]^{30}$, generated with seed 42. The large budget is intended to reduce sampling variability and improve descriptor stability~\cite{lang2021exploratory}, while common sample points control sampling-design differences across recipes.
Ten feature groups were computed: meta-model, response-distribution, level-set, principal-component, nearest-better-clustering, dispersion, information-content, fitness-distance-correlation, convexity, and gradient descriptors.
The 69 non-runtime landscape descriptors returned by these groups were passed to curation, and no feature-group call failed.

To capture complementary responses to landscape structure, we selected a
seven-optimizer portfolio spanning covariance adaptation, differential
evolution (DE)~\cite{das2010differential}, particle swarm optimization
(PSO)~\cite{delvalle2008particle}, and direct search.
The portfolio comprises the covariance matrix adaptation evolution strategy
(CMA-ES)~\cite{hansen2001completely};
classical DE/rand/1/bin~\cite{storn1997differential};
success-history-based adaptive DE with linear population size reduction
(L-SHADE)~\cite{tanabe2014improving};
canonical PSO with linearly decreasing
inertia~\cite{kennedy1995particle,shi1998modified};
the comprehensive learning particle swarm optimizer
(CLPSO)~\cite{liang2006comprehensive};
a bounded orthogonal mesh adaptive direct search (OrthoMADS)-style pattern
search~\cite{audet2006mesh,abramson2009orthomads}; and a bounded Powell-type
direction-set search~\cite{powell1964efficient}.
Including both classical and adaptive DE and two swarm-learning strategies
was intended to capture differences within the DE and PSO paradigms,
alongside contrasts between paradigms.

{
Each optimizer was run 11 times per recipe{, using
independent random seeds on the stored Type~0 instance}. Median errors
at $30{,}000$, $50{,}000$, $100{,}000$, $200{,}000$, and $300{,}000$
function evaluations form the performance descriptors for curation.
This run count balances repeated measurement against cost; users can adjust
both the run count and the ELA sampling budget.
}

\subsubsection{Feature Preparation}
Applying the global preparation pipeline of Section~\ref{p2:ssec:p2:wf-features}, the procedure removed 8 near-constant descriptors (interquartile range below $10^{-6}$) and one zero-MAD descriptor from the 69 ELA descriptors entering curation.
The remaining descriptors were winsorized at the 1st and 99th percentiles before 33 globally correlated descriptors were pruned at $|r|\ge0.95$, leaving 27 robustly standardized coordinates and no retained pair above the correlation threshold.
For the behavioral representation, Eq.~\eqref{p2:eq:p2:behavior-coordinate} was instantiated with $\varepsilon=10^{-10}$: raw errors were log-transformed, aggregated by the median over 11 runs at each optimizer--checkpoint combination, and robustly standardized.
{
All $7\times5=35$ performance coordinates were retained to preserve the
declared optimizer--checkpoint profiles.
}

\subsubsection{De-duplication}
\begin{figure}[!t]
\centering
\includegraphics[width=\columnwidth]{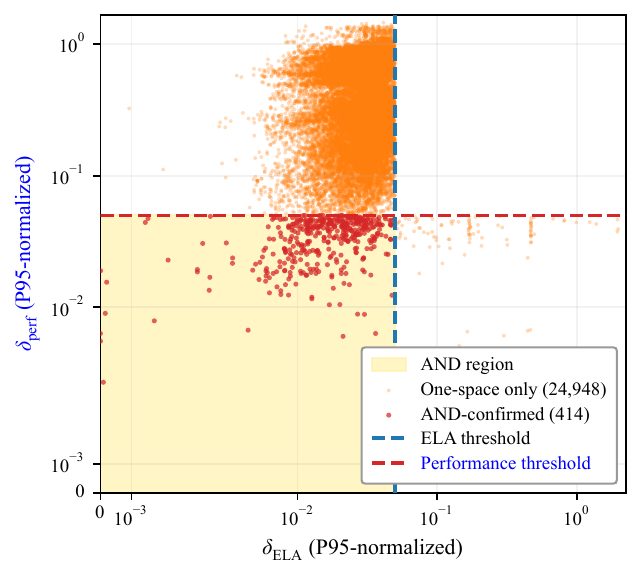}
\caption{Pairwise ELA-feature and algorithm-performance distances, each
normalized by the 95th percentile (P95) of distances in its space. Dashed
lines mark $\tau=0.05$. The shaded AND region contains the 414 red markers
representing pairs that satisfy both thresholds; the 24{,}948 orange markers
represent pairs satisfying only one. Pairs satisfying neither threshold are
omitted. Both axes use symmetric-logarithmic scaling with a small linear
region near zero.}
\label{p2:fig:p2:tevc-scatter}
\end{figure}

Applying the conservative procedure of Section~\ref{p2:ssec:p2:wf-dedup} and Algorithm~\ref{p2:alg:p2:dedup} across all $\binom{348}{2}=60{,}378$ pairs, the P95 normalization scales in Eq.~\eqref{p2:eq:p2:dedup-distances} were 453.91 (ELA) and 39.07 ({Performance}).
At the primary threshold $\tau=0.05$, the ELA criterion identifies 25{,}257
pairs (41.8\% of all pairs), whereas the {performance}
criterion identifies only 519 (0.86\%).
Their intersection contains 414 pairs (0.69\%) and their union contains
25{,}362, as visualized in Fig.~\ref{p2:fig:p2:tevc-scatter}.
{
Far fewer pairs meet the performance criterion. Thus, most ELA-close pairs
are not classified as redundant under the AND rule because their measured
optimizer responses remain distinguishable.
}

To isolate the effect of the decision rule, we resolved the ELA, {performance}, OR, and AND graphs with the same {MIS} formulation and deterministic tie-break.
As summarized by family in Table~\ref{p2:tab:p2:app-dedup}, the four rules retain 75, 219, 69, and 241 recipes, respectively.
The {single-space rules can discard recipes that
differ in the other representation}.
{The OR graph contains every pair satisfying either
proximity criterion; MIS resolution then determines which recipes are removed}.
{
The AND rule retains such distinctions by requiring both representations to
support removal, consistent with the conservative curation objective.
}

Within the AND graph at this operating point, 267 of the 414 redundancy edges (64.5\%) are within-family and 147 (35.5\%) are cross-family, confirming that de-duplication must be performed globally rather than separately by taxonomy category.
The graph {contains} 26
{nontrivial} connected components, of which 14 are
confined to one family and 12 span multiple families.
The {MIS} formulation in
Eq.~\eqref{p2:eq:p2:mis-ilp}, implemented by Algorithm~\ref{p2:alg:p2:mis}, retains
241 recipes.
The corresponding removal rates are 23\%, 44\%, 42\%, and 7\% for Families~1--4, respectively.
The greater measured overlap in Families~2 and~3 is consistent with their dense sampling of transformed single-component and multi-component configurations, whereas most multi-block Family~4 recipes remain distinct in the joint representation.
Of the seven removed Family~4 recipes, five have only within-family redundancy
edges and two also have cross-family near-duplicate partners in Family~3.

\begin{table}[!t]
\centering
\scriptsize
\setlength{\tabcolsep}{4pt}
\caption{Family-wise de-duplication outcomes under alternative graph rules at $\tau=0.05$. Each entry gives retained recipes, with removed recipes in parentheses; every graph is resolved by the same {MIS} procedure.}
\label{p2:tab:p2:app-dedup}
\begin{tabular}{@{}lllll@{}}
\toprule
Family (original) & ELA & {Performance} & OR & AND \\
\midrule
Family1 (35)  & 9 (26)  & 26 (9)  & 8 (27)  & 27 (8) \\
Family2 (103) & 8 (95)  & 55 (48) & 8 (95)  & 58 (45) \\
Family3 (112) & 5 (107) & 56 (56) & 5 (107) & 65 (47) \\
Family4 (98)  & 53 (45) & 82 (16) & 48 (50) & 91 (7) \\
\midrule
Total (348) & 75 (273) & 219 (129) & 69 (279) & 241 (107) \\
\bottomrule
\end{tabular}
\end{table}

Threshold sensitivity is summarized in Table~\ref{p2:tab:p2:tevc-sensitivity}.
As $\tau$ increases, more pairs become redundancy edges and the retained pool contracts, while all four families remain represented at every tested operating point.
The operating point $\tau=0.05$ provides substantial redundancy reduction while leaving a candidate pool several times larger than either target suite.

\begin{table*}[!t]
\centering
\scriptsize
\setlength{\tabcolsep}{7pt}
\caption{Sensitivity of AND-rule de-duplication to $\tau$. ``AND pairs'' is the number of redundancy-graph edges and ``Pair \%'' is its percentage of all 60{,}378 recipe pairs. ``Pool $\mathcal{R}$'' and Families~1--4 report recipes retained by the {MIS} procedure; the original family counts are 35, 103, 112, and 98, respectively.}
\label{p2:tab:p2:tevc-sensitivity}
\begin{tabular}{@{}lllllllll@{}}
\toprule
$\tau$ & AND pairs & Pair \% & Pool $\mathcal{R}$ & Removed & Family1 & Family2 & Family3 & Family4 \\
\midrule
0.03 & 122   & 0.20 & 290 & 58  & 32 & 76 & 84 & 98 \\
0.05 & 414   & 0.69 & 241 & 107 & 27 & 58 & 65 & 91 \\
0.08 & 1{,}368 & 2.27 & 190 & 158 & 22 & 46 & 43 & 79 \\
0.10 & 2{,}404 & 3.98 & 155 & 193 & 21 & 37 & 30 & 67 \\
\bottomrule
\end{tabular}
\end{table*}

\subsection{Selected Suites and Diagnostic Summaries}
\label{p2:ssec:p2:application-selected-suites}

The retained pool supports different suite sizes and category allocations
without repeating characterization. The constructions below show how these
choices affect the selected membership and measured coverage.

\subsubsection{Demonstrative suite \texorpdfstring{$\mathcal{S}_{50}$}{S50}}
The {demonstrative $\mathcal{S}_{50}$ construction} applies the coverage-aware method of Section~\ref{p2:ssec:p2:wf-select} and Algorithm~\ref{p2:alg:p2:select} with $K=50$.
With trim fraction $\theta=0.10$, selection used trimmed-mean normalization scales of 56.7939 (ELA) and 17.6457 ({Performance}), equal weights $w_{\mathrm{ELA}}=w_{{\mathrm{perf}}}=0.5$ in Eq.~\eqref{p2:eq:p2:selection-joint-distance}, and spacing weights $\lambda_1=1.0$ and $\lambda_2=0.5$ in Eq.~\eqref{p2:eq:p2:selection-objective}; coverage was evaluated by Eq.~\eqref{p2:eq:p2:coverage-loss}.
{Equal representation weights give the two normalized
perspectives equal importance. The same representation and spacing weights
are retained for the $\mathcal{S}_{20}$ and 30+30 train--test constructions
below.}
The family bounds are 12--16\% (Family~1), 16--24\% (Family~2), 20--30\% (Family~3), and 30--40\% (Family~4), which at $K=50$ yield count bounds of 6--8, 8--12, 10--15, and 15--20.
These bounds retain a limited set of unimodal baselines while reserving progressively greater representation for the more structurally complex families.
Table~\ref{p2:tab:p2:app-s50} reports the selected composition: Families~1 and~4
reach their upper bounds, whereas the {selected
counts for} Families~2 and~3 {lie between their
bounds and are determined by the joint coverage-and-spacing objective}.

\begin{table}[!t]
\centering
\scriptsize
\setlength{\tabcolsep}{4pt}
\caption{Family composition of $\mathcal{S}_{50}$ under the user-specified
family bounds.}
\label{p2:tab:p2:app-s50}
\begin{tabular}{@{}llllll@{}}
\toprule
Family & Pool & Lower & Upper & Selected & \% of $\mathcal{S}_{50}$ \\
\midrule
Family1 & 27 & 6 & 8 & 8 & 16 \\
Family2 & 58 & 8 & 12 & 11 & 22 \\
Family3 & 65 & 10 & 15 & 11 & 22 \\
Family4 & 91 & 15 & 20 & 20 & 40 \\
\midrule
Total & 241 & 39 & 55 & 50 & 100 \\
\bottomrule
\end{tabular}
\end{table}

To isolate the effect of the category bounds, the deterministic selector was rerun with the same pool, distances, weights, target size, and local refinement, but with lower bounds of 0\% and upper bounds of 100\% for every family.
Table~\ref{p2:tab:p2:app-s50-unconstrained} compares the two outcomes.
The unconstrained selector allocates 10/10/6/24 recipes to Families~1--4, placing 68\% of the suite in Families~1 and~4 and only 12\% in Family~3.
The bounded design shifts five slots toward Family~3 and limits dominance by Family~4, while increasing total coverage loss only from 57.396 to 58.222, or approximately 1.4\%.
This comparison makes the role of the bounds explicit: they encode structural priorities without dividing the selection into independent family-wise problems.

\begin{table}[!t]
\centering
\scriptsize
\setlength{\tabcolsep}{5pt}
\caption{Effect of family-representation bounds on the $K=50$ selection. Counts are followed by percentages of the selected suite; all non-bound parameters are identical.}
\label{p2:tab:p2:app-s50-unconstrained}
\begin{tabular}{@{}llll@{}}
\toprule
Family & Pool share & Unconstrained & Bounded $\mathcal{S}_{50}$ \\
\midrule
Family1 & 11.20\% & 10 (20\%) & 8 (16\%) \\
Family2 & 24.07\% & 10 (20\%) & 11 (22\%) \\
Family3 & 26.97\% & 6 (12\%) & 11 (22\%) \\
Family4 & 37.76\% & 24 (48\%) & 20 (40\%) \\
\midrule
Total & 100\% & 50 (100\%) & 50 (100\%) \\
\bottomrule
\end{tabular}
\end{table}

The swap refinement {for the bounded
$\mathcal{S}_{50}$ selection} improved every tracked statistic over the
greedy stage: coverage loss decreased from 58.706 to 58.222, mean
nearest-neighbor spacing within the suite increased from 0.750 to 0.807, and
the minimum pairwise distance increased from 0.194 to 0.251.
On the final suite, the mean distance from a pool recipe to its nearest selected recipe is 0.242 and the maximum is 0.831; Family~4 has the highest mean coverage distance (0.330), reflecting its wide spread relative to its 20 slots, while the single hardest-to-cover recipe lies in Family~1.
{Selection diagnostics use} joint
trimmed-mean-normalized {distances, whereas}
de-duplication {uses separate} P95-normalized
{scales}.
{The selected suite inherits the absence of confirmed
near-duplicate pairs from} the independent-set pool $\mathcal{R}$.

{
A 15-configuration sensitivity study separates representation preferences
from spacing rewards (Appendix~\ref{a2:sec:p2s:selection-sensitivity}
). Changing the ELA weight
from 0.50 to 0.45 or 0.55 changes mean coverage by less than 0.32\% under
the fixed equal-weight joint metric, despite replacing some representatives.
Across the spacing sweep, 45--50 of the original recipes are retained;
the reported spacing rewards increase dispersion with a negligible change
in mean coverage.
}

A structural audit shows both {component} forms and
all five transformation mechanisms are represented.
{
Selected Family~4 recipes {represent} 11 of the 14
{block-size configurations in the candidate catalog}.
Users requiring representation of specific within-family design cells can
declare those cells as taxonomy categories with positive lower bounds.
}

\subsubsection{Balanced empirical-study suite \texorpdfstring{$\mathcal{S}_{20}$}{S20}}
\label{p2:sssec:p2:application-s20}
For the comparative experiment summarized in
Section~\ref{p2:sec:p2:empirical} and reported fully in
Appendix~\ref{a2:ssec:p2:empirical-comparison} {}, the same method from
Section~\ref{p2:ssec:p2:wf-select} and Algorithm~\ref{p2:alg:p2:select} was applied
directly to $\mathcal{R}$ with $K=20$ and exact 25\% family quotas, producing
the five-per-family suite listed in Table~\ref{p2:tab:p2:app-s20}.
The suite was optimized at its intended cardinality rather than obtained by truncating $\mathcal{S}_{50}$; 13 of its 20 recipes also occur in $\mathcal{S}_{50}$.
This non-nested construction is expected because both the facility-location assignments and the effect of category constraints depend on $K$.

\begin{table}[!t]
\centering
\scriptsize
\setlength{\tabcolsep}{3pt}
\caption{Balanced $\mathcal{S}_{20}$ selected
for the comparative optimizer study.}
\label{p2:tab:p2:app-s20}
\begin{tabular}{@{}l>{\raggedright\arraybackslash}p{0.76\columnwidth}@{}}
\toprule
Family & Selected recipe identifiers \\
\midrule
Family1 & \texttt{f01\_r007}, \texttt{f01\_r008}, \texttt{f01\_r022}, \texttt{f01\_r026}, \texttt{f01\_r031} \\
Family2 & \texttt{f02\_r005}, \texttt{f02\_r040}, \texttt{f02\_r043}, \texttt{f02\_r067}, \texttt{f02\_r068} \\
Family3 & \texttt{f03\_r016}, \texttt{f03\_r021}, \texttt{f03\_r052}, \texttt{f03\_r055}, \texttt{f03\_r077} \\
Family4 & \texttt{f04\_r011}, \texttt{f04\_r079}, \texttt{f04\_r084}, \texttt{f04\_r090}, \texttt{f04\_r095} \\
\bottomrule
\end{tabular}
\end{table}

The refined $\mathcal{S}_{20}$ has total coverage loss 93.705, mean nearest-neighbor spacing 1.180, and minimum pairwise distance 0.283 in joint selection units.
{The} family-specific mean coverage distances are
0.371, 0.275, 0.238, and 0.575 for Families~1--4, respectively,
{with} Family~4 the least tightly
{represented} under the five-per-family allocation.
{Reducing} the suite to 20 recipes and imposing
equal family representation {yields} coarser
coverage {than} $\mathcal{S}_{50}$,
{but makes} {more extensive
evaluation of each selected recipe} {practical}.
{For the comparative study, we chose} 31 matched
Type~1 realizations {per recipe and a budget of}
one million {function} evaluations per run.
{This requires 620 million} function evaluations
{per optimizer on $\mathcal{S}_{20}$, compared with
1.55 billion for the same protocol on $\mathcal{S}_{50}$}.

\subsubsection{Optional 30+30 train/test suites}
Following the split-then-select protocol of Section~\ref{p2:ssec:p2:wf-traintest}, the demonstrative shared-taxonomy split (seed 42) divides the 241-recipe pool into candidate sets of 120 and 121 recipes (Families~1--4: 14/13, 29/29, 32/33, 45/46).
The train and test target sizes are both set to 30 and use the same percentage bounds in this operating point, yielding count bounds of 3--5, 4--8, 6--9, and 9--12{; the implementation also permits different target sizes and different bounds for the two sides}.
The train selection allocates 5/7/6/12 recipes across Families~1--4 and the test selection 4/7/7/12, with coverage losses of 30.05 and 31.18 (mean coverage distances 0.250 and 0.258) and minimum within-set spacings of 0.277 and 0.276 in joint selection units.
{
{As described in}
Section~\ref{p2:ssec:p2:wf-traintest}, preprocessing uses the full catalog and
de-duplication precedes splitting{. The two suites
are then selected independently from disjoint candidate pools}.
}

The accompanying PORTAL repository{~\cite{PORTALRepository}}
provides {the full 348-recipe catalog,
$\mathcal{S}_{50}$, $\mathcal{S}_{20}$, and the 30-recipe training and test
suites} as JSON files, together with the code and
configurations required to reproduce the reported curation.
{Table~\ref{a2:tab:p2s:recipe-catalog}  identifies membership in the de-duplicated pool and each
selected suite.}
These resources allow users to rerun the workflow, reuse the released suites, or adapt recipes and selection settings to new studies.

\section{Empirical Study}
\label{p2:sec:p2:empirical}

{
The empirical studies examine three questions. How strongly do the realization
modes alter measured landscape properties and optimizer responses? Does the
selected suite distinguish optimizer behavior?
{How do optimizers respond to controlled changes in
landscape characteristics, for example when conditioning is varied with and
without rotation?}
}

{
The comparative and sensitivity studies use the Matrix Adaptation Evolution
Strategy (MA-ES)~\cite{beyer2017simplify}, Triple Archives Particle Swarm
Optimization (TAPSO)~\cite{xia2020triple}, and Success Rate-Based Adaptive
Differential Evolution (L-SRTDE)~\cite{stanovov2024success}, spanning
matrix-adaptation, particle-swarm, and adaptive differential-evolution search.
These optimizers were not used to construct the algorithm-performance
representation, although related search paradigms were represented.
Both studies use Friedman tests for overall effects and paired Wilcoxon
signed-rank tests with Holm correction for pairwise comparisons.
Table~\ref{p2:tab:p2:empirical-summary} summarizes the experimental designs and
principal findings. Complete protocols and results appear in
Appendix~\ref{a2:sec:p2s:empirical}.
}

\begin{table*}[!t]
\centering
\scriptsize
\setlength{\tabcolsep}{4pt}
\caption{Condensed empirical evidence for the PORTAL application protocols.
$W$ denotes Kendall's coefficient of concordance.
{Success denotes a final absolute error $\leq 10^{-8}$.}
Complete results and analyses are provided in
Appendix~\ref{a2:sec:p2s:empirical}.}
\label{p2:tab:p2:empirical-summary}
\begin{tabular}{@{}>{\raggedright\arraybackslash}p{0.15\textwidth}
                    p{0.31\textwidth}
                    p{0.48\textwidth}@{}}
\toprule
Study & Design & Principal evidence \\
\midrule
Realization\newline mechanisms
& Four source recipes, one per family; ten realizations per source under each
of Types~1--3; structural and seven-optimizer behavioral characterization.
& Mean normalized joint displacement from Type~0 increases from 1.156 for
Type~1 to 1.376 for Type~2 and 1.695 for Type~3.
Across the pooled realizations, this supports the intended
progression from minimal intervention under Type~1 to broader augmentation
under Type~3. \\
\addlinespace[1pt]
\rowcolor{gray!10}
$\mathcal{S}_{20}$ optimizer\newline evaluation
& Twenty recipes, five per family; 31 matched Type~1 realizations
{per recipe}; MA-ES, TAPSO, and L-SRTDE;
$10^6$ function evaluations per run.
& Recipe-blocked comparison rejects equal performance
($\chi_F^2=22.30$, $p=1.44\times10^{-5}$). L-SRTDE obtains the lowest
recipe-level mean error on 17 of 20 recipes and a 64.7\% overall success rate,
while none of the three methods succeeds on the five Family~4 recipes. \\
\addlinespace[1pt]
Conditioning\newline sensitivity
& Unrotated and fully rotated single-component contexts; seven conditioning
levels; 31 matched Type~1 realizations {per
conditioning level and context}; the same three optimizers.
& Five of six context--algorithm tests detect a conditioning effect
($W\in[0.645,0.869]$).
{Increasing conditioning does not uniformly worsen
performance: MA-ES and TAPSO generally attain smaller mean errors beyond a
conditioning ratio of 10, whereas rotated L-SRTDE's success falls from}
100\% {at ratios} 1 and 10 to 0\%
{from} $10^3$ {onward}. \\
\bottomrule
\end{tabular}
\end{table*}

\subsection{Realization behavior}
\begin{figure*}[!t]
\centering
\subfigure[{Landscape-feature representation}]{%
\includegraphics[width=0.485\textwidth]{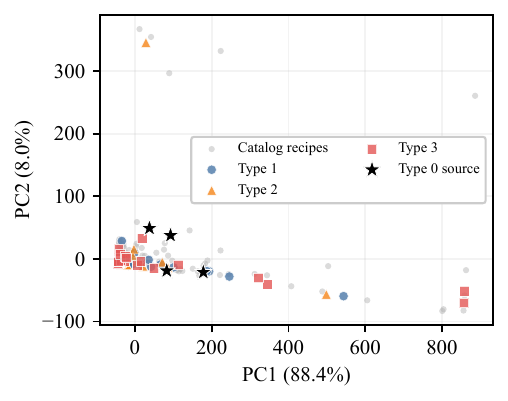}}\hfill
\subfigure[{Algorithm-performance representation}]{%
\includegraphics[width=0.485\textwidth]{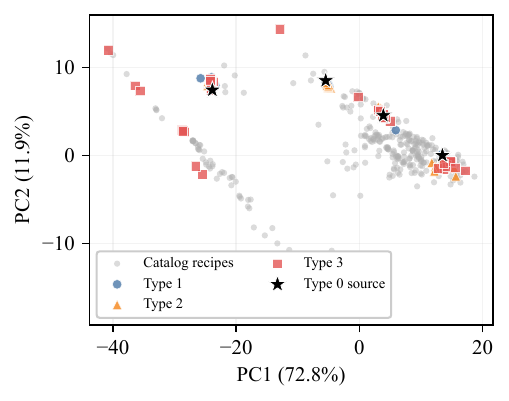}}
\caption{{Realization variation relative to the curation
catalog. Gray points are catalog recipes, black stars are the four source
recipes, and colored points are Types~1--3. PCA was fitted on the catalog
and then applied to the realizations. The two displayed components explain
96.4\% of catalog ELA variance and 84.8\% of performance variance.
Quantitative displacements use the full representations.}}
\label{p2:fig:p2:realization-overview}
\end{figure*}

{
{
The realization modes are intended to introduce different amounts of
variation while preserving the structural {template}
of their source recipes. This experiment quantifies the resulting changes
in measured landscape properties and optimizer responses. Four source
recipes, one per family, were selected as the members closest to their
respective $\mathcal{S}_{50}$ family centroids under the joint distance.
Ten instances per source and realization type were characterized using the
fixed 27-feature ELA and 35-coordinate performance representations.
Distances are divided by the corresponding 10\% trimmed-mean pairwise-distance
scales used during curation.
}

The pooled mean joint displacement rises from 1.156 under Type~1 to 1.376
under Type~2 and 1.695 under Type~3
(Table~\ref{a2:tab:p2:realization-distance}).
Mean performance displacement increases from 0.109 to 0.122 and 0.502,
respectively. The last value is approximately four times that of Type~2.
Thus, the modes provide different amounts of variation on average without
requiring users to redesign the source recipes.
Type~1 also changes ELA descriptors despite preserving internal parameters:
translation can change the portion of the landscape exposed within the
bounded domain and the values of offset-sensitive features.
Figure~\ref{p2:fig:p2:realization-overview} visualizes these instances
{using principal component analysis (PCA) fitted to
the catalog}. Source-dependent clouds complement the
pooled full-dimensional distances: permitted changes are controlled by
the realization mode, while their measured magnitude also depends on the
source configuration.
}

\subsection{Optimizer discrimination on $\mathcal{S}_{20}$}
{
{
The purpose of curation is not only to remove redundancy but also to retain
meaningful differences in optimizer behavior. This experiment evaluates
whether the balanced $\mathcal{S}_{20}$ suite {distinguishes
optimizer behavior across recipes}. MA-ES, TAPSO, and L-SRTDE each evaluate
the same 31 Type~1 instances per recipe with a budget of one million function
evaluations. Success means a final absolute error no greater than $10^{-8}$.
}

L-SRTDE achieves the lowest recipe-level mean error on 17 of 20 recipes and
64.7\% success overall; MA-ES has the lowest mean on the other three and
30.0\% success. TAPSO {records no successful runs},
but has lower mean error than
MA-ES on nine recipes. These complementary measures distinguish progress
toward the optimum from attainment of the prescribed accuracy
(Tables~\ref{a2:tab:p2:s20-overall}
and~\ref{a2:tab:p2:s20-recipe-results}).
Recipe-blocked tests favor L-SRTDE over MA-ES and TAPSO, while the
MA-ES--TAPSO difference is not significant
(Table~\ref{a2:tab:p2:s20-statistics}).

The suite also exposes variation within and between structural families.
L-SRTDE's success rates are 100.0\%, 98.7\%, 60.0\%, and 0.0\% in
Families~1--4; MA-ES obtains 40.0\%, 58.1\%, 21.9\%, and 0.0\%.
The convergence curves in
Figs.~\ref{a2:fig:p2:s20-convergence-f1}--\ref{a2:fig:p2:s20-convergence-f4}

show different rates of progress and terminal errors across recipes.
This demonstrates how a compact, balanced PORTAL suite can support both
comparative evaluation and identification of configurations that warrant
closer analysis.
}

\subsection{Conditioning-response interactions}
{
{
The explicit parameterization of PORTAL permits controlled studies of how individual landscape properties affect optimizer behavior. This experiment examines whether optimizer responses to conditioning change when variable interactions are introduced through rotation. Two 30-dimensional Form~1 contexts share exponent $\mathfrak{p}=0.2$ and all other settings, except that one is axis-aligned and the other fully rotated. Each is tested at directional conditioning ratios $\mathrm{CN}\in\{1,10,10^2,10^3,10^4,10^5,10^6\}$, where $\mathrm{CN}$ is the largest-to-smallest anisotropy-factor ratio. Matched Type~1 realizations, algorithms, budgets, and success thresholds follow the comparative study.
}

Five of the six context--algorithm combinations show a significant
conditioning effect; unrotated L-SRTDE instead reaches numerical zero in
all runs. Increasing conditioning is not uniformly detrimental:
after $\mathrm{CN}=10$, MA-ES and TAPSO generally achieve smaller mean
errors as the directional spectrum widens.
Rotation nevertheless raises TAPSO's error at every level and changes
L-SRTDE's success from 100\% at ratios 1 and 10 to 71.0\% at $10^2$ and
0\% from $10^3$ onward.
Complete errors, success rates, and conditioning tests appear in
Tables~\ref{a2:tab:p2:stress-results}
and~\ref{a2:tab:p2:stress-conditioning-tests}.

The MA-ES--TAPSO comparison makes the value of the controlled design
particularly clear: TAPSO has lower error at every unrotated level,
whereas MA-ES has lower error at every rotated level
(Table~\ref{a2:tab:p2:stress-algorithm-tests}).
{Changing only the rotation setting therefore
reverses their relative performance} in these configurations.
PORTAL makes that comparison possible by exposing
conditioning and rotation as separately adjustable recipe controls.
}

\section{Conclusion}
\label{p2:sec:p2:conclusion}

Purpose-built benchmarking requires both control over how optimization problems
are constructed and a systematic basis for selecting and using them.
Part~I provides the mathematical architecture and controls through which
reusable recipes specify optimization landscapes.
Part~II connects these recipes to purpose-built benchmark collections through
joint landscape-feature and optimizer-response evidence, while preserving user
control over suite size and structural composition.

Following the principle of separation of concerns, the framework keeps
landscape construction, collection composition, and instance variation as
distinct experimental choices.
The resulting suite is a documented collection whose composition reflects the
declared research scope and measurement-based selection criteria.
Realization protocols specify how evaluation
instances vary around their source recipes.
Independently of suite membership, controlled sensitivity analysis uses
purpose-designed recipes to investigate selected construction choices.

These explicit choices become particularly important as optimization benchmarks
are increasingly used not only for performance evaluation but also as training
data for meta-algorithmic methods.
For automated algorithm selection and design, the retained pool supports
disjoint training and test suites with independently specified sizes and
structural composition.
Suite-guided augmentation expands curated sources into larger task collections
while retaining explicit links to the source configurations and their declared
sampling policies.

The empirical studies demonstrate controlled instance variation, comparative
optimizer evaluation, and recipe-level sensitivity analysis.
The open-source Python package makes the framework accessible through PORTAL
Studio for interactive recipe design and visualization, and configuration-driven
runners for automated characterization, curation, and augmentation.
The released recipes, suites, code, and configurations support reproduction
and provide a starting point for new research-specific catalogs.

Future work will construct PORTAL suites at additional dimensions and for
specialized settings, including multimodal optimization with multiple global
optima~\cite{li2016seeking} and large-scale, partially separable
optimization~\cite{omidvar2021reviewA,omidvar2021reviewB}.
Further studies can examine how alternative feature sets, optimizer portfolios,
and selection objectives shape suites for different research questions.
Such collections could also support community benchmarking and future
competitions at evolutionary computation venues.

%% file: appendix.tex
\section{Recipe-Derived Performance Normalization}
\label{a2:sec:p2s:performance-normalization}

Meta-algorithmic procedures, particularly automated
algorithm design methods, may aggregate performance across several training
recipes into a single objective for evaluating candidate algorithms.
If raw error magnitudes are averaged directly, recipes with larger numerical
objective scales exert greater influence on that aggregate.
PORTAL records the component offsets, declared reference-rise parameters, and
block weights needed to construct a deterministic scale for each recipe before
any algorithm is evaluated.
The scale describes the recipe's calibrated
reference levels, not its attained objective range or difficulty.

For a recipe $R$ with disjoint blocks, define the nominal reference scale as:
\begin{align}
S_{\mathrm{ref}}(R)
&=
\sum_{b=1}^{B} w_b
\left[
\max_{k\in\mathcal{C}_b}
\bigl(\beta_{b,k}+\Delta_{b,k}\bigr)
-
\min_{k\in\mathcal{C}_b}\beta_{b,k}
\right].
\label{a2:eq:p2s:performance-reference-scale}
\end{align}
Here, $B$ is the number of blocks, $\mathcal{C}_b$ is the component set of
block $b$, $w_b>0$ is its block weight, $\beta_{b,k}$ is the value of
component $k$ at its center, and $\Delta_{b,k}>0$ is its declared
calibration reference rise
(Sections~\ref*{ext-p1:sec:Form1}
and~\ref*{ext-p1:sec:Form2} in Part~I).
The lowest component-center value provides the nominal minimum level of each
block, while the largest center-plus-rise value provides its nominal upper
reference level.
For a single block with unit weight, a common $\Delta_{1,k}=100$, and a
$\beta$ span of 20, Eq.~\eqref{a2:eq:p2s:performance-reference-scale} gives
$S_{\mathrm{ref}}(R)=120$.

The raw final error on recipe $R$ can then be expressed in dimensionless form as:
\begin{align}
\widetilde{e}(R)
&=
\frac{\left|f_{\mathrm{best}}(R)-f^\star(R)\right|}
{S_{\mathrm{ref}}(R)},
\label{a2:eq:p2s:normalized-performance-error}
\end{align}
where $f_{\mathrm{best}}(R)$ is the best objective value obtained in the run
and $f^\star(R)$ is the known global optimum value.
Multiplying $\widetilde{e}(R)$ by 100 expresses
the final optimality gap as a percentage of the recipe's nominal reference
scale.
The percentage can exceed $100\%$ when the final
error is larger than this reference scale.
This form can provide an interpretable performance measure when reporting or
aggregating results in automated algorithm design and related meta-algorithmic
applications.

This reference scale is invariant to a common additive shift of all
$\beta_{b,k}$ values within a block and is therefore unchanged by the
objective-space relocation used in Type~1 realizations.
It also incorporates the relative contributions of multiple blocks through
their weights.
For realizations that change the $\beta$ spans or
block-weight assignments, the scale is computed from the resulting instance
parameters before aggregation.
Because it depends only on declared recipe parameters rather than observed
algorithm performance, it can be computed independently for training and test
recipes without fitting performance-dependent normalization constants.
It is most relevant when a meta-objective aggregates error magnitudes; methods
based solely on ranks, success indicators, or other scale-independent targets
may use their existing aggregation rules.

\section{Sensitivity of Suite Selection}
\label{a2:sec:p2s:selection-sensitivity}

This study examines how the structural--behavioral preference and the
coverage--spacing trade-off affect the selected suite. It reuses the
characterized catalog and retained pool from Section~\ref{p2:sec:p2:application} of the main text.

\subsection{Protocol and Comparison Measures}
\label{a2:ssec:p2s:selection-sensitivity-protocol}

All configurations use the same 241-recipe pool, target size $K=50$, and
family count bounds of 6--8, 8--12, 10--15, and 15--20. The ELA and
performance scales, 56.7939 and 17.6457, are fitted to the full
348-recipe catalog using the same 10\% trimming as the original
construction and held fixed.
Selection follows
Algorithm~\ref{p2:alg:p2:select} of the main text, with at most ten swap-refinement
passes.

The representation weights in
Eq.~\eqref{p2:eq:p2:selection-joint-distance} of the main text control the relative
emphasis on ELA and performance.
The representation sweep varies $w_{\mathrm{ELA}}$ over
$\{0,0.25,0.45,0.50,0.55,0.75,1\}$, with
$w_{\mathrm{perf}}=1-w_{\mathrm{ELA}}$ and
$(\lambda_1,\lambda_2)=(1,0.5)$.
In the refinement objective
(Eq.~\eqref{p2:eq:p2:selection-objective} in the main text), $\lambda_1$ and
$\lambda_2$ reward mean within-suite nearest-neighbor distance and minimum
pairwise distance, respectively.
The spacing sweep evaluates all nine combinations of
$\lambda_1\in\{0,1,2\}$ and $\lambda_2\in\{0,0.5,1\}$, keeping
both representation weights at 0.5. The shared baseline is counted once,
giving 15 distinct configurations. The $(0,0)$ spacing setting retains
coverage-only swap refinement; it does not omit refinement. Likewise,
single-space selection at the representation endpoints retains the original
joint de-duplication rule.

To compare the resulting suites on a common basis, every selection is
evaluated in the same normalized ELA and performance spaces and in their
fixed equal-weight joint metric. Mean, 95th-percentile, and maximum
nearest-representative distances are computed over all 241 pool recipes,
including the zero distances of selected recipes. Mean nearest-neighbor
and minimum pairwise distances measure within-suite spacing. Membership
overlap and family counts distinguish changes in the selected
representatives from changes in measured coverage. Each space determines
its own nearest representative, so the two separate-space means need not
average to the joint mean.

\subsection{Structural and Behavioral Preferences}
\label{a2:ssec:p2s:selection-sensitivity-weights}

\begin{figure}[t]
\centering
\includegraphics[width=\columnwidth]{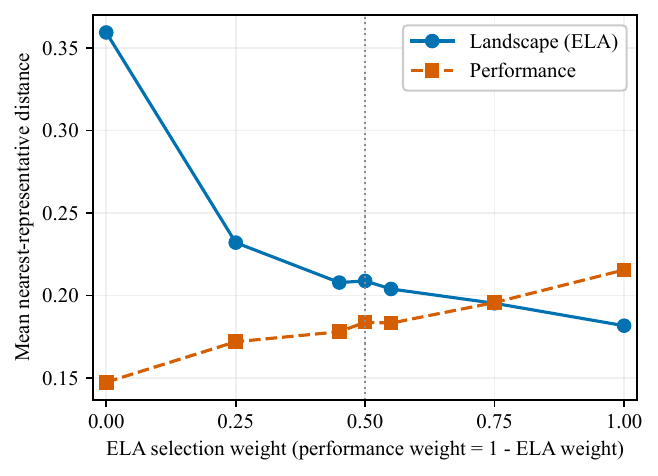}
\caption{Coverage under alternative structural--behavioral
preferences. Each line uses its own fixed catalog-normalized distance scale,
independently of the weight used during selection. Lower values indicate
closer representation in that space. The vertical dotted line marks the
reported equal-weight configuration.}
\label{a2:fig:p2s:selection-weights}
\end{figure}

Table~\ref{a2:tab:p2s:selection-weights} and
Fig.~\ref{a2:fig:p2s:selection-weights} show the effect of representation
preferences. At ELA weights 0.45 and 0.55, 36 and 39 of the original
50 recipes are retained. Nevertheless, mean joint coverage distance
changes by only $-0.15\%$ and $-0.32\%$, respectively, and the 95th
percentile remains approximately 0.568. These nearby preferences therefore
produce different selections with closely comparable aggregate coverage.

Larger preference changes make the trade-off more pronounced. At the
performance-only endpoint, mean performance-space coverage distance
decreases from 0.184 to 0.147, while mean ELA-space distance increases
from 0.209 to 0.359. At the ELA-only endpoint, the corresponding values
are 0.182 in ELA space and 0.215 in performance space. Each endpoint shares
19 recipes with the baseline. Under the common joint metric, maximum
coverage distance rises from 0.831 to 3.806 and 1.174 at the performance-only
and ELA-only endpoints, respectively. Thus, prioritizing one perspective
can leave some candidates less well represented from the combined
perspective. The equal-weight configuration provides a balanced reference,
while the weights remain meaningful controls for studies with a different
structural or behavioral emphasis.

\begin{table*}[!t]
\centering

\scriptsize
\setlength{\tabcolsep}{7pt}
\caption{Representation-weight sensitivity with fixed
$(\lambda_1,\lambda_2)=(1,0.5)$ and
$w_{\mathrm{perf}}=1-w_{\mathrm{ELA}}$.
$O$ is overlap with the reported 50-recipe suite; $F$ gives counts in
Families~1--4. $C_E$ and $C_P$ are mean nearest-representative distances
in normalized ELA and performance space. $C_J$, $Q_{95}$, and $M_J$ are
the mean, 95th percentile, and maximum in the fixed equal-weight joint
metric; $N_J$ and $m_J$ are mean nearest-neighbor and minimum pairwise
within-suite distances in that same metric. Smaller coverage distances
and larger spacing distances are preferred for their respective criteria.
The reported configuration is bold.}
\label{a2:tab:p2s:selection-weights}
\begin{tabular}{@{}llllllllll@{}}
\toprule
$w_{\mathrm{ELA}}$ & $O$ & $F$ & $C_E$ & $C_P$ & $C_J$ & $Q_{95}$ & $M_J$ & $N_J$ & $m_J$ \\
\midrule
0.00 & 19 & 8/12/13/17 & 0.359 & 0.147 & 0.364 & 1.152 & 3.806 & 0.649 & 0.145 \\
0.25 & 31 & 8/12/10/20 & 0.232 & 0.172 & 0.250 & 0.642 & 0.905 & 0.741 & 0.181 \\
0.45 & 36 & 8/11/11/20 & 0.208 & 0.178 & 0.241 & 0.568 & 0.823 & 0.774 & 0.262 \\
\textbf{0.50} & \textbf{50} & \textbf{8/11/11/20} & \textbf{0.209} & \textbf{0.184} & \textbf{0.242} & \textbf{0.568} & \textbf{0.831} & \textbf{0.807} & \textbf{0.251} \\
0.55 & 39 & 8/12/10/20 & 0.204 & 0.183 & 0.241 & 0.568 & 0.798 & 0.787 & 0.262 \\
0.75 & 31 & 8/12/10/20 & 0.195 & 0.196 & 0.248 & 0.665 & 0.863 & 0.768 & 0.197 \\
1.00 & 19 & 8/11/11/20 & 0.182 & 0.215 & 0.301 & 0.700 & 1.174 & 0.748 & 0.209 \\
\bottomrule
\end{tabular}
\end{table*}

\subsection{Coverage and Within-Suite Spacing}
\label{a2:ssec:p2s:selection-sensitivity-spacing}

The spacing sweep is more stable in membership
(Table~\ref{a2:tab:p2s:selection-spacing}): all nine configurations retain
45--50 baseline recipes and preserve the same family allocation,
8/11/11/20. Mean joint coverage distance lies between 0.241580 and
0.241585, and both the 95th percentile and maximum remain unchanged.
Relative to coverage-only refinement, the reported spacing rewards
increase mean within-suite nearest-neighbor distance by 4.55\% and
minimum pairwise distance by 2.40\%, with only a 0.002\% increase in
mean coverage distance.

\begin{figure}[!t]
\centering
\includegraphics[width=\columnwidth]{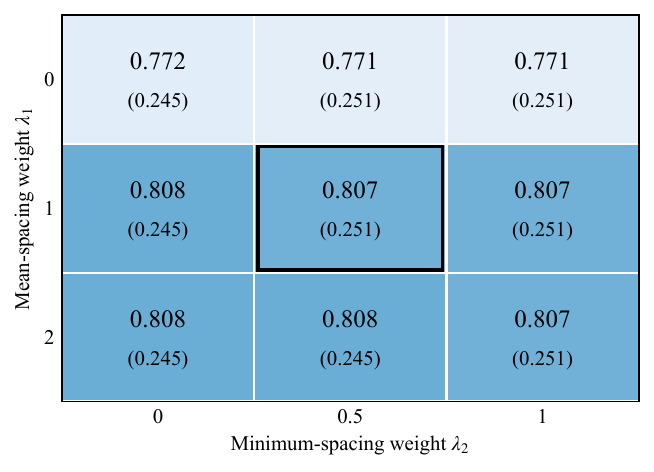}
\caption{Within-suite dispersion over the spacing-weight
grid, measured in the fixed equal-weight joint metric. Each cell shows the
mean nearest-neighbor distance, with minimum pairwise distance in
parentheses; darker shading indicates larger mean spacing. The outlined
cell is the reported $(\lambda_1,\lambda_2)=(1,0.5)$ setting. Coverage
distances are reported in Table~\ref{a2:tab:p2s:selection-spacing}.}
\label{a2:fig:p2s:selection-spacing}
\end{figure}

Figure~\ref{a2:fig:p2s:selection-spacing} separates the roles of the two
rewards. Rewarding mean spacing increases it from approximately 0.772 to
0.808; the minimum-spacing reward can instead favor a slightly lower mean
spacing together with a higher minimum. Doubling either coefficient
separately retains 49 or 50 baseline recipes. For this catalog, the
spacing terms therefore adjust within-suite dispersion while leaving
overall representation nearly unchanged.

\begin{table*}[t]
\centering

\scriptsize
\setlength{\tabcolsep}{7pt}
\caption{Spacing-weight sensitivity at
$w_{\mathrm{ELA}}=w_{\mathrm{perf}}=0.5$. Symbols follow
Table~\ref{a2:tab:p2s:selection-weights}. All configurations select
8/11/11/20 recipes from Families~1--4. Additional digits in $C_J$ expose
the very small coverage differences. The reported configuration is bold.}
\label{a2:tab:p2s:selection-spacing}
\begin{tabular}{@{}llllllllll@{}}
\toprule
$\lambda_1$ & $\lambda_2$ & $O$ & $C_E$ & $C_P$ & $C_J$ & $Q_{95}$ & $M_J$ & $N_J$ & $m_J$ \\
\midrule
0 & 0   & 45 & 0.207 & 0.180 & 0.241580 & 0.568 & 0.831 & 0.772 & 0.245 \\
0 & 0.5 & 46 & 0.207 & 0.180 & 0.241585 & 0.568 & 0.831 & 0.771 & 0.251 \\
0 & 1   & 46 & 0.207 & 0.180 & 0.241585 & 0.568 & 0.831 & 0.771 & 0.251 \\
1 & 0   & 49 & 0.209 & 0.184 & 0.241580 & 0.568 & 0.831 & 0.808 & 0.245 \\
\textbf{1} & \textbf{0.5} & \textbf{50} & \textbf{0.209} & \textbf{0.184} & \textbf{0.241585} & \textbf{0.568} & \textbf{0.831} & \textbf{0.807} & \textbf{0.251} \\
1 & 1   & 50 & 0.209 & 0.184 & 0.241585 & 0.568 & 0.831 & 0.807 & 0.251 \\
2 & 0   & 49 & 0.209 & 0.184 & 0.241580 & 0.568 & 0.831 & 0.808 & 0.245 \\
2 & 0.5 & 49 & 0.209 & 0.184 & 0.241580 & 0.568 & 0.831 & 0.808 & 0.245 \\
2 & 1   & 50 & 0.209 & 0.184 & 0.241585 & 0.568 & 0.831 & 0.807 & 0.251 \\
\bottomrule
\end{tabular}
\end{table*}

\section{Complete Empirical Study}
\label{a2:sec:p2s:empirical}

This section presents the full experimental
protocols, results, and analyses for the three studies summarized in
Section~\ref{p2:sec:p2:empirical} of the main text.

The first experiment characterizes Types~1--3
relative to their Type~0 sources in the same structural and behavioral
spaces used for curation.
The second compares representative optimizers on $\mathcal{S}_{20}$ and
analyzes final performance, success, and convergence under a common budget.
The third demonstrates recipe-level sensitivity analysis through a matched sweep of
directional conditioning in two structural contexts that differ only by
rotation.
{
The realization study uses the measurement and
feature-preparation protocols in
Sections~\ref{p2:ssec:p2:wf-measure} and~\ref{p2:ssec:p2:wf-features} of the main text.
}

\subsection{Realization-Mechanism Characterization}
\label{a2:ssec:p2:empirical-realizations}

\subsubsection{Question and experimental design}
This experiment instantiates the realization protocol of
Section~\ref{p2:ssec:p2:wf-realizations} of the main text.
It asks how Types~1--3 displace a selected recipe from its Type~0 source in measured landscape structure and observed optimizer behavior.
The objective is to quantify whether the modes exhibit the intended progression from the least generative intervention, through controlled diversification, to broader template-conditioned augmentation, and to identify source-dependent departures from that average pattern.

Four source recipes were chosen from $\mathcal{S}_{50}$, one per family.
Within each family, the cleaned ELA and performance centroids of its $\mathcal{S}_{50}$ members were computed separately.
Distances to the two centroids were divided by the corresponding 10\% trimmed-mean pairwise-distance scales and combined with equal weights; the suite member with the smallest joint centroid distance was retained.
This produced \texttt{f01\_r007}, \texttt{f02\_r072}, \texttt{f03\_r025}, and \texttt{f04\_r010} for Families~1--4, respectively.
{
The selected recipes are therefore central representatives of their
respective $\mathcal{S}_{50}$ family subsets.
}

For each source, ten fixed JSON instances were generated under each of
Types~1, 2, and~3; these concrete instances formed the units of optimizer-performance
evaluation.
The stored recipe supplied the Type~0 reference, giving 120 new realizations
and 124 analyzed instances in total.
ELA used the same fixed improved Latin-hypercube sample of $30{,}000$ points
as the curation study.
Performance measurement used the same seven optimizers, 11 runs, and five evaluation checkpoints,
producing 35 median log-error coordinates per instance.

The ELA preparation rules, 27 retained features, imputation values,
winsorization limits, and median/MAD scaling constants were fixed from the
curation recipe catalog.
The 35-coordinate performance ordering and its robust-scaling constants were fixed in
the same way.
{
The realizations use the coordinate system established during curation,
so their displacements are measured on the same reference scale.
}

Let $a(i)$ denote the Type~0 source of realization $i$, and let $\mathbf{u}$ and $\mathbf{v}$ denote the cleaned ELA and performance vectors.
Using the same 10\% trimmed-mean scales as suite selection, $s_{\mathrm{ELA}}=56.7939$ and $s_{\mathrm{perf}}=17.6457$, the reported source displacements are
\begin{align}
\Delta_{\mathrm{ELA}}(i)
 &=\frac{\lVert\mathbf{u}_i-\mathbf{u}_{a(i)}\rVert_2}{s_{\mathrm{ELA}}}, \label{a2:eq:p2:realization-ela}\\
\Delta_{\mathrm{perf}}(i)
 &=\frac{\lVert\mathbf{v}_i-\mathbf{v}_{a(i)}\rVert_2}{s_{\mathrm{perf}}}, \label{a2:eq:p2:realization-isa}\\
\Delta_{\mathrm{joint}}(i)
 &=\tfrac{1}{2}\Delta_{\mathrm{ELA}}(i)
  +\tfrac{1}{2}\Delta_{\mathrm{perf}}(i). \label{a2:eq:p2:realization-joint}
\end{align}
All displacements are computed in the full cleaned
landscape-feature and algorithm-performance spaces.

\subsubsection{Aggregate displacement}
\begin{figure*}[t]
\centering
\PtwoDistancePanel{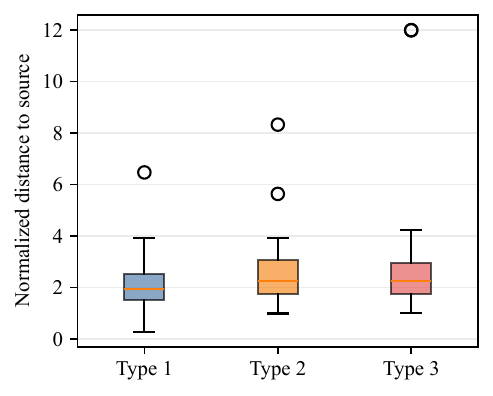}{ELA}{a}\hfill
\PtwoDistancePanel{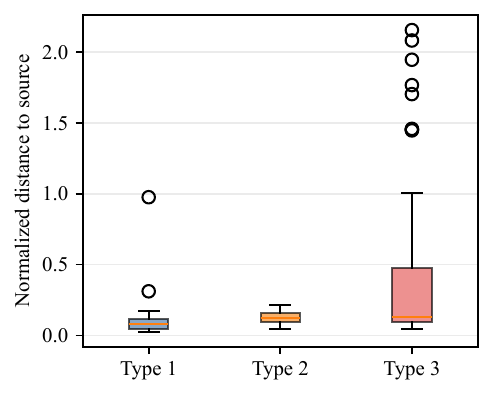}{Performance}{b}\hfill
\PtwoDistancePanel{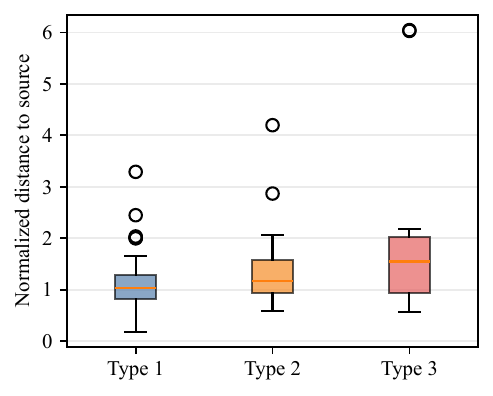}{Joint}{c}
\caption{Full-space normalized displacement from
the corresponding Type~0 source in (a) ELA, (b) performance, and (c) the
equally weighted joint representation. Each box summarizes 40 realizations,
ten per source recipe, for one realization type. Boxes span the interquartile
range, horizontal lines mark medians, and circles denote observations beyond
the whiskers.}
\label{a2:fig:p2:realization-distance}
\end{figure*}

Table~\ref{a2:tab:p2:realization-distance} and Fig.~\ref{a2:fig:p2:realization-distance} summarize the 40 realizations of each type.
Both the mean and median joint displacement increase from Type~1 to Type~2 and then Type~3.
Type~1 has the smallest mean performance and joint effects, while Type~2 produces a modest additional displacement.
Type~3 has the largest aggregate effect and the widest behavioral dispersion: its mean performance displacement is approximately four times that of Type~2.
This pooled ordering supports the intended progression from minimal
intervention under Type~1 to broader augmentation under Type~3.

\begin{table}[t]
\centering
\scriptsize
\setlength{\tabcolsep}{2.5pt}
\caption{Full-space normalized displacement from the corresponding Type~0
source recipe. Each type summarizes 40 realizations from four source recipes.
Sample SDs are reported in parentheses beside the means.}
\label{a2:tab:p2:realization-distance}
\begin{tabular}{@{}llccc@{}}
\toprule
Mode & Statistic & ELA & Performance & Joint \\
\midrule
       & Mean (SD) & 2.203 (1.120) & 0.109 (0.150) & 1.156 (0.583) \\
\multirow{-2}{*}{Type~1}
       & Median    & 1.955 & 0.083 & 1.031 \\
\rowcolor{gray!10}
       & Mean (SD) & 2.630 (1.362) & 0.122 (0.044) & 1.376 (0.683) \\
\rowcolor{gray!10}
\multirow{-2}{*}{Type~2}
       & Median    & 2.239 & 0.126 & 1.161 \\
       & Mean (SD) & 2.889 (2.276) & 0.502 (0.693) & 1.695 (1.132) \\
\multirow{-2}{*}{Type~3}
       & Median    & 2.259 & 0.130 & 1.548 \\
\bottomrule
\end{tabular}
\end{table}

The ELA displacement of Type~1 is not negligible, despite the preservation of
internal parameter values and center geometry.
This result is consistent with the bounded-domain qualification in
Section~\ref{p2:ssec:p2:wf-realizations} of the main text: a rigid translation changes the part
of an asymmetric or heterogeneous landscape exposed inside
$[-100,100]^{30}$, its relation to the boundary, and potentially
offset-sensitive feature values.
{
Type~1 makes the smallest generative intervention and produces the smallest
mean performance displacement in this experiment, while allowing measurable
structural displacement within the bounded domain.
}

\subsubsection{Descriptive projections and scope}
\begin{figure*}[t]
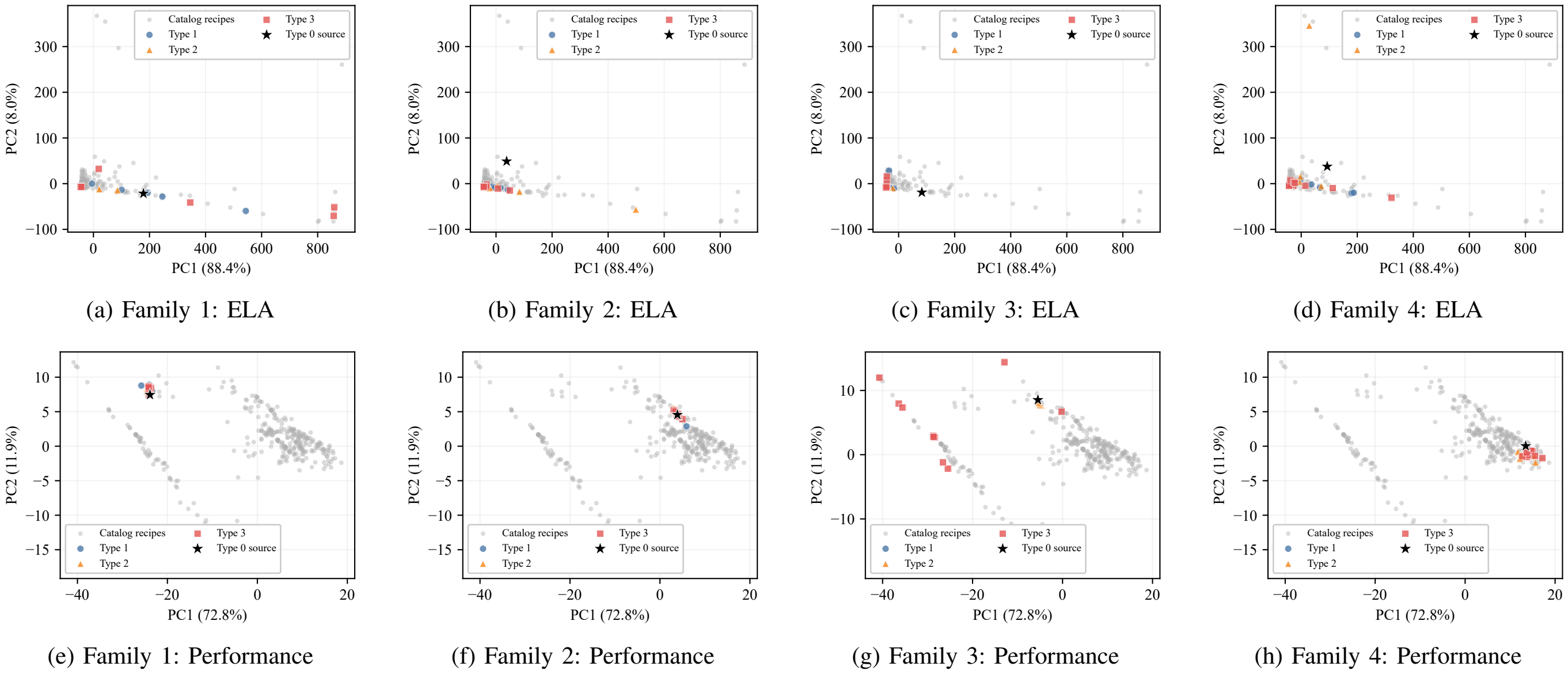

\centering
\PtwoProjectionPanel{ela}{pca}{1}{a}\hfill
\PtwoProjectionPanel{ela}{pca}{2}{b}\hfill
\PtwoProjectionPanel{ela}{pca}{3}{c}\hfill
\PtwoProjectionPanel{ela}{pca}{4}{d}
\par\medskip
\PtwoProjectionPanel{isa}{pca}{1}{e}\hfill
\PtwoProjectionPanel{isa}{pca}{2}{f}\hfill
\PtwoProjectionPanel{isa}{pca}{3}{g}\hfill
\PtwoProjectionPanel{isa}{pca}{4}{h}
\caption{PCA projections in ELA space
(a)--(d) and performance space
(e)--(h), with Families~1--4 arranged from left to
right in each row. Gray points are recipes in the curation catalog,
colored points are Types~1--3, and black stars mark the four Type~0 sources.
The PCA models were fitted on the curation recipes and then used to project
the realizations.}
\label{a2:fig:p2:realization-pca}
\end{figure*}

Figure~\ref{a2:fig:p2:realization-pca} projects the realizations into PCA models fitted only on the curation recipe catalog.
The first two components explain 96.4\% of ELA variance and 84.8\% of performance variance.
Figure~\ref{a2:fig:p2:realization-umap} provides the corresponding UMAP views using 15 neighbors, minimum distance 0.1, and fixed random state 42.
{
These projections visualize the measured variation; the quantitative
displacements in Eqs.~\eqref{a2:eq:p2:realization-ela}--\eqref{a2:eq:p2:realization-joint}
use the full feature spaces.
}

\begin{figure*}[t]
\centering
\PtwoProjectionPanel{ela}{umap}{1}{a}\hfill
\PtwoProjectionPanel{ela}{umap}{2}{b}\hfill
\PtwoProjectionPanel{ela}{umap}{3}{c}\hfill
\PtwoProjectionPanel{ela}{umap}{4}{d}
\par\medskip
\PtwoProjectionPanel{isa}{umap}{1}{e}\hfill
\PtwoProjectionPanel{isa}{umap}{2}{f}\hfill
\PtwoProjectionPanel{isa}{umap}{3}{g}\hfill
\PtwoProjectionPanel{isa}{umap}{4}{h}
\caption{UMAP projections in ELA space
(a)--(d) and performance space
(e)--(h), with Families~1--4 arranged from left to
right in each row. Gray points show catalog recipes, colored points show
Types~1--3, and black stars identify the Type~0 sources.
The panels emphasize local relationships; full-dimensional
distances are reported in Table~\ref{a2:tab:p2:realization-distance}.}
\label{a2:fig:p2:realization-umap}
\end{figure*}

\subsection{Comparative Optimizer Evaluation on \texorpdfstring{$\mathcal{S}_{20}$}{S20}}
\label{a2:ssec:p2:empirical-comparison}

\subsubsection{Experimental protocol}
The balanced $\mathcal{S}_{20}$ from
Section~\ref{p2:sssec:p2:application-s20} of the main text was evaluated with three
optimization algorithms representing matrix-adaptation, particle-swarm, and adaptive
differential-evolution search: MA-ES~\cite{beyer2017simplify},
TAPSO~\cite{xia2020triple}, and L-SRTDE~\cite{stanovov2024success}.
None of these algorithms was included in the seven-optimizer
portfolio used to construct the behavioral representation in
Section~\ref{p2:ssec:p2:wf-measure} of the main text.
Although MA-ES, TAPSO, and L-SRTDE are related to the broader CMA-ES, PSO, and DE algorithm families represented in that portfolio, respectively, they are distinct variants with different search mechanisms and exhibit different empirical behavior.
The comparison therefore evaluates the selected suite using algorithms that were not directly involved in its curation.

{
The 20 recipes are those selected in
Section~\ref{p2:sssec:p2:application-s20} of the main text and listed in
Table~\ref{p2:tab:p2:app-s20} of that paper.
}
For every recipe, 31 Type~1 realizations were generated as
described in Section~\ref{p2:ssec:p2:wf-realizations} of the main text.
Realization identifiers were matched across algorithms, so each optimizer was evaluated on the same 31 concrete landscapes derived from a recipe; distinct algorithm seeds from a deterministic schedule were used within that matched design.
Every run received a budget of $10^6$ function evaluations (FEs), producing $20\times31\times3=1860$ completed runs.
Best-so-far error was recorded every 1000 FEs for convergence analysis.
The reported final values are the raw absolute errors $|f_{\mathrm{best}}-f^\star|$.
Success denotes a final absolute error no larger than $10^{-8}$.
The three algorithms were evaluated using their recommended or default
configurations.

\subsubsection{Final-error and success results}
Table~\ref{a2:tab:p2:s20-overall} gives whole-study descriptive summaries.
L-SRTDE has the lowest mean and median final error, the highest success rate, the best mean within-recipe rank, and the lowest recipe-level mean error on 17 of the 20 recipes.
{
MA-ES obtains the lowest recipe-level mean error on the remaining three
recipes; TAPSO has the lowest mean on none of the recipes.
}
{
The pooled means summarize heterogeneous recipes. The inferential comparison
in Section~\ref{a2:sssec:p2:s20-inference} instead treats each recipe as one block.
}

\begin{table}[t]
\centering
\scriptsize
\setlength{\tabcolsep}{3.5pt}
\caption{Overall results on $\mathcal{S}_{20}$
across 620 Type~1 runs per algorithm. Mean, SD, and Median summarize pooled
final raw absolute errors; Success is the percentage of runs with final error
$\leq10^{-8}$. Rank is the mean within-recipe rank, and Best mean counts
recipes on which the algorithm obtains the lowest mean final error across
31 realizations.}
\label{a2:tab:p2:s20-overall}
\begin{tabular}{@{}lrrrrrr@{}}
\toprule
Algorithm & Mean & SD & Median & Success & Rank & Best mean \\
\midrule
MA-ES & 17.683 & 46.922 & 0.1181 & 30.0\% & 2.30 & 3 \\
TAPSO & 10.246 & 29.326 & 0.3236 & 0.0\% & 2.55 & 0 \\
L-SRTDE & 5.286 & 15.086 & $2.27\mathrm{e}{-13}$ & 64.7\% & 1.15 & 17 \\
\bottomrule
\end{tabular}
\end{table}

The complete recipe-level results are reported in
Table~\ref{a2:tab:p2:s20-recipe-results}.
For each recipe and algorithm, the table gives the mean and standard deviation
of the final absolute error across the 31 matched Type~1 realizations.
It also reports the success rate (SR), defined as the percentage of runs whose
final absolute error does not exceed $10^{-8}$.
These measures provide complementary information: the mean and standard
deviation describe the magnitude and variability of the final error, whereas
SR measures the reliability with which an algorithm reaches the prescribed
accuracy target.
For example, MA-ES reaches the target on 30 of the 31 realizations of
\texttt{f03\_r016}, giving an SR of 96.8\%, but its single unsuccessful run
raises the mean error to 0.396 and the standard deviation to 2.20.
Conversely, an algorithm may substantially reduce the error while reporting
an SR of 0\% if none of its runs crosses the strict $10^{-8}$ threshold.

\begin{table}[t]
\centering
\scriptsize
\setlength{\tabcolsep}{2pt}
\renewcommand{\arraystretch}{1.0}
\caption{Recipe-level final results on $\mathcal{S}_{20}$ over 31 Type~1
realizations per recipe. For each algorithm,
Error reports the mean raw absolute error with
sample SD in parentheses on the second line, and SR denotes
the percentage of runs with final error
$\leq10^{-8}$.
Compact \texttt{e} notation denotes powers of ten.}
\label{a2:tab:p2:s20-recipe-results}
\rowcolors{4}{gray!12}{white}
\begin{tabular}{@{}lcccccc@{}}
\toprule
\multirow{2}{*}{Recipe}
& \multicolumn{2}{c}{MA-ES}
& \multicolumn{2}{c}{TAPSO}
& \multicolumn{2}{c}{L-SRTDE} \\
\cmidrule(lr){2-3}\cmidrule(lr){4-5}\cmidrule(l){6-7}
& Error & SR & Error & SR & Error & SR \\
\midrule
\rowcolor{gray!28}\multicolumn{7}{@{}l}{\textit{Family~1}} \\
\texttt{f01\_r007} & \PtwoErrorCell{2.57e-6}{1.79e-6} & 0.0\% & \PtwoErrorCell{7.06e-3}{6.10e-3} & 0.0\% & \PtwoErrorCell{1.66e-13}{7.63e-14} & 100.0\% \\[2.0ex]
\texttt{f01\_r008} & \PtwoErrorCell{3.99e+0}{9.14e-1} & 0.0\% & \PtwoErrorCell{2.44e-1}{9.59e-2} & 0.0\% & \PtwoErrorCell{0}{0} & 100.0\% \\[2.0ex]
\texttt{f01\_r022} & \PtwoErrorCell{8.57e-14}{4.06e-14} & 100.0\% & \PtwoErrorCell{2.12e-3}{2.46e-3} & 0.0\% & \PtwoErrorCell{8.94e-14}{3.47e-14} & 100.0\% \\[2.0ex]
\texttt{f01\_r026} & \PtwoErrorCell{9.19e-11}{4.05e-10} & 100.0\% & \PtwoErrorCell{1.50e-1}{9.46e-2} & 0.0\% & \PtwoErrorCell{8.94e-14}{3.47e-14} & 100.0\% \\[2.0ex]
\texttt{f01\_r031} & \PtwoErrorCell{3.30e-5}{8.17e-6} & 0.0\% & \PtwoErrorCell{3.38e-1}{1.26e-1} & 0.0\% & \PtwoErrorCell{0}{0} & 100.0\% \\[2.0ex]
\midrule
\rowcolor{gray!28}\multicolumn{7}{@{}l}{\textit{Family~2}} \\
\texttt{f02\_r005} & \PtwoErrorCell{1.32e-13}{7.21e-14} & 100.0\% & \PtwoErrorCell{2.32e+0}{1.83e+0} & 0.0\% & \PtwoErrorCell{1.75e-13}{7.56e-14} & 100.0\% \\[2.0ex]
\texttt{f02\_r040} & \PtwoErrorCell{1.32e-13}{7.32e-14} & 100.0\% & \PtwoErrorCell{2.71e-2}{1.42e-2} & 0.0\% & \PtwoErrorCell{1.60e-13}{7.06e-14} & 100.0\% \\[2.0ex]
\texttt{f02\_r043} & \PtwoErrorCell{1.95e-2}{1.08e-1} & 90.3\% & \PtwoErrorCell{7.85e-2}{4.03e-2} & 0.0\% & \PtwoErrorCell{1.64e-13}{6.95e-14} & 100.0\% \\[2.0ex]
\texttt{f02\_r067} & \PtwoErrorCell{2.95e+0}{9.50e-1} & 0.0\% & \PtwoErrorCell{1.10e-1}{6.96e-2} & 0.0\% & \PtwoErrorCell{1.51e-3}{8.38e-3} & 96.8\% \\[2.0ex]
\texttt{f02\_r068} & \PtwoErrorCell{2.27e+0}{7.29e-1} & 0.0\% & \PtwoErrorCell{2.42e-1}{1.76e-1} & 0.0\% & \PtwoErrorCell{9.23e-9}{5.14e-8} & 96.8\% \\[2.0ex]
\midrule
\rowcolor{gray!28}\multicolumn{7}{@{}l}{\textit{Family~3}} \\
\texttt{f03\_r016} & \PtwoErrorCell{3.96e-1}{2.20e+0} & 96.8\% & \PtwoErrorCell{2.55e-3}{3.68e-3} & 0.0\% & \PtwoErrorCell{8.76e-14}{3.78e-14} & 100.0\% \\[2.0ex]
\texttt{f03\_r021} & \PtwoErrorCell{6.68e-6}{6.17e-6} & 12.9\% & \PtwoErrorCell{8.31e-3}{5.32e-3} & 0.0\% & \PtwoErrorCell{1.90e-13}{8.41e-14} & 100.0\% \\[2.0ex]
\texttt{f03\_r052} & \PtwoErrorCell{6.51e+0}{3.37e-1} & 0.0\% & \PtwoErrorCell{8.73e+0}{1.33e+0} & 0.0\% & \PtwoErrorCell{6.15e+0}{5.14e-5} & 0.0\% \\[2.0ex]
\texttt{f03\_r055} & \PtwoErrorCell{2.45e-5}{2.93e-5} & 0.0\% & \PtwoErrorCell{1.30e+0}{9.70e-1} & 0.0\% & \PtwoErrorCell{4.24e-13}{2.09e-13} & 100.0\% \\[2.0ex]
\texttt{f03\_r077} & \PtwoErrorCell{7.03e-1}{7.05e-1} & 0.0\% & \PtwoErrorCell{1.90e+0}{9.75e-1} & 0.0\% & \PtwoErrorCell{1.29e-4}{2.00e-4} & 0.0\% \\[2.0ex]
\midrule
\rowcolor{gray!28}\multicolumn{7}{@{}l}{\textit{Family~4}} \\
\texttt{f04\_r011} & \PtwoErrorCell{1.82e+1}{1.22e+1} & 0.0\% & \PtwoErrorCell{7.59e+0}{6.56e+0} & 0.0\% & \PtwoErrorCell{4.93e+0}{3.77e+0} & 0.0\% \\[2.0ex]
\texttt{f04\_r079} & \PtwoErrorCell{4.30e+1}{1.76e+1} & 0.0\% & \PtwoErrorCell{1.31e+1}{7.09e+0} & 0.0\% & \PtwoErrorCell{1.40e+0}{8.26e-2} & 0.0\% \\[2.0ex]
\texttt{f04\_r084} & \PtwoErrorCell{6.62e+1}{3.16e+1} & 0.0\% & \PtwoErrorCell{3.83e+1}{1.79e+1} & 0.0\% & \PtwoErrorCell{2.36e+1}{1.09e-2} & 0.0\% \\[2.0ex]
\texttt{f04\_r090} & \PtwoErrorCell{1.21e+1}{2.88e+0} & 0.0\% & \PtwoErrorCell{1.12e+1}{4.82e+0} & 0.0\% & \PtwoErrorCell{5.09e+0}{2.41e-1} & 0.0\% \\[2.0ex]
\texttt{f04\_r095} & \PtwoErrorCell{1.97e+2}{5.65e+1} & 0.0\% & \PtwoErrorCell{1.19e+2}{5.29e+1} & 0.0\% & \PtwoErrorCell{6.45e+1}{1.69e+1} & 0.0\% \\[2.0ex]
\bottomrule
\end{tabular}
\end{table}

The family summaries reveal substantial heterogeneity within the selected suite.
L-SRTDE's success rate changes from 100.0\% in Family~1 to 98.7\%, 60.0\%, and 0.0\% in Families~2--4; the corresponding MA-ES rates are 40.0\%, 58.1\%, 21.9\%, and 0.0\%.
No TAPSO run reaches the strict success threshold, although its median final errors remain finite and it outperforms MA-ES by mean error on nine individual recipes.
Family~4 is the clearest difficult regime for this portfolio and budget: no algorithm succeeds, and the family-level median final errors are 5.20 for L-SRTDE, 14.79 for TAPSO, and 37.95 for MA-ES.

\subsubsection{Inferential comparison}
\label{a2:sssec:p2:s20-inference}
To avoid treating 31 realizations of the same recipe as 31 independent benchmark problems, inferential tests use one value per recipe and algorithm: the mean final raw absolute error over its matched realizations.
A Friedman test across the 20 recipe blocks rejects equal algorithm performance ($\chi_F^2=22.30$, $p=1.44\times10^{-5}$).
Pairwise two-sided Wilcoxon signed-rank tests with Holm correction are reported in Table~\ref{a2:tab:p2:s20-statistics}.
Because absolute-error scales differ among recipes, the recipe-blocked Friedman result and head-to-head counts provide the primary scale-insensitive evidence; the Wilcoxon tests are interpreted as complementary paired comparisons of the recipe-level means.
L-SRTDE differs significantly from both alternatives at $\alpha=0.05$ and has the lower mean error on 17 of 20 recipes relative to MA-ES and on all 20 relative to TAPSO.
The MA-ES--TAPSO difference is not significant: their head-to-head mean-error count is 11--9 and the adjusted $p$-value is 0.294.

\begin{table}[t]
\centering
\scriptsize
\setlength{\tabcolsep}{4pt}
\caption{Pairwise two-sided Wilcoxon signed-rank
comparisons of recipe-level mean final raw absolute
errors. Reported $p$-values use Holm correction over the three comparisons.
$W$ is the Wilcoxon test statistic; significance is
assessed at $\alpha=0.05$.}
\label{a2:tab:p2:s20-statistics}
\begin{tabular}{@{}lccc@{}}
\toprule
Comparison & $W$ & Adjusted $p$ & Result \\
\midrule
MA-ES vs. TAPSO & 76 & 0.294 & Not significant \\
MA-ES vs. L-SRTDE & 6 & $5.34\times10^{-5}$ & L-SRTDE lower \\
TAPSO vs. L-SRTDE & 0 & $5.72\times10^{-6}$ & L-SRTDE lower \\
\bottomrule
\end{tabular}
\end{table}

\subsubsection{Complete convergence results}

\begin{figure*}[t]
\centering
\PtwoRecipeSubfigure{a}{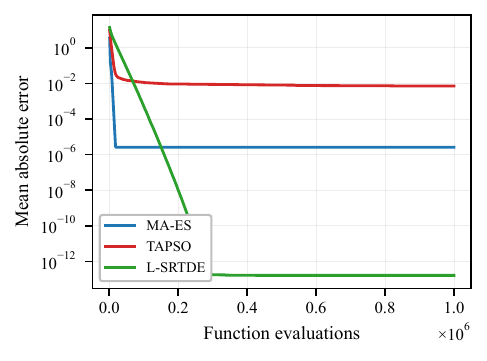}\hfill
\PtwoRecipeSubfigure{b}{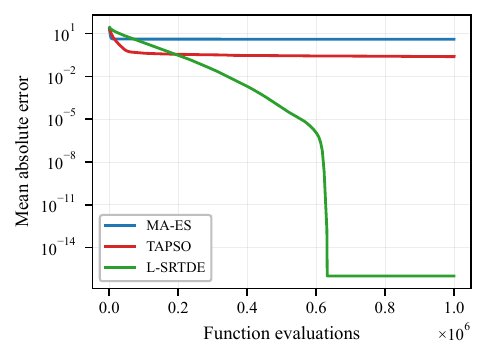}\hfill
\PtwoRecipeSubfigure{c}{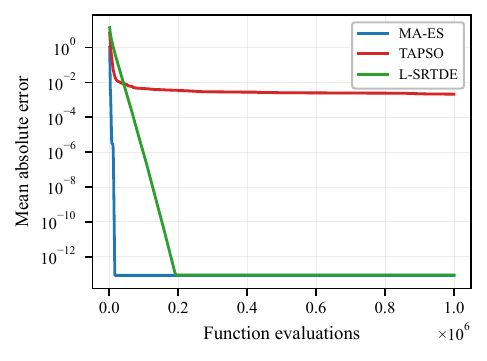}
\par\medskip
\PtwoRecipeSubfigurePair{d}{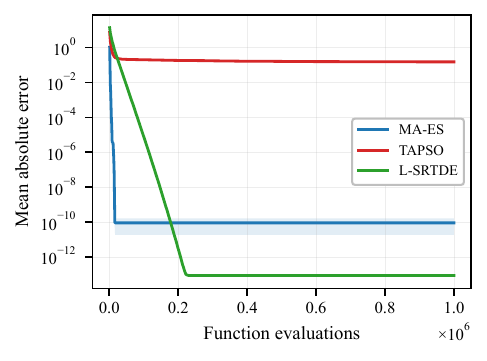}{e}{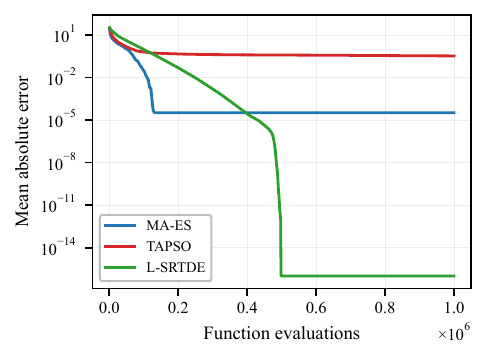}
\caption{Complete convergence results for the five Family~1 recipes in
$\mathcal{S}_{20}$.
Lines show mean best-so-far raw absolute error over
31 matched Type~1 realizations; shaded bands denote $\pm$ one standard error.
The FE axis is linear and the error axis is logarithmic.}
\label{a2:fig:p2:s20-convergence-f1}
\end{figure*}

\begin{figure*}[!t]
\centering
\PtwoRecipeSubfigure{a}{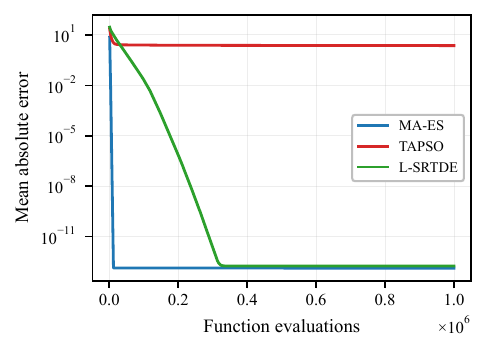}\hfill
\PtwoRecipeSubfigure{b}{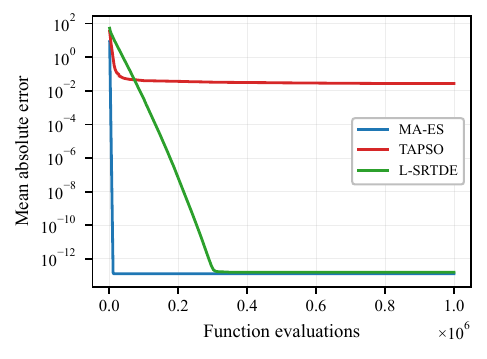}\hfill
\PtwoRecipeSubfigure{c}{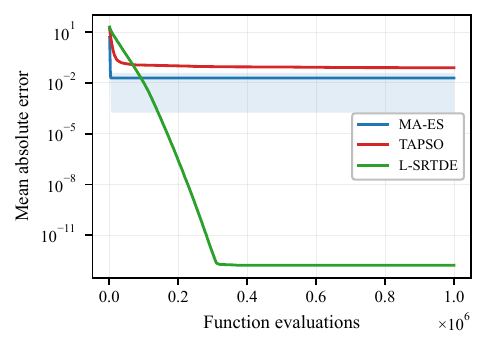}
\par\medskip
\PtwoRecipeSubfigurePair{d}{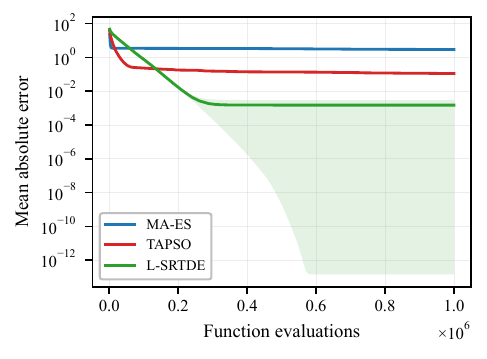}{e}{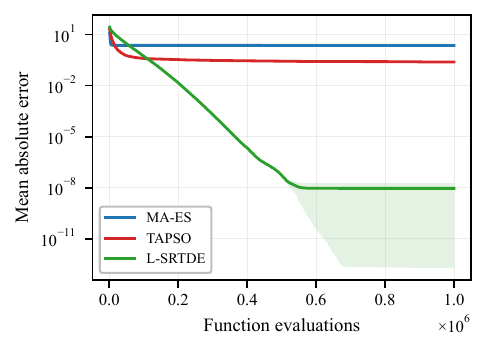}
\caption{Complete convergence results for the five Family~2 recipes in
$\mathcal{S}_{20}$.
Lines show mean best-so-far raw absolute error over
31 matched Type~1 realizations; shaded bands denote $\pm$ one standard error.
The FE axis is linear and the error axis is logarithmic.
The wide L-SRTDE band in panel (d), \texttt{f02\_r067}, reflects one
unsuccessful realization.}
\label{a2:fig:p2:s20-convergence-f2}
\end{figure*}

\begin{figure*}[t]
\centering
\PtwoRecipeSubfigure{a}{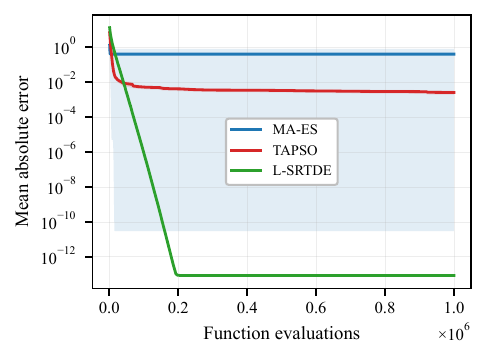}\hfill
\PtwoRecipeSubfigure{b}{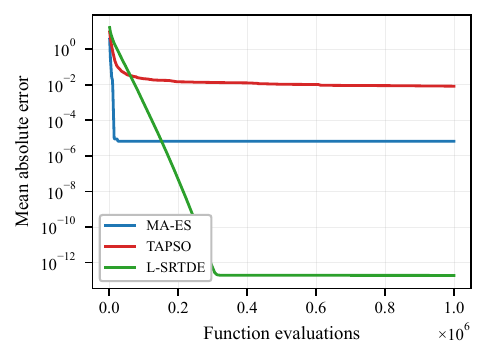}\hfill
\PtwoRecipeSubfigure{c}{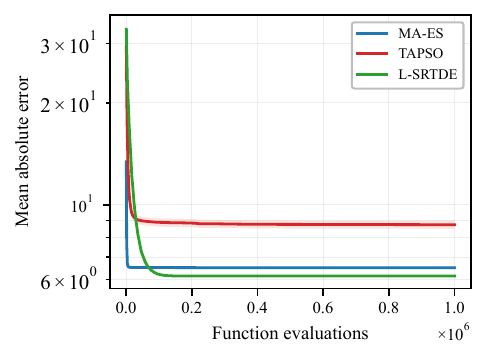}
\par\medskip
\PtwoRecipeSubfigurePair{d}{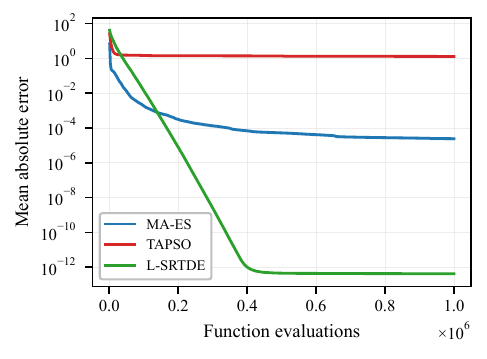}{e}{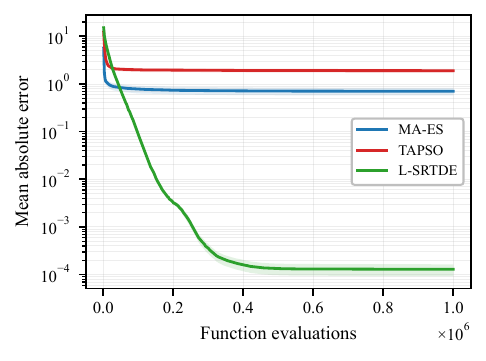}
\caption{Complete convergence results for the five Family~3 recipes in
$\mathcal{S}_{20}$.
Lines show mean best-so-far raw absolute error over
31 matched Type~1 realizations; shaded bands denote $\pm$ one standard error.
The FE axis is linear and the error axis is logarithmic.}
\label{a2:fig:p2:s20-convergence-f3}
\end{figure*}

\begin{figure*}[!t]
\centering
\PtwoRecipeSubfigure{a}{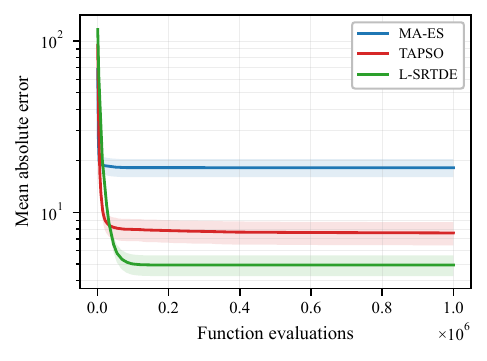}\hfill
\PtwoRecipeSubfigure{b}{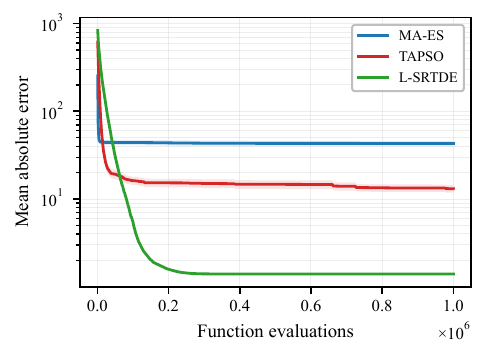}\hfill
\PtwoRecipeSubfigure{c}{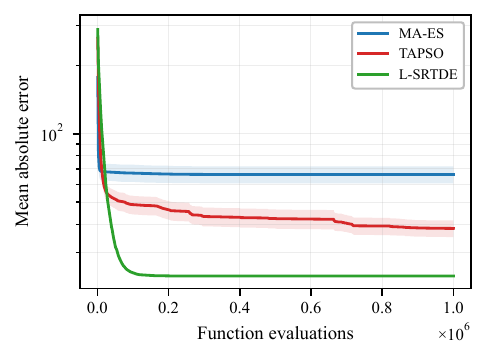}
\par\medskip
\PtwoRecipeSubfigurePair{d}{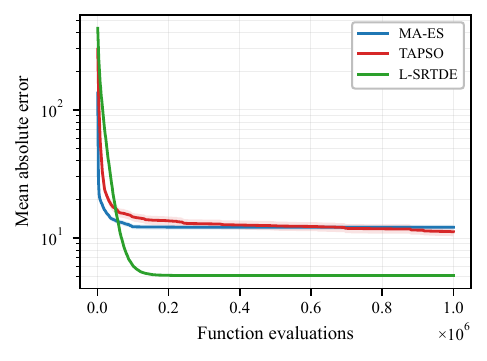}{e}{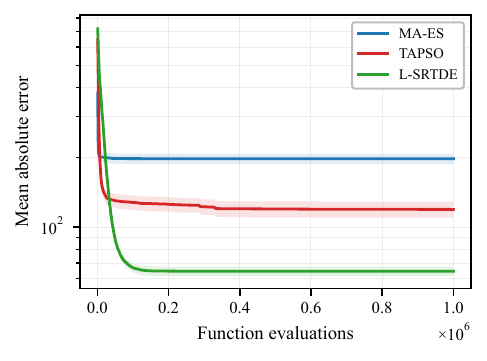}
\caption{Complete convergence results for the five Family~4 recipes in
$\mathcal{S}_{20}$.
Lines show mean best-so-far raw absolute error over
31 matched Type~1 realizations; shaded bands denote $\pm$ one standard error.
The FE axis is linear and the error axis is logarithmic.}
\label{a2:fig:p2:s20-convergence-f4}
\end{figure*}

Figures~\ref{a2:fig:p2:s20-convergence-f1}--\ref{a2:fig:p2:s20-convergence-f4}
report all five recipes from each family in $\mathcal{S}_{20}$.
Each panel shows the arithmetic mean best-so-far raw absolute error over 31
matched Type~1 realizations, with a shaded band of $\pm$ one standard error.
Function evaluations are shown on a linear horizontal axis, and the raw
absolute-error axis is logarithmic.

The complete convergence plots reveal substantial recipe-level variation
within the structural families.
Across Families~1--3, one or more algorithms reduce the error to approximately
zero on some recipes, whereas their progress stops at a nonzero error on others.
Family~4 presents a more consistently challenging pattern for this algorithm
portfolio: none of the three algorithms reaches the prescribed $10^{-8}$ target
on the five selected recipes, although their terminal errors and variation
among realizations differ across recipes.

\subsection{Controlled Conditioning Sensitivity Analysis}
\label{a2:ssec:p2:empirical-stress}

\subsubsection{Question and experimental design}
Controlled recipe-level sensitivity analysis addresses a different empirical
question from suite-level evaluation: how optimizer behavior
responds to controlled changes in selected landscape
characteristics. We demonstrate the protocol by sweeping
directional conditioning in two matched, 30-dimensional, single-component,
single-block Form~1 contexts. Both use exponent $\mathfrak{p}=0.2$, equal
positive and negative directional parameters, no directional asymmetry, and no
transformation, and both are evaluated using Type~1 realizations. The first
context is unrotated and axis-aligned; the second differs only through a fixed
full-plane rotation (Section~\ref*{ext-p1:sec:rotation} in Part~I).
This design compares optimizer responses to
conditioning with and without full rotation.
Within each context, the directional conditioning ratio is defined as
$\mathrm{CN}=\max_{i,\pm}\kappa_{i}^{\pm}/
\min_{i,\pm}\kappa_{i}^{\pm}$ and is swept over
$\mathrm{CN}\in\{1,10,10^2,10^3,10^4,10^5,10^6\}$. At each level, the 30
signed directional anisotropy factors follow the same geometric spectrum from
1 to $\mathrm{CN}$, making their maximum-to-minimum ratio equal to the declared
conditioning ratio. Every non-target setting is fixed within a context.

Each of the resulting 14 recipes is evaluated through 31 matched realizations,
with realization identifiers reused across conditioning levels and contexts to
support paired comparisons. To provide a common reference across the empirical
studies, we retain the one-million-FE budget and the same three algorithms used
in the $\mathcal{S}_{20}$ experiment: MA-ES, TAPSO, and L-SRTDE. We report convergence
trajectories and final raw absolute error, defining a run as successful when its
final error does not exceed $10^{-8}$.

Inferential analysis follows the matched nonparametric logic used in
Section~\ref{a2:sssec:p2:s20-inference}, except that the 31 realization identifiers,
rather than recipes, form the blocks. It is applied across conditioning levels
within each context--algorithm combination and across algorithms within each
context--level cell. As before, tests use raw absolute errors, with logarithmic
scaling reserved for visualization and multiplicative effect summaries.

\subsubsection{Final error and success}
Table~\ref{a2:tab:p2:stress-results} reports all 42
context--level--algorithm outcomes. For every context, conditioning level,
and algorithm, Error reports the mean final raw absolute error with the sample
SD in parentheses, while SR reports the percentage of the 31 runs satisfying
the $10^{-8}$ target.

\begin{table}[t]
\centering
\scriptsize
\setlength{\tabcolsep}{1.5pt}
\renewcommand{\arraystretch}{1.0}
\caption{Descriptive results for the two-context conditioning
sensitivity analysis. Each
algorithm's Error column gives the mean final raw absolute error with sample SD
in parentheses on the second line, and SR denotes
the percentage of 31 matched Type~1 realizations
with final error $\leq10^{-8}$ at each conditioning ratio $\mathrm{CN}$.
Compact \texttt{e} notation denotes powers of ten. A displayed
zero denotes an exactly zero mean and SD rather than a rounded value.}
\label{a2:tab:p2:stress-results}
\rowcolors{4}{gray!12}{white}
\begin{tabular}{@{}ccccccc@{}}
\toprule
\multirow{2}{*}{$\mathrm{CN}$}
& \multicolumn{2}{c}{MA-ES}
& \multicolumn{2}{c}{TAPSO}
& \multicolumn{2}{c}{L-SRTDE} \\
\cmidrule(lr){2-3}\cmidrule(lr){4-5}\cmidrule(l){6-7}
& Error & SR & Error & SR & Error & SR \\
\midrule
\rowcolor{gray!28}\multicolumn{7}{@{}l}{\textit{Unrotated}} \\
$1$ & \PtwoErrorCell{3.95e+0}{1.85e+0} & 0.0\% & \PtwoErrorCell{1.35e+0}{2.80e-1} & 0.0\% & \PtwoErrorCell{0}{0} & 100.0\% \\[2.0ex]
$10$ & \PtwoErrorCell{9.64e+0}{2.26e+0} & 0.0\% & \PtwoErrorCell{9.96e-1}{3.90e-1} & 0.0\% & \PtwoErrorCell{0}{0} & 100.0\% \\[2.0ex]
$10^{2}$ & \PtwoErrorCell{7.59e+0}{1.51e+0} & 0.0\% & \PtwoErrorCell{7.42e-1}{3.74e-1} & 0.0\% & \PtwoErrorCell{0}{0} & 100.0\% \\[2.0ex]
$10^{3}$ & \PtwoErrorCell{5.38e+0}{1.64e+0} & 0.0\% & \PtwoErrorCell{6.02e-1}{2.30e-1} & 0.0\% & \PtwoErrorCell{0}{0} & 100.0\% \\[2.0ex]
$10^{4}$ & \PtwoErrorCell{3.10e+0}{1.27e+0} & 0.0\% & \PtwoErrorCell{3.48e-1}{1.33e-1} & 0.0\% & \PtwoErrorCell{0}{0} & 100.0\% \\[2.0ex]
$10^{5}$ & \PtwoErrorCell{2.07e+0}{1.12e+0} & 0.0\% & \PtwoErrorCell{1.59e-1}{6.13e-2} & 0.0\% & \PtwoErrorCell{0}{0} & 100.0\% \\[2.0ex]
$10^{6}$ & \PtwoErrorCell{1.14e+0}{9.30e-1} & 0.0\% & \PtwoErrorCell{8.89e-2}{4.74e-2} & 0.0\% & \PtwoErrorCell{0}{0} & 100.0\% \\[2.0ex]
\midrule
\rowcolor{gray!28}\multicolumn{7}{@{}l}{\textit{Rotated}} \\
$1$ & \PtwoErrorCell{3.90e+0}{2.11e+0} & 0.0\% & \PtwoErrorCell{1.92e+1}{3.70e+0} & 0.0\% & \PtwoErrorCell{0}{0} & 100.0\% \\[2.0ex]
$10$ & \PtwoErrorCell{9.81e+0}{2.58e+0} & 0.0\% & \PtwoErrorCell{2.15e+1}{4.11e+0} & 0.0\% & \PtwoErrorCell{0}{0} & 100.0\% \\[2.0ex]
$10^{2}$ & \PtwoErrorCell{9.15e+0}{1.55e+0} & 0.0\% & \PtwoErrorCell{1.78e+1}{3.36e+0} & 0.0\% & \PtwoErrorCell{1.02e-5}{2.52e-5} & 71.0\% \\[2.0ex]
$10^{3}$ & \PtwoErrorCell{6.82e+0}{1.55e+0} & 0.0\% & \PtwoErrorCell{1.59e+1}{3.54e+0} & 0.0\% & \PtwoErrorCell{1.17e-5}{9.25e-6} & 0.0\% \\[2.0ex]
$10^{4}$ & \PtwoErrorCell{5.66e+0}{1.86e+0} & 0.0\% & \PtwoErrorCell{1.30e+1}{3.30e+0} & 0.0\% & \PtwoErrorCell{1.07e-4}{4.64e-4} & 0.0\% \\[2.0ex]
$10^{5}$ & \PtwoErrorCell{4.79e+0}{1.49e+0} & 0.0\% & \PtwoErrorCell{9.80e+0}{2.91e+0} & 0.0\% & \PtwoErrorCell{7.26e-5}{1.40e-4} & 0.0\% \\[2.0ex]
$10^{6}$ & \PtwoErrorCell{3.92e+0}{1.51e+0} & 0.0\% & \PtwoErrorCell{9.20e+0}{2.90e+0} & 0.0\% & \PtwoErrorCell{5.94e-5}{5.36e-5} & 0.0\% \\[2.0ex]
\bottomrule
\end{tabular}
\end{table}

\begin{table}[t]
\centering
\scriptsize
\setlength{\tabcolsep}{4.5pt}
\caption{Matched Friedman tests for the effect of conditioning. $W$ is
Kendall's concordance effect size, and ``Adj.'' is the number of the six
adjacent-level Wilcoxon comparisons that remain significant after Holm
correction at $\alpha=0.05$.
Dashes indicate the undefined Friedman statistic,
$p$-value, and $W$ for the all-tied unrotated L-SRTDE case.}
\label{a2:tab:p2:stress-conditioning-tests}
\begin{tabular}{@{}llrcrr@{}}
\toprule
Context & Algorithm & $\chi_F^2$ & $p$ & $W$ & Adj. \\
\midrule
\multirow{3}{*}{Unrot.} & MA-ES & 154.77 & $7.58\times10^{-31}$ & 0.832 & 6/6 \\
 & TAPSO & 161.67 & $2.62\times10^{-32}$ & 0.869 & 5/6 \\
 & L-SRTDE & -- & -- & -- & 0/6 \\
\midrule
\multirow{3}{*}{Rot.} & MA-ES & 119.89 & $1.72\times10^{-23}$ & 0.645 & 3/6 \\
 & TAPSO & 127.16 & $5.09\times10^{-25}$ & 0.684 & 4/6 \\
 & L-SRTDE & 141.21 & $5.56\times10^{-28}$ & 0.759 & 1/6 \\
\bottomrule
\end{tabular}
\end{table}

\begin{table}[t]
\centering
\scriptsize
\setlength{\tabcolsep}{4pt}
\caption{Algorithm comparisons across the 14
context--conditioning cells. Two-sided paired Wilcoxon tests use raw final
absolute errors from 31 matched Type~1 realizations, with Holm correction
over the three comparisons within each cell ($\alpha=0.05$).
The final column counts significant comparisons favoring each algorithm.}
\label{a2:tab:p2:stress-algorithm-tests}
\begin{tabular}{@{}lrrl@{}}
\toprule
Comparison & Significant & Total & Lower-error cells \\
\midrule
MA-ES vs. TAPSO & 14 & 14 & MA-ES: 7; TAPSO: 7 \\
MA-ES vs. L-SRTDE & 14 & 14 & L-SRTDE: 14 \\
TAPSO vs. L-SRTDE & 14 & 14 & L-SRTDE: 14 \\
\bottomrule
\end{tabular}
\end{table}

Higher conditioning does not consistently make these recipes harder. For
MA-ES and TAPSO, mean final error generally decreases after conditioning ratio 10 as the
directional spectrum widens, in both the unrotated and rotated contexts. In the
unrotated context, L-SRTDE reaches numerical zero in all 217 runs and therefore
shows no observable deterioration across the sweep. The only clear adverse
response to increasing conditioning occurs for rotated L-SRTDE: its SR
falls from 100\% at conditioning ratios 1 and 10 to 71.0\% at $10^2$ and zero at
$10^3$ and above.
Rotation also raises TAPSO's mean error at every level and increasingly
separates MA-ES from its unrotated response at higher conditioning ratios. The effect of
{
conditioning therefore depends on both the optimizer and the interaction
structure.
}

\begin{figure*}[p]
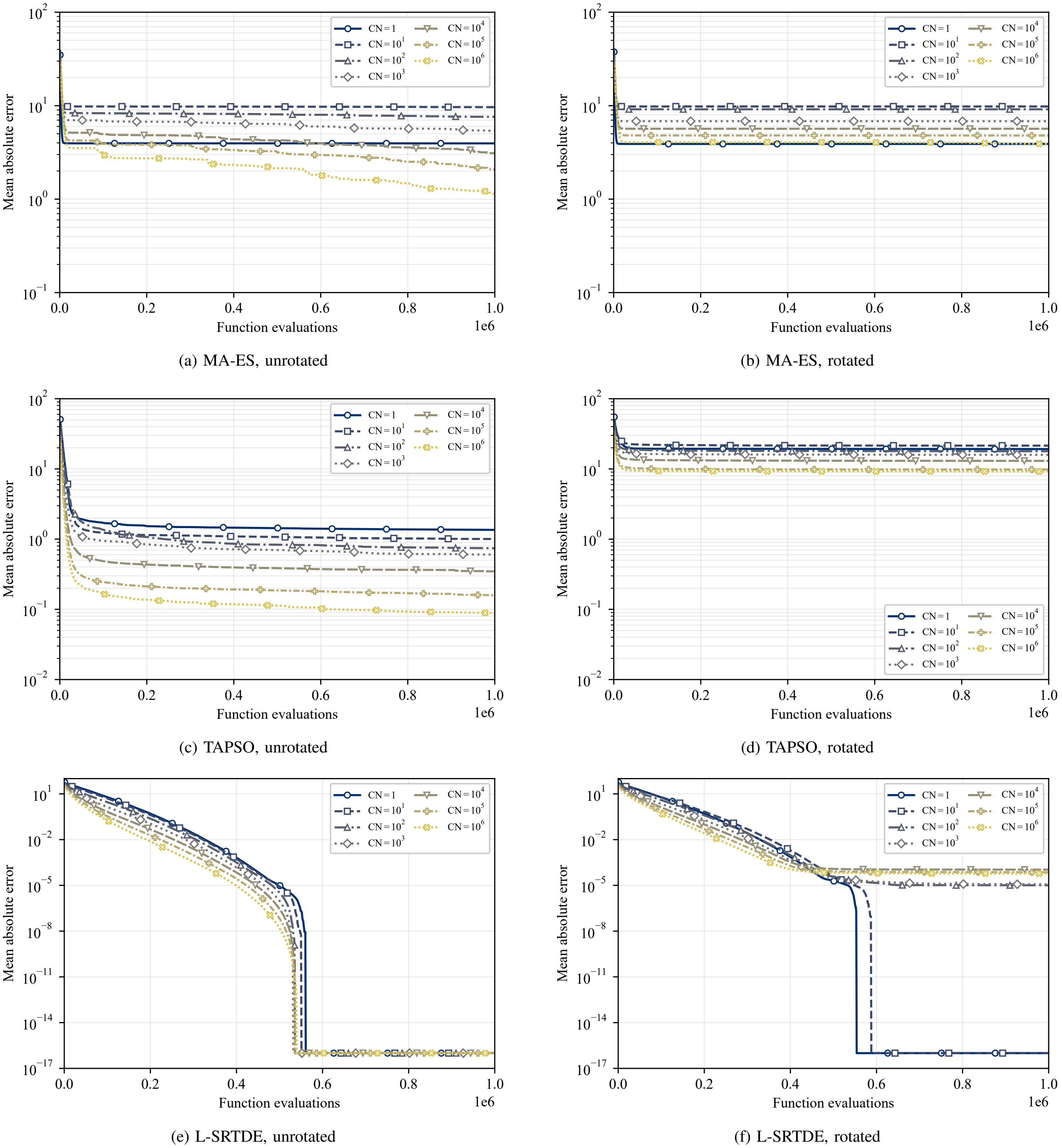

\centering
\PtwoStressAlgorithmSubfigure{a}{maes}{c2_p020_plain}{%
MA-ES, unrotated}\hfill
\PtwoStressAlgorithmSubfigure{b}{maes}{c3_p020_rotated}{%
MA-ES, rotated}
\par\medskip
\PtwoStressAlgorithmSubfigure{c}{tapso}{c2_p020_plain}{%
TAPSO, unrotated}\hfill
\PtwoStressAlgorithmSubfigure{d}{tapso}{c3_p020_rotated}{%
TAPSO, rotated}
\par\medskip
\PtwoStressAlgorithmSubfigure{e}{lsrtde}{c2_p020_plain}{%
L-SRTDE, unrotated}\hfill
\PtwoStressAlgorithmSubfigure{f}{lsrtde}{c3_p020_rotated}{%
L-SRTDE, rotated}
\caption{Convergence under seven directional
conditioning ratios: (a)--(b) MA-ES, (c)--(d) TAPSO, and (e)--(f) L-SRTDE.
The left and right columns show the unrotated and rotated contexts,
respectively. Curves are arithmetic means of best-so-far raw absolute error
over 31 matched Type~1 realizations; colors and markers identify conditioning
ratios. The FE axis is linear and the error axis is logarithmic, with common
vertical limits within each row. Zero errors are displayed at $10^{-16}$.}
\label{a2:fig:p2:stress-convergence}
\end{figure*}

\subsubsection{Convergence behavior}
Figure~\ref{a2:fig:p2:stress-convergence} shows how
each optimizer's convergence responds to changes in conditioning, with and
without full rotation.
Each context-specific subfigure overlays all seven conditioning
levels, so every comparison follows one algorithm as only the conditioning
spectrum changes. Curves are arithmetic means over the 31 matched realizations.

\subsubsection{Matched inferential analysis}
Table~\ref{a2:tab:p2:stress-conditioning-tests} summarizes the conditioning tests.
Five of the six context--algorithm combinations show a significant global
effect. The exception is L-SRTDE in the unrotated context, for which every final
error is exactly zero and the rank-based statistic is therefore undefined. For
the five significant cases, Kendall's $W$ ranges from 0.645 to 0.869.

Algorithm differences are significant in all 14 context--level cells
($p\leq9.06\times10^{-14}$; $W\in[0.969,1]$). The Holm-corrected pairwise
results in Table~\ref{a2:tab:p2:stress-algorithm-tests} reveal an interaction that
would be obscured by a single aggregate ranking. L-SRTDE has lower error than
both alternatives in every cell. TAPSO has lower error than MA-ES at all seven
unrotated levels, whereas MA-ES has lower error at all seven rotated levels.

The convergence curves support the final-error analysis. MA-ES and TAPSO often
make most of their progress early, with limited
further error reduction, whereas L-SRTDE continues to improve over a
larger fraction of the evaluation budget. For MA-ES and TAPSO,
higher conditioning generally lowers the final error; for L-SRTDE,
rotation changes an invariantly successful response into a clear
conditioning-dependent transition.

\section{Complete Candidate-Recipe Catalog}
\label{a2:sec:p2s:recipe-catalog}

Table~\ref{a2:tab:p2s:recipe-catalog} documents the high-level structural
characteristics of every recipe supplied to the curation workflow.
It also identifies membership in the retained pool
$\mathcal{R}$, the selected suites $\mathcal{S}_{50}$ and
$\mathcal{S}_{20}$, and the 30-recipe training and test suites, using the
markings defined in the caption.
The unified recipe JSON files, suite-membership manifests, and reusable
suite-construction code are available in the accompanying PORTAL
repository~\cite{PORTALRepository}.

\onecolumn
\begin{landscape}
\begingroup
\scriptsize
\setlength{\tabcolsep}{3pt}
\renewcommand{\arraystretch}{1.06}
\setlength{\LTleft}{0pt}
\setlength{\LTright}{0pt}
\setlength{\LTcapwidth}{\linewidth}
\begin{longtable}{@{}>{\raggedright\arraybackslash}p{1.55cm}cccc>{\centering\arraybackslash}p{1.80cm}c>{\centering\arraybackslash}p{1.80cm}cc>{\raggedright\arraybackslash}p{2.25cm}ccc>{\centering\arraybackslash}p{1.45cm}>{\centering\arraybackslash}p{1.75cm}>{\centering\arraybackslash}p{1.20cm}@{}}
\caption{High-level structural characteristics of the 348 PORTAL
recipes used as the candidate catalog. All recipes have dimension $d=30$.
$F$ is the taxonomy family; $M$ is the designed modality (U: unimodal;
M: multimodal); $B$ and $\mathbf d_B$ are the number and dimensions of blocks;
$K$ and $\mathbf K_B$ are the total and per-block component counts;
$\Phi$ is the component formulation
(1 for Form~1,
2 for Form~2, or X for mixed forms); $T_d$ is
maximum component transformation depth
(0: none; 1: single transformation;
S: multiple transformations applied in sequence);
and $T_s$ lists the
transformation mechanisms (AP: additive periodic; LS: log sinusoidal;
WM: wavelet modulation; TI: tensor interference; RP: radial polytrigonometric).
Both are derived exclusively from each component's ordered transformation
sequence. $R$, $A_{\pm}$, and $H_d$
report rotation, directional asymmetry, and dimension-wise parameter
heterogeneity, respectively, using N (none), Y (all components), or
X (mixed across components). $\chi_{\max}$ is the largest
prescribed directional conditioning ratio among
the recipe's components, $\mathfrak p$ is the range of
configured curvature exponents, and $W$ is the
maximum-to-minimum block-weight
ratio (N/A for one block). Light-gray rows belong to the
de-duplicated pool $\mathcal{R}$ produced by the
near-duplicate-removal procedure in Section~\ref{p2:ssec:p2:wf-dedup} and
Algorithm~\ref{p2:alg:p2:dedup}. Bold rows form the demonstrative suite
$\mathcal{S}_{50}$, and italic rows form the balanced empirical-study suite
$\mathcal{S}_{20}$, both produced by the coverage-aware selection procedure
in Section~\ref{p2:ssec:p2:wf-select} and Algorithm~\ref{p2:alg:p2:select};
recipes shared by the two suites are therefore bold italic. Superscripts
$\dagger$ and $\ddagger$ appended to an identifier mark membership in the
demonstrative 30-recipe training and test suites, respectively, described in
Section~\ref{p2:ssec:p2:wf-traintest}.
}
\label{a2:tab:p2s:recipe-catalog}\\
\toprule
ID & $F$ & $M$ & $B$ & $\mathbf d_B$ & $K$ & $\mathbf K_B$ & $\Phi$ & $T_d$ & $T_s$ & $R$ & $A_{\pm}$ & $H_d$ & $\chi_{\max}$ & $\mathfrak p$ & $W$ \\
\midrule
\endfirsthead
\multicolumn{16}{c}{\tablename~\thetable\ (continued)}\\
\toprule
ID & $F$ & $M$ & $B$ & $\mathbf d_B$ & $K$ & $\mathbf K_B$ & $\Phi$ & $T_d$ & $T_s$ & $R$ & $A_{\pm}$ & $H_d$ & $\chi_{\max}$ & $\mathfrak p$ & $W$ \\
\midrule
\endhead
\midrule
\multicolumn{16}{r}{Continued on the next page}\\
\endfoot
\bottomrule
\endlastfoot
\rowcolor{gray!10} \texttt{f01\_r001} & 1 & U & 1 & 30 & 1 & 1 & 1 & 0 & N/A & N & N & N & $1$ & $0.6$ & N/A \\
\rowcolor{gray!10} \texttt{f01\_r002} & 1 & U & 1 & 30 & 1 & 1 & 1 & 0 & N/A & N & N & N & $1$ & $0.2$ & N/A \\
\rowcolor{gray!10} \texttt{f01\_r003} & 1 & U & 1 & 30 & 1 & 1 & 1 & 0 & N/A & N & N & Y & $1$ & $0.21{-}0.96$ & N/A \\
\rowcolor{gray!10} \texttt{f01\_r004}\ensuremath{^{\ddagger}} & 1 & U & 1 & 30 & 1 & 1 & 1 & 0 & N/A & N & Y & Y & $1$ & $0.21{-}0.98$ & N/A \\
\rowcolor{gray!10} \texttt{f01\_r005}\ensuremath{^{\ddagger}} & 1 & U & 1 & 30 & 1 & 1 & 1 & 0 & N/A & N & Y & Y & $1.0\!\times\!10^{3}$ & $0.6$ & N/A \\
\rowcolor{gray!10} \texttt{f01\_r006} & 1 & U & 1 & 30 & 1 & 1 & 1 & 0 & N/A & N & Y & Y & $1.0\!\times\!10^{6}$ & $0.6$ & N/A \\
\rowcolor{gray!10} {\bfseries\boldmath\itshape \texttt{f01\_r007}\ensuremath{^{\dagger}}} & {\bfseries\boldmath\itshape 1} & {\bfseries\boldmath\itshape U} & {\bfseries\boldmath\itshape 1} & {\bfseries\boldmath\itshape 30} & {\bfseries\boldmath\itshape 1} & {\bfseries\boldmath\itshape 1} & {\bfseries\boldmath\itshape 1} & {\bfseries\boldmath\itshape 0} & {\bfseries\boldmath\itshape N/A} & {\bfseries\boldmath\itshape N} & {\bfseries\boldmath\itshape N} & {\bfseries\boldmath\itshape Y} & {\bfseries\boldmath\itshape $1.0\!\times\!10^{6}$} & {\bfseries\boldmath\itshape $0.6$} & {\bfseries\boldmath\itshape N/A} \\
\rowcolor{gray!10} {\bfseries\boldmath\itshape \texttt{f01\_r008}} & {\bfseries\boldmath\itshape 1} & {\bfseries\boldmath\itshape U} & {\bfseries\boldmath\itshape 1} & {\bfseries\boldmath\itshape 30} & {\bfseries\boldmath\itshape 1} & {\bfseries\boldmath\itshape 1} & {\bfseries\boldmath\itshape 1} & {\bfseries\boldmath\itshape 0} & {\bfseries\boldmath\itshape N/A} & {\bfseries\boldmath\itshape N} & {\bfseries\boldmath\itshape Y} & {\bfseries\boldmath\itshape Y} & {\bfseries\boldmath\itshape $1.0\!\times\!10^{6}$} & {\bfseries\boldmath\itshape $0.2$} & {\bfseries\boldmath\itshape N/A} \\
\end{longtable}
\endgroup
\end{landscape}

%% file: bib.bib
@article{vermetten2025mabbob,
  title={MA-BBOB: A problem generator for black-box optimization using affine combinations and shifts},
  author={Vermetten, Diederick and Ye, Furong and B{\"a}ck, Thomas and Doerr, Carola},
  journal={ACM Transactions on Evolutionary Learning},
  volume={5},
  number={1},
  pages={1--19},
  year={2025},
  publisher={ACM New York, NY}
}

@inproceedings{dietrich2024impact,
  title={Impact of Training Instance Selection on Automated Algorithm Selection Models for Numerical Black-Box Optimization},
  author={Dietrich, Konstantin and Vermetten, Diederick and Doerr, Carola and Kerschke, Pascal},
  booktitle={Proceedings of the Genetic and Evolutionary Computation Conference},
  pages={1007--1016},
  year={2024},
  publisher={ACM}
}

@inproceedings{ma2025metaboxv2,
  title={{MetaBox-v2}: A Unified Benchmark Platform for Meta-Black-Box Optimization},
  author={Ma, Zeyuan and Gong, Yue-Jiao and Guo, Hongshu and Qiu, Wenjie and Ma, Sijie and Lian, Hongqiao and Zhan, Jiajun and Chen, Kaixu and Wang, Chen and Huang, Zhiyang and Huang, Zechuan and Peng, Guojun and Cheng, Ran and Ma, Yining},
  booktitle={Advances in Neural Information Processing Systems},
  volume={38},
  year={2025}
}

@article{klein2026bbopile,
  title={An Open-Source Training Dataset for Foundation Models for Black-Box Optimization},
  author={Klein, Aaron and Rakotoarison, Herilalaina and Thale-Bombien, Luca and Salinas, David},
  journal={arXiv preprint arXiv:2605.23417},
  year={2026}
}

@article{munoz2014exploratory,
  author    = {Mario Andr{\'e}s Mu{\~n}oz and Michael Kirley and Saman K. Halgamuge},
  title     = {Exploratory Landscape Analysis of Continuous Space Optimization Problems Using Information Content},
  journal   = {IEEE Transactions on Evolutionary Computation},
  volume    = {19},
  number    = {1},
  pages     = {74--87},
  year      = {2015},
  publisher = {IEEE}
}

@article{michalewicz2000test,
  title={Test-case generator for nonlinear continuous parameter optimization techniques},
  author={Michalewicz, Zbigniew and Deb, Kalyanmoy and Schmidt, Martin and Stidsen, Thomas},
  journal={IEEE Transactions on Evolutionary Computation},
  volume={4},
  number={3},
  pages={197--215},
  year={2000},
  publisher={IEEE}
}

@article{smith2023instance,
  author    = {Kate Smith-Miles and Mario Andr{\'e}s Mu{\~n}oz},
  title     = {Instance Space Analysis for Algorithm Testing: Methodology and Software Tools},
  journal   = {ACM Computing Surveys},
  volume    = {55},
  number    = {12},
  articleno = {255},
  pages     = {1--31},
  numpages  = {31},
  year      = {2023},
  publisher = {ACM}
}

@article{munoz2020generating,
  title={Generating new space-filling test instances for continuous black-box optimization},
  author={Mu{\~n}oz, Mario A and Smith-Miles, Kate},
  journal={Evolutionary computation},
  volume={28},
  number={3},
  pages={379--404},
  year={2020},
  publisher={MIT Press One Rogers Street, Cambridge, MA 02142-1209, USA journals-info~…}
}

@inproceedings{skvorc2026llm,
  author={{\v{S}}kvorc, Urban and van Stein, Niki and Seiler, Moritz and Grimme, Britta and B{\"a}ck, Thomas and Trautmann, Heike},
  title={{LLM} Driven Design of Continuous Optimization Problems with Controllable High-Level Properties},
  booktitle={Applications of Evolutionary Computation -- 29th European Conference, EvoApplications 2026, Proceedings, Part II},
  series={Lecture Notes in Computer Science},
  volume={16525},
  pages={183--199},
  year={2026},
  publisher={Springer}
}

@article{sroka2026sensitivity,
  author={Sroka, Grzegorz and Wierzcho{\'n}, S{\l}awomir T.},
  title={Sensitivity of {hMPA} to Controlled {CEC} 2017 Transformations},
  journal={arXiv preprint arXiv:2607.22862},
  year={2026}
}

@article{abramson2009orthomads,
  title={OrthoMADS: A deterministic MADS instance with orthogonal directions},
  author={Abramson, Mark A and Audet, Charles and Dennis Jr, John E and Digabel, S{\'e}bastien Le},
  journal={SIAM Journal on Optimization},
  volume={20},
  number={2},
  pages={948--966},
  year={2009},
  publisher={SIAM}
}

@incollection{kerschke2019comprehensive,
  author    = {Pascal Kerschke and Heike Trautmann},
  title     = {Comprehensive Feature-Based Landscape Analysis of Continuous and Constrained Optimization Problems Using the R-Package flacco},
  booktitle = {Applications in Statistical Computing: From Music Data Analysis to Industrial Quality Improvement},
  editor    = {Nadja Bauer and Katja Ickstadt and Karsten L{\"u}bke and Gero Szepannek and Heike Trautmann and Maurizio Vichi},
  series    = {Studies in Classification, Data Analysis, and Knowledge Organization},
  pages     = {93--123},
  year      = {2019},
  publisher = {Springer},
  address   = {Cham}
}

@inproceedings{prager2022automated,
  title={Automated algorithm selection in single-objective continuous optimization: a comparative study of deep learning and landscape analysis methods},
  author={Prager, Raphael Patrick and Seiler, Moritz Vinzent and Trautmann, Heike and Kerschke, Pascal},
  booktitle={International Conference on Parallel Problem Solving from Nature},
  pages={3--17},
  year={2022},
  organization={Springer}
}

@Techreport{hansen2009real,
  title={Real-parameter black-box optimization benchmarking 2009: Noiseless functions definitions},
  author={Hansen, Nikolaus and Finck, Steffen and Ros, Raymond and Auger, Anne},
  year={2009},
  institution  ={INRIA}
}

@article{liu2026systematic,
  title={A systematic survey on large language models for algorithm design},
  author={Liu, Fei and Yao, Yiming and Guo, Ping and Yang, Zhiyuan and Lin, Xi and Zhao, Zhe and Tong, Xialiang and Mao, Kun and Lu, Zhichao and Wang, Zhenkun and others},
  journal={ACM Computing Surveys},
  volume={58},
  number={8},
  pages={1--32},
  year={2026},
  publisher={ACM New York, NY}
}

@article{van2024llamea,
  title={Llamea: A large language model evolutionary algorithm for automatically generating metaheuristics},
  author={Van Stein, Niki and B{\"a}ck, Thomas},
  journal={IEEE Transactions on Evolutionary Computation},
  volume={29},
  number={2},
  pages={331--345},
  year={2024},
  publisher={IEEE}
}

@article{yazdani2026atlas,
  title={{ATLAS}: Scaffold-Free Algorithm Synthesis by {LLMs} via Embedding-Guided Quality-Diversity Search},
  author={Yazdani, Danial and Omidvar, Mohammad Nabi and Sun, Yuan and Ibrahimov, Maksud and Li, Xiaodong},
  journal={arXiv preprint arXiv:2608.15546},
  year={2026}
}

@inproceedings{liu2026hierarchical,
  title={Hierarchical Representations for Cross-Task Automated Heuristic Design Using LLMs},
  author={Liu, Fei and Zhang, Rui and Yao, Shunyu and Hu, Qinglong and Lu, Zhichao and Zhang, Qingfu and others},
  booktitle={Forty-Third International Conference on Machine Learning},
  year={2026}
}

@incollection{stutzle2018automated,
  title={Automated design of metaheuristic algorithms},
  author={St{\"u}tzle, Thomas and L{\'o}pez-Ib{\'a}{\~n}ez, Manuel},
  booktitle={Handbook of Metaheuristics},
  pages={541--579},
  year={2018},
  publisher={Springer International Publishing},
  address={Cham}
}

@Techreport{yue2019problem,
  title={Problem definitions and evaluation criteria for the {CEC} 2020 special session and competition on single objective bound constrained numerical optimization},
  author={Yue, CT and Price, Kenneth V and Suganthan, Ponnuthurai N and Liang, JJ and Ali, Mostafa Z and Qu, BY and Awad, Noor H and Biswas, Partha P},
  institution  ={Comput. Intell. Lab., Zhengzhou Univ., Zhengzhou, China, Tech. Rep},
  year={2019}
}

@article{hansen2001completely,
 author = {Hansen, Nikolaus and Ostermeier, Andreas},
 title = {Completely Derandomized Self-Adaptation in Evolution Strategies},
 journal = {Evolutionary Computation},
 volume = {9},
 number = {2},
 year = {2001},
 pages = {159--195},
 publisher = {MIT Press},
}

@Techreport{suganthan2005problem,
    author =       "P. N. Suganthan and N. Hansen and J. J. Liang and K. Deb and Y.-P. Chen and A. Auger and S. Tiwari",
    year =         "2005",
    title =        "Problem definitions and evaluation criteria for the CEC 2005 special session on real-parameter
optimization",
    institution   =  "Nanyang Technological University",
    type =         "",
    number =       "",
    address =      "",
    month =        "",
    note =         "",
}

@article{storn1997differential,
  title={Differential Evolution---A Simple and Efficient Heuristic for Global Optimization over Continuous Spaces},
  author={Storn, Rainer and Price, Kenneth},
  journal={Journal of Global Optimization},
  volume={11},
  number={4},
  pages={341--359},
  year={1997},
  publisher={Springer}
}

@article{das2010differential,
  title={Differential evolution: A survey of the state-of-the-art},
  author={Das, Swagatam and Suganthan, Ponnuthurai Nagaratnam},
  journal={IEEE Transactions on Evolutionary Computation},
  volume={15},
  number={1},
  pages={4--31},
  year={2011},
  publisher={IEEE}
}

@article{delvalle2008particle,
  title={Particle Swarm Optimization: Basic Concepts, Variants and Applications in Power Systems},
  author={del Valle, Yamille and Venayagamoorthy, Ganesh K. and Mohagheghi, Salman and Hernandez, J.-C. and Harley, Ronald G.},
  journal={IEEE Transactions on Evolutionary Computation},
  volume={12},
  number={2},
  pages={171--195},
  year={2008},
  publisher={IEEE}
}

@inproceedings{kennedy1995particle,
  title={Particle swarm optimization},
  author={Kennedy, James and Eberhart, Russell},
  booktitle={Proceedings of ICNN'95-International Conference on Neural Networks},
  volume={4},
  pages={1942--1948},
  year={1995},
  organization={IEEE}
}

@article{yazdani2020benchmarking,
  author={Yazdani, Danial and Omidvar, Mohammad Nabi and Cheng, Ran and Branke, Jürgen and Nguyen, Trung Thanh and Yao, Xin},
  journal={IEEE Transactions on Cybernetics}, 
  title={Benchmarking Continuous Dynamic Optimization: Survey and Generalized Test Suite}, 
  year={2022},
  volume={52},
  number={5},
  pages={3380--3393},
  publisher={IEEE},
}

@article{li2016seeking,
  title={Seeking multiple solutions: An updated survey on niching methods and their applications},
  author={Li, Xiaodong and Epitropakis, Michael G and Deb, Kalyanmoy and Engelbrecht, Andries},
  journal={IEEE Transactions on Evolutionary Computation},
  volume={21},
  number={4},
  pages={518--538},
  year={2016},
  publisher={IEEE}
}

@article{omidvar2021reviewA,
  title={A review of population-based metaheuristics for large-scale black-box global optimization—{Part I}},
  author={Omidvar, Mohammad Nabi and Li, Xiaodong and Yao, Xin},
  journal={IEEE Transactions on Evolutionary Computation},
  volume={26},
  number={5},
  pages={802--822},
  year={2021},
  publisher={IEEE}
}

@article{omidvar2021reviewB,
  title={A review of population-based metaheuristics for large-scale black-box global optimization—{Part II}},
  author={Omidvar, Mohammad Nabi and Li, Xiaodong and Yao, Xin},
  journal={IEEE Transactions on Evolutionary Computation},
  volume={26},
  number={5},
  pages={823--843},
  year={2021},
  publisher={IEEE}
}

@article{Rice1976,
  author    = {John R. Rice},
  title     = {The Algorithm Selection Problem},
  journal   = {Advances in Computers},
  volume    = {15},
  pages     = {65--118},
  year      = {1976},
  publisher = {Academic Press}
}

@inproceedings{mersmann2011exploratory,
  author    = {Olaf Mersmann and Bernd Bischl and Heike Trautmann and Mike Preuss and Claus Weihs and G{\"u}nter Rudolph},
  title     = {Exploratory Landscape Analysis},
  booktitle = {Proceedings of the 13th Annual Conference on Genetic and Evolutionary Computation},
  pages     = {829--836},
  year      = {2011},
  publisher = {ACM}
}

@inproceedings{renau2020exploratory,
  author    = {Quentin Renau and Carola Doerr and Johann Dr{\'e}o and Benjamin Doerr},
  title     = {Exploratory Landscape Analysis is Strongly Sensitive to the Sampling Strategy},
  booktitle = {Parallel Problem Solving from Nature -- PPSN XVI},
  editor    = {Thomas B{\"a}ck and Mike Preuss and Andr{\'e} Deutz and Hao Wang and Carola Doerr and Michael Emmerich and Heike Trautmann},
  series    = {Lecture Notes in Computer Science},
  volume    = {12270},
  pages     = {139--153},
  year      = {2020},
  publisher = {Springer},
  address   = {Cham}
}

@article{munoz2017performance,
  author    = {Mario A. Mu{\~n}oz and Kate Smith-Miles},
  title     = {Performance Analysis of Continuous Black-Box Optimization Algorithms via Footprints in Instance Space},
  journal   = {Evolutionary Computation},
  volume    = {25},
  number    = {4},
  pages     = {529--554},
  year      = {2017},
  publisher = {MIT Press}
}

@article{lang2021exploratory,
  author    = {Ryan Dieter Lang and Andries Petrus Engelbrecht},
  title     = {An Exploratory Landscape Analysis-Based Benchmark Suite},
  journal   = {Algorithms},
  volume    = {14},
  number    = {3},
  pages     = {78},
  year      = {2021},
  publisher = {MDPI}
}

@inproceedings{kononova2026benchmarking,
  title={Benchmarking that Matters: Rethinking Benchmarking in Continuous Optimisation for Practical Impact},
  author={Kononova, Anna V. and van Stein, Niki and Mersmann, Olaf and B{\"a}ck, Thomas and Bartz-Beielstein, Thomas and Glasmachers, Tobias and Hellwig, Michael and Krey, Sebastian and K{\r{u}}dela, Jakub and Naujoks, Boris and others},
  booktitle={International Conference on the Applications of Evolutionary Computation (Part of EvoStar)},
  pages={327--344},
  year={2026},
  organization={Springer}
}

@article{kudela2022critical,
  author={K{\r{u}}dela, Jakub},
  title={A Critical Problem in Benchmarking and Analysis of Evolutionary Computation Methods},
  journal={Nature Machine Intelligence},
  volume={4},
  number={12},
  pages={1238--1245},
  year={2022},
  publisher={Springer Nature}
}

@misc{PORTALPartI,
  author = {Yazdani, Danial and Peng, Mai and Yazdani, Delaram and Omidvar, Mohammad Nabi and Yazdi, Shima F. and Sun, Yuan and Nguyen, Trung Thanh and Li, Changhe and Coello Coello, Carlos A. and Li, Xiaodong},
  title = {{PORTAL---Part I: A Controllable Landscape Generation Framework for Continuous Optimization}},
  year = {2026},
  eprint = {2512.00288},
  archivePrefix = {arXiv},
  url = {https://arxiv.org/abs/2512.00288}
}

@misc{PORTALRepository,
  author = {{EvoMindLab}},
  title  = {{PORTAL}: Software and Reproducibility Repository},
  year   = {2026},
  note   = {Available: \url{https://github.com/EvoMindLab/PORTAL}}
}

@article{munoz2022analyzing,
  author    = {Mario Andr{\'e}s Mu{\~n}oz and Michael Kirley and Kate Smith-Miles},
  title     = {Analyzing Randomness Effects on the Reliability of Exploratory Landscape Analysis},
  journal   = {Natural Computing},
  volume    = {21},
  number    = {2},
  pages     = {131--154},
  year      = {2022},
  publisher = {Springer}
}

@inproceedings{mersmann2010benchmarking,
  author    = {Mersmann, Olaf and Preuss, Mike and Trautmann, Heike},
  title     = {Benchmarking Evolutionary Algorithms: Towards Exploratory Landscape Analysis},
  booktitle = {Parallel Problem Solving from Nature, PPSN XI},
  pages     = {73--82},
  year      = {2010},
  publisher = {Springer}
}

@incollection{kerschke2014cell,
  author    = {Kerschke, Pascal and Preuss, Mike and Hern{\'a}ndez, Carlos and Sch{\"u}tze, Oliver and Sun, Jing Q. and Grimme, Christian and Rudolph, G{\"u}nter and Bischl, Bernd and Trautmann, Heike},
  title     = {Cell Mapping Techniques for Exploratory Landscape Analysis},
  booktitle = {EVOLVE -- A Bridge between Probability, Set Oriented Numerics, and Evolutionary Computation V},
  pages     = {115--131},
  year      = {2014},
  publisher = {Springer}
}

@inproceedings{kerschke2016low,
  author    = {Kerschke, Pascal and Preuss, Mike and Wessing, Simon and Trautmann, Heike},
  title     = {Low-Budget Exploratory Landscape Analysis on Multiple Peaks Models},
  booktitle = {Proceedings of the Genetic and Evolutionary Computation Conference},
  pages     = {229--236},
  year      = {2016},
  publisher = {ACM}
}

@inproceedings{derbel2019new,
  author    = {Derbel, Bilel and Liefooghe, Arnaud and V{\'e}rel, S{\'e}bastien and Aguirre, Hern{\'a}n and Tanaka, Kiyoshi},
  title     = {New Features for Continuous Exploratory Landscape Analysis Based on the SOO Tree},
  booktitle = {Proceedings of the 15th ACM/SIGEVO Conference on Foundations of Genetic Algorithms},
  pages     = {72--86},
  year      = {2019},
  publisher = {ACM}
}

@article{kerschke2019automated,
  author    = {Kerschke, Pascal and Trautmann, Heike},
  title     = {Automated Algorithm Selection on Continuous Black-Box Problems by Combining Exploratory Landscape Analysis and Machine Learning},
  journal   = {Evolutionary Computation},
  volume    = {27},
  number    = {1},
  pages     = {99--127},
  year      = {2019},
  publisher = {MIT Press}
}

@inproceedings{renau2021explainable,
  author    = {Renau, Quentin and Dr{\'e}o, Johann and Doerr, Carola and Doerr, Benjamin},
  title     = {Towards Explainable Exploratory Landscape Analysis: Extreme Feature Selection for Classifying BBOB Functions},
  booktitle = {Applications of Evolutionary Computation},
  pages     = {17--33},
  year      = {2021},
  publisher = {Springer}
}

@article{yap2022informing,
  author    = {Estefania Yap and Mario Andr{\'e}s Mu{\~n}oz and Kate Smith-Miles},
  title     = {Informing Multiobjective Optimization Benchmark Construction Through Instance Space Analysis},
  journal   = {IEEE Transactions on Evolutionary Computation},
  volume    = {26},
  number    = {6},
  pages     = {1246--1260},
  year      = {2022},
  publisher = {IEEE}
}

@inproceedings{cenikj2022selector,
  author    = {Gjorgjina Cenikj and Ryan Dieter Lang and Andries Petrus Engelbrecht and Carola Doerr and Peter Koro{\v{s}}ec and Tome Eftimov},
  title     = {Selector: Selecting a Representative Benchmark Suite for Reproducible Statistical Comparison},
  booktitle = {Proceedings of the Genetic and Evolutionary Computation Conference},
  pages     = {620--629},
  year      = {2022},
  publisher = {ACM}
}

@article{weise2020selecting,
  author    = {Thomas Weise and Yan Chen and Xinlu Li and Zhize Wu},
  title     = {Selecting a Diverse Set of Benchmark Instances from a Tunable Model Problem for Black-Box Discrete Optimization Algorithms},
  journal   = {Applied Soft Computing},
  volume    = {92},
  pages     = {106269},
  year      = {2020},
  publisher = {Elsevier}
}

@misc{mitchell2011pulp,
  author       = {Stuart Mitchell and Michael O'Sullivan and Iain Dunning},
  title        = {PuLP: A Linear Programming Toolkit for Python},
  year         = {2011},
  howpublished = {Software documentation},
  note         = {Available: \url{https://coin-or.github.io/pulp/}}
}

@incollection{linderoth2005noncommercial,
  author    = {Jeff Linderoth and Ted Ralphs},
  title     = {Noncommercial Software for Mixed-Integer Linear Programming},
  booktitle = {Integer Programming: Theory and Practice},
  editor    = {John Karlof},
  pages     = {253--303},
  year      = {2005},
  publisher = {CRC Press}
}

@book{kaufman1990finding,
  author    = {Leonard Kaufman and Peter J. Rousseeuw},
  title     = {Finding Groups in Data: An Introduction to Cluster Analysis},
  publisher = {John Wiley \& Sons},
  year      = {1990}
}

@article{prager2024pflacco,
  author    = {Raphael Patrick Prager and Heike Trautmann},
  title     = {Pflacco: Feature-Based Landscape Analysis of Continuous and Constrained Optimization Problems in Python},
  journal   = {Evolutionary Computation},
  volume    = {32},
  number    = {3},
  pages     = {211--216},
  year      = {2024},
  publisher = {MIT Press}
}

@inproceedings{tanabe2014improving,
  author    = {Ryoji Tanabe and Alex S. Fukunaga},
  title     = {Improving the Search Performance of {SHADE} Using Linear Population Size Reduction},
  booktitle = {2014 IEEE Congress on Evolutionary Computation},
  pages     = {1658--1665},
  year      = {2014},
  publisher = {IEEE}
}

@inproceedings{shi1998modified,
  author    = {Yuhui Shi and Russell C. Eberhart},
  title     = {A Modified Particle Swarm Optimizer},
  booktitle = {Proceedings of the 1998 IEEE International Conference on Evolutionary Computation},
  pages     = {69--73},
  year      = {1998},
  publisher = {IEEE}
}

@article{liang2006comprehensive,
  author    = {Jing J. Liang and A. K. Qin and Ponnuthurai N. Suganthan and S. Baskar},
  title     = {Comprehensive Learning Particle Swarm Optimizer for Global Optimization of Multimodal Functions},
  journal   = {IEEE Transactions on Evolutionary Computation},
  volume    = {10},
  number    = {3},
  pages     = {281--295},
  year      = {2006},
  publisher = {IEEE}
}

@article{audet2006mesh,
  author    = {Charles Audet and John E. Dennis, Jr.},
  title     = {Mesh Adaptive Direct Search Algorithms for Constrained Optimization},
  journal   = {SIAM Journal on Optimization},
  volume    = {17},
  number    = {1},
  pages     = {188--217},
  year      = {2006},
  publisher = {SIAM}
}

@article{powell1964efficient,
  author    = {Michael J. D. Powell},
  title     = {An Efficient Method for Finding the Minimum of a Function of Several Variables without Calculating Derivatives},
  journal   = {The Computer Journal},
  volume    = {7},
  number    = {2},
  pages     = {155--162},
  year      = {1964},
  publisher = {Oxford University Press}
}

@article{beyer2017simplify,
  author    = {Hans-Georg Beyer and Bernhard Sendhoff},
  title     = {Simplify Your Covariance Matrix Adaptation Evolution Strategy},
  journal   = {IEEE Transactions on Evolutionary Computation},
  volume    = {21},
  number    = {5},
  pages     = {746--759},
  year      = {2017},
  publisher = {IEEE}
}

@article{xia2020triple,
  author    = {Xiaofeng Xia and Lihong Gui and Fei Yu and Han Wu and Bin Wei and Ying-Lin Zhang and Zhi-Hui Zhan},
  title     = {Triple Archives Particle Swarm Optimization},
  journal   = {IEEE Transactions on Cybernetics},
  volume    = {50},
  number    = {12},
  pages     = {4862--4875},
  year      = {2020},
  publisher = {IEEE}
}

@inproceedings{stanovov2024success,
  author    = {Vladimir Stanovov and Eugene Semenkin},
  title     = {Success Rate-Based Adaptive Differential Evolution {L-SRTDE} for {CEC} 2024 Competition},
  booktitle = {2024 IEEE Congress on Evolutionary Computation},
  pages     = {1--8},
  year      = {2024},
  publisher = {IEEE}
}

@article{sun2024instance,
  author = {Sun, Yuan and Esler, Samuel and Thiruvady, Dhananjay and Ernst, Andreas T. and Li, Xiaodong and Morgan, Kerri},
  title = {Instance space analysis for the car sequencing problem},
  journal = {Annals of Operations Research},
  volume = {341},
  number = {1},
  pages = {41--69},
  year = {2024},
  publisher = {Springer}
}
